%% file: main.tex
\documentclass[10pt,twocolumn,letterpaper]{article}

\usepackage[pagenumbers]{cvpr} 

\input{preamble}
\definecolor{cvprblue}{rgb}{0.21,0.49,0.74}
\usepackage[pagebackref,breaklinks,colorlinks,allcolors=cvprblue]{hyperref}

\usepackage{microtype}
\usepackage{graphicx}
\usepackage{booktabs}
\usepackage{amssymb}
\usepackage{amsmath}
\usepackage{tabularx}
\usepackage{multirow}
\usepackage{color}
\usepackage{comment}
\usepackage{listings}
\usepackage{multicol} 

\usepackage[ruled,vlined,linesnumbered]{algorithm2e}
\usepackage{amsmath,amssymb}
\usepackage{graphicx} 

\usepackage[utf8]{inputenc}
\usepackage[T1]{fontenc}

\usepackage{graphicx}   
\usepackage{booktabs}   
\usepackage{colortbl}   
\usepackage{xcolor}     
\usepackage{adjustbox}  
\usepackage{array}      

\definecolor{finerorange}{RGB}{243,156,18}
\definecolor{dpoRow}{HTML}{EFF4FA}
\definecolor{baseRow}{gray}{0.96}
\definecolor{gain}{RGB}{0,122,75}   
\definecolor{loss}{RGB}{200,45,45}  
\definecolor{deltaz}{gray}{0.55}

\newcommand{\dporow}{\rowcolor{dpoRow}}
\newcommand{\baserow}{\rowcolor{baseRow}}

\newcommand{\dplus}[1]{\textcolor{gain}{\footnotesize\,#1}}
\newcommand{\dminus}[1]{\textcolor{loss}{\footnotesize\,#1}}

\providecommand{\cite}[1]{\textsuperscript{[#1]}}
\providecommand{\textsc}[1]{\smallcaps{#1}} 

\definecolor{ourcolor}{RGB}{253,179,116}
\newcommand{\ours}[1]{{\color{ourcolor}\small #1}}

\def\confName{CVPR}
\def\confYear{2027}

\title{Paying Attention to Quality: Perceptual Optimization for Diffusion Sampling}

\author{Zhicheng Liao$^1$, \hspace{0.2em} Sijie Mai$^1$, \hspace{0.2em} Jieyu Zhan$^1$, \hspace{0.2em} Lingyu Zhu$^2$, \hspace{0.2em} Liang Xie$^3$, \\
\hspace{0.2em} Hao Liu$^4$,  \hspace{0.2em} Baoliang Chen$^2$\thanks{Corresponding author: blchen6-c@my.cityu.edu.hk}\\
$^1$South China Normal University \hspace{0.2em} $^2$City University of Hong Kong\\
$^3$Guangdong University of Technology \hspace{0.2em} $^4$Mango TV (MGTV)\\
\url{https://zhix000.github.io/IGAO/}
}

\begin{document}
\maketitle

\input{sec/0_abstract}

\input{sec/1_intro}
\input{sec/4_approach}

\input{sec/5_experiment}

\section{Conclusion}
In this paper, we propose a framework that bridges pretrained IQA models and inference-time diffusion optimization, with AAMP transferring quality knowledge through intermediate attention and IGAO guiding sampling without retraining the generator. Extensive experiments across diffusion architectures and IQA backbones demonstrate improved perceptual quality and compositional consistency.

{
    \small
    \bibliographystyle{ieeenat_fullname}
    \bibliography{main}
}

\input{sec/X_suppl}

\end{document}

%% file: sec/0_abstract.tex
\begin{abstract}
Text-to-image diffusion models have achieved remarkable progress, yet controlling the perceptual quality of generated images remains challenging. Pretrained image quality assessment (IQA) models offer a natural source of perceptual guidance, but incorporating them into diffusion optimization typically requires either retraining the generator or repeatedly decoding intermediate latents, resulting in higher computational costs and unreliable quality guidance. 
To address this, we propose a framework that transfers pretrained IQA knowledge into diffusion sampling through intermediate attention. Specifically, we introduce the Attention-to-Assessment Manifold Projector \textbf{(AAMP)}, which maps structured attention into the feature space of a pretrained IQA model and reuses its frozen assessment head. By aligning quality scores and local gradient directions, AAMP provides a differentiable quality objective without decoding intermediate images. 
Building on this objective, we develop IQA-Guided Attention Optimization \textbf{(IGAO)}, which integrates quality guidance into two stages of sampling. At initialization, it redistributes spatial noise energy according to quality sensitivity while preserving the initial latent norm. During denoising, it adaptively modulates latent gradients to reduce spatial imbalance in quality updates. 
Experiments across different diffusion architectures and IQA backbones demonstrate that our framework improves perceptual quality and compositional consistency through inference-time quality optimization without modifying the generative model.
The code will be publicly available.
\end{abstract}

%% file: sec/1_intro.tex
\section{Introduction}
\label{sec:introduction}

\begin{figure}[t]  
  \centering
  \includegraphics[width=\linewidth]{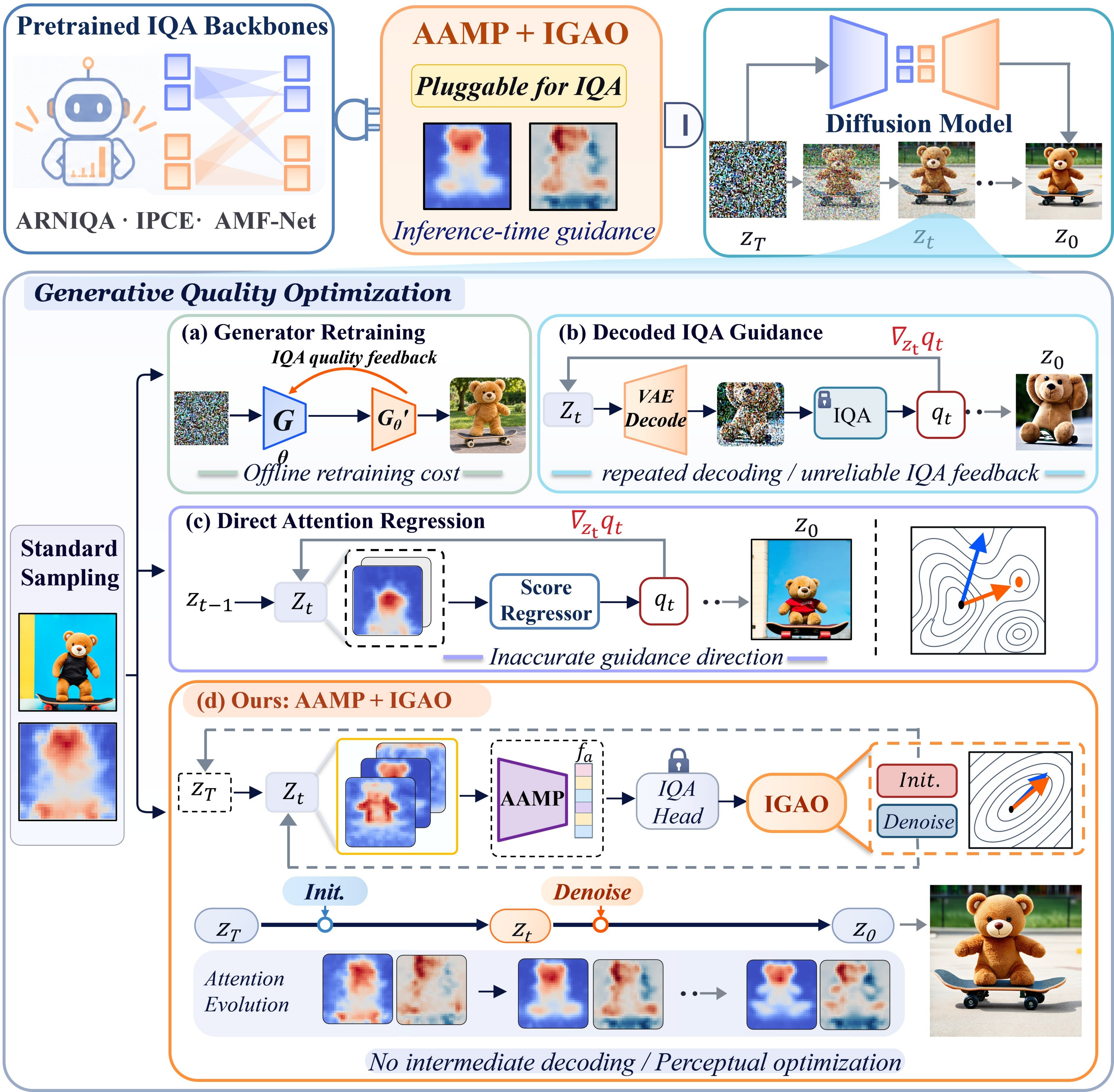}
  \vskip -0.1in
\caption{Overview of our framework with pluggable IQA guidance across diffusion architectures. Compared with (a) learned quality conditioning, (b) decoded IQA guidance, and (c) direct attention score regression, (d) our approach enables quality optimization through intermediate attention without retraining the generator.}
\label{fig:motivation}
  \vskip -0.15in
\end{figure}

Text-to-image diffusion models have achieved remarkable advances in generating diverse and visually compelling images from natural language descriptions~\cite{Rombach_2022_CVPR, saharia2022photorealistic, peebles2023scalable, podell2024sdxl, esser2024scaling, yu2026pixeldit}, while their outputs do not always meet perceptual quality expectations. 
Image quality assessment (IQA) models have learned rich perceptual knowledge for evaluating visual quality~\cite{zhu2020metaiqa,yang2022maniqa,wu2023align,chen2024topiq,chen2026bridging}, providing a promising way for enhancing image generation. 
Recent approaches improve generation quality through IQA conditioning or reward-based adaptation~\cite{abud2025iqa,xu2023imagereward,croitoru2025curriculum,wallace2024diffusion}, but require additional training to incorporate quality or preference signals into generation.
A straightforward alternative is to guide diffusion sampling by evaluating intermediate images with pretrained IQA models. 
But repeated decoding of intermediate latents requires extra computation; more critically, quality predictions on partially denoised images may be unreliable~\cite{abud2025iqa}.
As illustrated in Fig.~\ref{fig:motivation}(a) and (b), these limitations motivate us to explore quality optimization during sampling without retraining the generator or repeatedly decoding intermediate images.

Recent studies have shown that intermediate diffusion representations contain information predictive of final image quality~\cite{huang2026diffusion,guo2026toward}.
This suggests that intermediate attention provides a promising alternative for optimization without image reconstruction. 
Specifically, cross-attention captures semantic associations between text tokens and image regions, while self-attention reflects spatial interactions~\cite{hertz2022prompt,tang2023daam,liu2024towards,shen2024rethinking,qiu2025self}. These cues provide a basis for  extracting quality-relevant information directly from attention.

Based on this observation, we seek to transfer pretrained IQA knowledge into intermediate attention for effective optimization, and construct a structured attention representation that integrates background context, foreground semantics, and spatial coherence. 
However, directly regressing quality scores from attention, as illustrated in Fig.~\ref{fig:motivation}(c), may overlook the local gradient directions of pretrained IQA models, potentially limiting its effectiveness for sampling optimization. To address this, we introduce the \textbf{A}ttention-to-\textbf{A}ssessment \textbf{M}anifold \textbf{P}rojector (\textbf{AAMP}), which maps structured attention into the feature space of a pretrained IQA model. Rather than learning an independent scoring function, AAMP reuses the frozen IQA assessment head and jointly aligns quality scores and local gradient directions with those obtained from image features. This provides a differentiable quality objective directly from intermediate attention. As illustrated in Fig.~\ref{fig:motivation}(d), our approach provides more effective quality guidance than direct score regression, improving generation results and attention responses.

Building on the transferred quality objective,
we propose \textbf{I}QA-\textbf{G}uided \textbf{A}ttention \textbf{O}ptimization (\textbf{IGAO}) to enhance generative sampling through two complementary stages.
At initialization, we redistribute local noise energy according to quality sensitivity while preserving the initial latent norm, yielding a quality-favorable initialization.
During denoising, we adaptively modulate latent gradients based on their magnitude and spatial response distribution, alleviating updates concentrated in a few highly responsive regions.
Both stages are driven by the same quality objective, enabling perceptual quality optimization throughout inference-time sampling without updating the pretrained generative model.
As shown in Fig.~\ref{fig:motivation}, our framework can be integrated with different IQA backbones and diffusion architectures to improve generation quality.
Extensive experiments demonstrate consistent improvements in perceptual quality, human preference, generation fidelity, and compositional consistency.
Our main contributions are summarized as follows:
\begin{itemize}[leftmargin=*]
    \item We present a flexible framework that integrates pretrained IQA knowledge into generative sampling, improving perceptual quality across different architectures and IQA backbones without retraining generative models.

    \item We propose AAMP to transfer pretrained IQA knowledge into sampling guidance. By projecting structured attention into the IQA feature space and aligning quality scores and local gradients under a shared frozen assessment head, AAMP provides a differentiable  optimization objective.
    

    \item We introduce IGAO, a unified optimization framework that combines quality-aware noise redistribution at initialization with adaptive gradient modulation during denoising, enhancing generation quality and consistency.

\end{itemize}

\section{Related Work}
\label{sec:related_work}

\noindent\textbf{Image Quality Assessment.}
No-reference image quality assessment (IQA) aims to predict perceptual quality without pristine reference. Early methods relied on natural scene statistics and handcrafted features~\cite{mittal2012making,gu2013no}, while later approaches adopted deep representations and learning strategies to improve prediction and generalization~\cite{liu2017rankiqa,zhu2020metaiqa,zhang2024task}. More recently, vision-language models and large multimodal models have been explored for quality scoring and descriptive assessment~\cite{wu2023align,zhu2024adaptive,you2025teaching}. With advances in generative models, AI-generated image quality assessment (AGIQA) has gained increasing attention, focusing on perceptual quality and prompt alignment. Recent methods incorporate textual prompts and vision-language representations for quality 
prediction~\cite{yuan2024tier,fang2024pcqa,fu2024vision,peng2024aigc,tang2024clip}, 
while others explore task-specific prompts and image-text interactions across multiple levels for precise assessment~\cite{xia2025ai, liao2025plug, chen2026bridging}. Beyond these approaches, recent studies also leverage generative priors from diffusion models to improve IQA performance~\cite{fu2024dp,de2024genziqa,li2025feature,wang2024diffusion}. 
Conversely, transferring pretrained IQA knowledge into diffusion sampling optimization remains challenging, as these models are designed to assess images rather than intermediate generative states.

\noindent\textbf{Attention Guidance and Quality Optimization.}
Diffusion sampling can be improved through external guidance from pretrained models and internal attention optimization. External guidance enables flexible generation control without retraining the generator~\cite{bansal2024universal,yu2023freedom,ma2024elucidating, zhang2025decoupling}, but image-based objectives may require repeated decoding of intermediate latents, introducing computational overhead and potentially unreliable feedback.
Attention-based methods explore internal representations to improve spatial control, subject presence, and attribute binding~\cite{hertz2022prompt,xie2023boxdiff,couairon2023zero,chen2024training,chefer2023attend,agarwal2023star,meral2024conform}. 
Other approaches improve generative consistency through self-attention guidance and initial noise optimization~\cite{hong2023improving,ahn2024self,guo2024initno,qiu2025self}.
IQA-Adapter~\cite{abud2025iqa} explores limited optimization effectiveness of direct IQA-based gradient guidance through decoded latents and instead incorporates quality prediction into generation through learned quality conditioning, but requires additional adapter training.
Diffusion Probe~\cite{huang2026diffusion} predicts final image quality from early attention to guide generation decisions, rather than directly optimizing diffusion latents.
In contrast, our framework transfers pretrained IQA knowledge through attention to enable direct quality optimization during sampling without retraining the generator.

%% file: sec/4_approach.tex
\begin{figure}[t]  
  \centering
  \includegraphics[width=\linewidth]{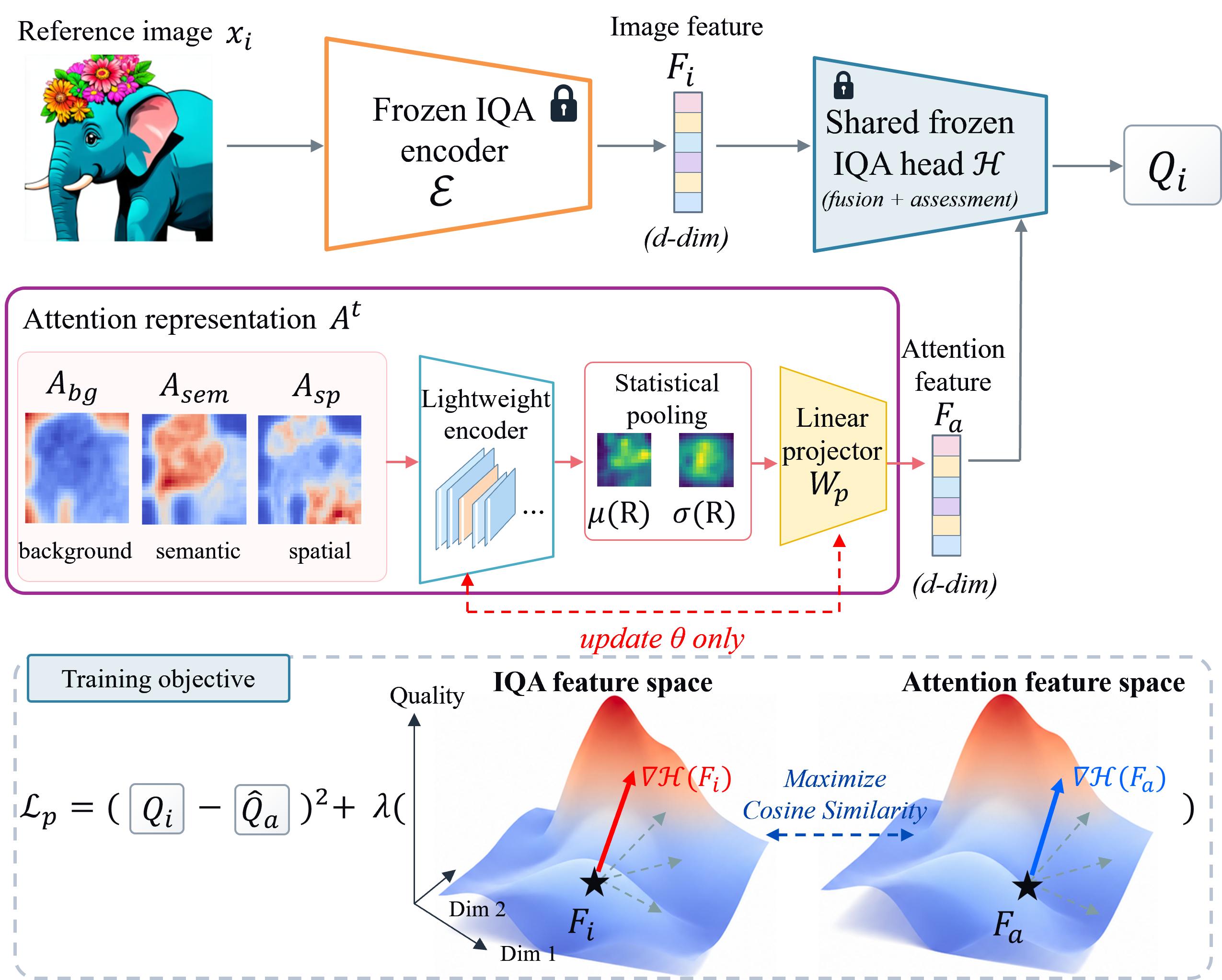}
  \vskip -0.1in
\caption{Architecture and training of AAMP. AAMP projects structured attention into the pretrained IQA feature space and reuses the frozen assessment head for prediction. Training aligns both quality scores and gradient directions.}
  
  \label{fig:aamp_arch}
  \vskip -0.15in
\end{figure}

\begin{figure*}[t]  
  \centering
  \includegraphics[width=1.0\linewidth]{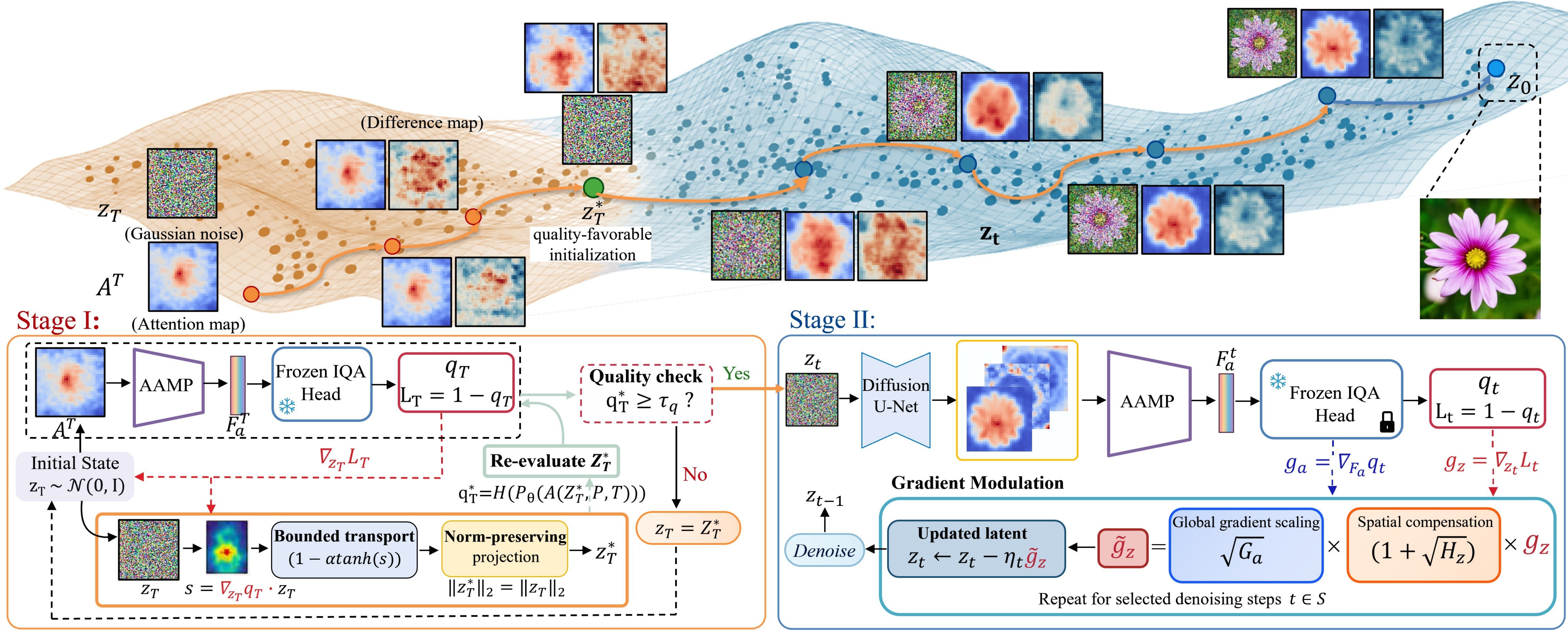}
  \vskip -0.1in
  \caption{
Overview of the proposed IGAO framework. Stage I redistributes spatial noise energy according to quality sensitivity while preserving the initial latent norm. Stage II adaptively modulates latent gradients using the global quality gradient magnitude and spatial response distribution to reduce spatial imbalance in quality updates. Attention maps show spatial responses (red: high; blue: low), while difference maps show changes in attention responses (red: increase; blue: decrease).
  }
  \label{fig:ablate_lambda}
  \vskip -0.15in
\end{figure*}

\section{Our Approach}

\subsection{Attention-to-Assessment Manifold Projector}
\label{sec:probe}
To transfer pretrained IQA knowledge into diffusion sampling, we introduce AAMP, which maps structured intermediate attention into the IQA feature space and reuses its frozen assessment head, as illustrated in Fig.~\ref{fig:aamp_arch}.

\noindent\textbf{Structured Attention Representation.} 
Intermediate attention in diffusion models contain semantic associations and spatial interactions relevant to perceptual quality. To organize these cues for quality assessment, we construct a structured representation comprising background context, foreground semantics, and spatial coherence.
Let \(\mathcal{C}\) denote the set of content tokens and \(\mathbf{A}_i^{c,t}\) the cross-attention map for token \(i\) at timestep \(t\). We apply Otsu thresholding~\cite{otsu1979threshold} to obtain a binary foreground mask \(\mathbf{M}_i^t\) and select the dominant token based on spatial coverage as \(i^\star = \arg\max_{i\in\mathcal{C}} \|\mathbf{M}_i^t\|_0\).

We average the cross-attention maps of all content tokens to obtain the semantic representation \(\mathbf{A}_{\mathrm{sem}}^t = \frac{1}{|\mathcal{C}|} \sum_{i\in\mathcal{C}} \mathbf{A}_i^{c,t}\). 
Inspired by the aggregation in SCG~\cite{qiu2025self}, we aggregate the self-attention of foreground locations weighted by their cross-attention responses to obtain spatial relationships associated with the dominant foreground token:
\begin{equation}
\mathbf{A}_{\text{sp}}^t(x,y) = \sum_{(u,v) \in \Omega^t} \mathbf{A}_{i^\star}^{c,t}(u,v) \mathbf{A}_{(u,v)}^{s,t}(x,y),
\end{equation}
where \(\Omega^t\) denotes the foreground locations identified by \(\mathbf{M}_{i^\star}^t\), and \(\mathbf{A}_{(u,v)}^{s,t}(x,y)\) represents the self-attention map from location \((u,v)\) to \((x,y)\). Together with the start-of-text attention \(\mathbf{A}_{\mathrm{bg}}^t\), which primarily highlights background regions~\cite{chen2024training}, the structured representation is formed as
\begin{equation}
\mathcal{A}^t = \left[ \mathbf{A}_{\text{bg}}^t, \mathbf{A}_{\text{sem}}^t, \mathbf{A}_{\text{sp}}^t \right] \in \mathbb{R}^{3 \times H \times W}.
\end{equation}

\noindent\textbf{Feature Extraction and Statistical Pooling.} 
Given the representation \(\mathcal{A}^t\), AAMP employs a lightweight multi-scale convolutional encoder to extract spatial features. The intermediate features are aggregated to obtain a composite representation \(\mathbf{R}\). To capture their statistical characteristics, we compute the channel-wise mean and standard deviation maps, denoted by \(\boldsymbol{\mu}(\mathbf{R})\) and \(\boldsymbol{\sigma}(\mathbf{R})\), respectively. The resulting statistics are concatenated, flattened, and linearly projected into the IQA feature space:
\begin{equation}
\mathbf{F}_a
=
\mathbf{W}_p \,
\operatorname{Flatten}
\left(
\left[
\boldsymbol{\mu}(\mathbf{R}),
\boldsymbol{\sigma}(\mathbf{R})
\right]
\right)
+\mathbf{b}_p,
\label{eq:attn_feat}
\end{equation}
where \(\mathbf{W}_p\) and \(\mathbf{b}_p\) are learnable projection parameters.

\noindent\textbf{Quality Knowledge Transfer via a Shared IQA Head.} 
We decompose the pretrained IQA model into a frozen image encoder \(\mathcal{E}_i\) and assessment head \(\mathcal{H}\). 
Given a reference image \(x_i\), its feature representation and quality score are obtained as \(\mathbf{F}_i = \mathcal{E}_i(x_i)\) and \(Q_i = \mathcal{H}(\mathbf{F}_i)\). 
The attention feature \(\mathbf{F}_a = \mathcal{P}_\theta(\mathcal{A}^t)\) is evaluated by the same frozen head, yielding \(\hat{Q}_a = \mathcal{H}(\mathbf{F}_a)\).
To transfer both quality judgments and local quality-response directions, we optimize AAMP using a joint score and gradient alignment objective:
\begin{equation}
\mathcal{L}_{\mathrm{p}} = (Q_i - \hat{Q}_a)^2 + \lambda \Big( 1 - \cos\big( \nabla_{\mathbf{F}_i} Q_i, \nabla_{\mathbf{F}_a} \hat{Q}_a \big) \Big)
\label{eq:probe_loss}
\end{equation}
where $\cos(\cdot,\cdot)$ 
denotes the cosine similarity and \( \lambda \) represents a hyperparameter.
Only AAMP is trained, while the pretrained IQA encoder and assessment head remain frozen.

\subsection{IQA-Guided Attention Optimization}
\label{sec:method}

Building upon AAMP, we further investigate how the transferred perceptual quality knowledge can be effectively leveraged to guide diffusion sampling. Specifically, the shared frozen IQA head provides a differentiable quality objective through intermediate attention representations, enabling quality-aware optimization without modifying the pretrained diffusion model. However, applying this objective throughout the sampling process requires accounting for the distinct roles of initial noise and intermediate latents. To this end, we propose IGAO, a unified two-stage framework comprising Quality-Directed Noise Transport (QDNT) and Cross-Space Gradient Rebalancing (CSGR). QDNT constructs a quality-favorable initialization through spatial noise-energy redistribution, while CSGR dynamically modulates quality gradients to guide the subsequent denoising trajectory. The overall pipeline flows as: $z_T \xrightarrow{\mathrm{QDNT}} z_T^\star \xrightarrow{\mathrm{CSGR}} z_0$.

\noindent\textbf{Stage I: QDNT.}
Given an initial latent \(z_T \sim \mathcal{N}(\mathbf{0}, \mathbf{I})\), we extract its aggregated attention representation \(\mathcal{A}^T\) and estimate its perceptual quality \(\hat{Q}_T = \mathcal{H}(\mathcal{P}_\theta(\mathcal{A}^T))\) via the AAMP \(\mathcal{P}_\theta\) and the scoring head \(\mathcal{H}\).
We define the quality objective as \(L_T = 1 - \hat{Q}_T\) and obtain its latent gradient \(g_T = \nabla_{z_T} L_T\).
To guide the initialization toward better quality, we first identify the spatial regions where changes in noise amplitude have the greatest influence on the predicted quality. We therefore define the marginal energy sensitivity through the latent-gradient product:
\begin{equation}
s = \mathcal{N}_{hw}\!\left( \langle z_T,\; g_T \rangle_{\text{ch}} \right),
\label{eq:sensitivity}
\end{equation}
where \(\langle \cdot,\cdot \rangle_{\text{ch}} = \mathbb{E}_c[\cdot \odot \cdot]\) denotes the channel-wise inner product, and \(\mathcal{N}_{hw}\) is Z-score normalization over spatial dimensions.
Guided by the sensitivity map, we redistribute local noise energy through bounded multiplicative modulation, followed by norm-preserving rescaling to obtain the quality-aware initialization:
\begin{equation}
\bar z_T=z_T\odot\left(1-\alpha\tanh(s)\right),
\qquad
z_T^\star=\frac{\|z_T\|_2}{\|\bar z_T\|_2}\bar z_T,
\label{eq:qdnt}
\end{equation}
where \(\alpha\) controls the transport strength. 
To obtain a quality-favorable initialization, we iteratively update \(z_T\leftarrow z_T^\star\) for up to \(K_{\max}\) steps per round, accepting the latent once its predicted quality exceeds \(\tau_q\), with up to \(N_{\max}\) rounds.

\noindent\textbf{Stage II: CSGR.}
Building upon \(z_T^\star\), we further optimize the sampling trajectory using the same attention-derived quality objective \(L_t = 1 - \hat{Q}_t\). At each guided step, the resulting latent gradient \(\mathbf{g}_z = \nabla_{z_t} L_t\) provides a direction for quality refinement. However, directly applying this gradient may concentrate updates within a small set of high-response semantic regions, leaving regions with weaker gradient responses insufficiently updated, as illustrated in Fig.~\ref{fig:csgs}(b).

To alleviate this imbalance, we adaptively modulate latent gradients based on the global quality gradient magnitude and spatial response distribution. Specifically, we measure the quality-gradient magnitude as \(G_a = \|\nabla_{\mathbf{F}_a} L_t\|_2\) and the normalized local gradient response as \(H_z(x,y) = \|\mathbf{g}_z(x,y)\|_{\mathrm{ch}} / \max_{u,v} \|\mathbf{g}_z(u,v)\|_{\mathrm{ch}}\). The rectified gradient is formulated as
\begin{equation}
\tilde{\mathbf{g}}_z(x,y) = \sqrt{G_a} \cdot \left( 1 + \frac{1}{\sqrt{H_z(x,y)}} \right) \cdot \mathbf{g}_z(x,y).
\label{eq:CSGR}
\end{equation}
This modulation increases the relative contribution of weak gradient regions, encouraging more spatially balanced quality updates. The latent is updated as \(z_t \leftarrow z_t - \eta_t \tilde{\mathbf{g}}_z\).

\noindent\textbf{Overall Pipeline.}
Algorithm~\ref{alg:qdnt_CSGR} summarizes the unified IGAO sampling procedure.

\begin{algorithm}[t]
\caption{IGAO Generation}
\label{alg:qdnt_CSGR}

Prompt $P$; diffusion model $\mathcal{D}$; frozen IQA head $\mathcal{H}$; trained AAMP $\mathcal{P}_{\theta}$; quality threshold $\tau_q$; transport strength $\alpha$; $N_{\max}$ rounds, $K_{\max}$ steps; guided steps $\mathcal{T}_{\mathrm{guide}}$ and step sizes $\{\eta_t\}$.
Generated image $I_0$.

\BlankLine
\textbf{Stage I: Quality-Directed Noise Transport}\;
Sample $z_T\sim\mathcal{N}(\mathbf{0},\mathbf{I})$; $\mathrm{acc}\leftarrow\mathrm{false}$;  $\mathcal{B}\leftarrow\emptyset$

\For{$n=1$ \KwTo $N_{\max}$}{
    \For{$k=1$ \KwTo $K_{\max}$}{
        Extract attention $\mathcal{A}_T=\mathcal{A}(z_T,P,T)$\;
        Compute $L_T=1-\mathcal{H}(\mathcal{P}_{\theta}(\mathcal{A}_T))$\;
        Store $\mathcal{B}\leftarrow\mathcal{B}\cup\{(L_T,z_T)\}$\;

        \lIf{$L_T<1-\tau_q$}{$\mathrm{acc}\leftarrow\mathrm{true}$; \textbf{break}}
        Compute $g_T=\nabla_{z_T}L_T$\;
        Compute sensitivity
        $s=\mathcal{N}_{hw}(\langle z_T,g_T\rangle_{\mathrm{ch}})$\;
        Transport noise
        $\bar z_T=z_T\odot(1-\alpha\tanh(s))$\;
        Preserve latent norm
        $z_T\leftarrow\frac{\|z_T\|_2}{\|\bar z_T\|_2}\bar z_T$\;
    }
    \lIf{$\mathrm{acc}$}{\textbf{break}}
    \lIf{$n<N_{\max}$}{
        Resample $z_T\sim\mathcal{N}(\mathbf{0},\mathbf{I})$
    }
}

\lIf{$\neg\mathrm{acc}$}{Select $z_T\leftarrow\arg\min_{(L,z)\in\mathcal{B}}L$}

\BlankLine
\textbf{Stage II: Cross-Space Gradient Rebalancing}\;

\ForEach{$t$ in reverse diffusion timesteps}{
    \If{$t\in\mathcal{T}_{\mathrm{guide}}$}{
        Extract attention $\mathcal{A}_t=\mathcal{A}(z_t,P,t)$\;
        Compute $\mathbf E_a=\mathcal{P}_{\theta}(\mathcal{A}_t)$,
        $L_t=1-\mathcal{H}(\mathbf E_a)$\;
        Compute $g_z=\nabla_{z_t}L_t$,
        $g_a=\nabla_{\mathbf E_a}L_t$\;
        Compute $G_a=\|g_a\|_2$,
        $H_z(x,y)=
        \frac{\|g_z(x,y)\|_{\mathrm{ch}}}
        {\max_{u,v}\|g_z(u,v)\|_{\mathrm{ch}}}$\;
        Scale gradient
        $\tilde g_z=g_z\sqrt{G_a}
        \left(1+\frac{1}{\sqrt{H_z}}\right)$\;
        Update latent $z_t\leftarrow z_t-\eta_t\tilde g_z$\;
    }
    Denoise $z_{t-1}\leftarrow\mathcal{D}(z_t,P,t)$\;
}

Decode $I_0\leftarrow\mathrm{Decode}(z_0)$\;
\Return{$I_0$}\;

\end{algorithm}
\vskip -0.1in

%% file: sec/5_experiment.tex
\begin{table}[t]
\centering
\caption{Performance of AAMP across different IQA backbones and diffusion architectures (SRCC / PLCC). 
\textit{Nai. Reg.} employs AAMP as an independently trained regressor.
}
\vspace{-7pt}
\label{tab:aamp_perfor}
\resizebox{0.48\textwidth}{!}{%
\setlength{\tabcolsep}{5pt} 
\begin{tabular}{@{}ll|ccc@{}}
\toprule
\textbf{Method} & \textbf{Backbone} & \textbf{SD 1.4} & \textbf{SD 2.1} & \textbf{SD 3} \\
\midrule
\multirow{5}{*}{\textbf{AAMP}} 
 & +\ours{ARNIQA}  & 0.600 / 0.612 & 0.596 / 0.611 & 0.571 / 0.586 \\
 & +\ours{IPCE}     & \textbf{0.710} / \textbf{0.716} & \textbf{0.709} / \textbf{0.705} & \underline{0.693} / \underline{0.714} \\
 & +\ours{LIQE}      & 0.621 / 0.646 & 0.653 / 0.661 & 0.564 / 0.620 \\
 & +\ours{CAGIQA}  & 0.614 / 0.676 & 0.605 / 0.694 & 0.641 / 0.641 \\
 & +\ours{AMFNet}  & \underline{0.688} / \underline{0.704} & \underline{0.673} / \underline{0.686} & \textbf{0.697} / \textbf{0.756} \\
\cmidrule(lr){2-5} 
 & \textit{w/ Nai. Reg. IPCE}  & 0.639 / 0.652 & 0.636 / 0.637 & 0.631 / 0.662 \\
\midrule
VGG16    & \multirow{3}{*}{IPCE} & 0.616 / 0.624 & 0.605 / 0.608 & 0.572 / 0.610 \\
ResNet18 &                                       & 0.650 / 0.661 & 0.634 / 0.637 & 0.637 / 0.675 \\
ResNet50 &                                       & 0.624 / 0.631 & 0.595 / 0.597 & 0.604 / 0.641 \\
\bottomrule
\end{tabular}%
}
\vspace{-10pt}
\end{table}

\begin{table*}[t]
\caption{Perceptual quality across diffusion architectures. ``+'' denotes IGAO with IQA-specific AAMP, with superscripts indicating relative changes (\%) over the baseline (green: increase; red: decrease). $^\dagger$ and $^\ddagger$ indicate SD1.4- and SD1.5-based methods, respectively.}
  \vskip -0.1in
  \label{tab:enh_per_quality}
  \centering
  \resizebox{0.98\textwidth}{!}{%
  \setlength{\tabcolsep}{5.5pt}
  \begin{tabular}{@{}l c c c c c c c c c@{}}  
    \toprule
    & \multicolumn{5}{c}{Traditional Image Quality Assessment} & \multicolumn{4}{c}{Human Preference Model} \\
    \cmidrule(lr){2-6} \cmidrule(lr){7-10}
    Models & IPCE & CAGIQA & ARNIQA & CLIPIQA+ & LIQE & Aesthetics & HPSv2 & PickScore & ImageReward \\
    \midrule
    PAG$^\dagger$ & 2.761 & 2.110 & 0.663 & 0.677 & 3.760 & 5.3728 & 0.2491 & 21.1465 & 0.0375 \\
    DiffDPO$^\ddagger$ & 2.811 & 2.147 & 0.672 & 0.684 & 3.894 & 5.4370 & 0.2548 & 21.3850 & 0.2173 \\
    PEO$^\ddagger$ & 2.787 & 2.161 & 0.665 & 0.686 & 4.00 & 5.5745 & 0.2477 & 21.1700 & 0.0612 \\
    INITNO$^\dagger$ & 2.830 & 2.230 & 0.683 & 0.691 & 3.968 & 5.3817 & 0.2521 & 21.1572 & 0.1578 \\
    DiffusionProbe$^\dagger$ & 2.718 & 2.065 & 0.652 & 0.665 & 3.629 & 5.3295 & 0.2397 & 20.9594 & 0.0091 \\
    \hline
    SD1.4 & 2.743 & 2.083 & 0.659 & 0.672 & 3.747 & 5.3684 & 0.2460 & 21.1022 & 0.0167 \\
        \dporow \quad +\ours{IPCE} & 2.878\dplus{4.9} & 2.284\dplus{9.6} & 0.694\dplus{5.3} & 0.702\dplus{4.5} & 4.066\dplus{8.5} & 5.3988\dplus{0.6} & 0.2557\dplus{3.9} & 21.1645\dplus{0.3} & 0.2118\dplus{1168.3} \\
        \dporow \quad +\ours{CAGIQA} & 2.897\dplus{5.6} & 2.353\dplus{13.0} & 0.686\dplus{4.1} & 0.702\dplus{4.5} & 4.033\dplus{7.6} & 5.3747\dplus{0.1} & 0.2570\dplus{4.5} & 21.2596\dplus{0.7} & 0.2434\dplus{1357.5} \\
        \dporow \quad +\ours{ARNIQA} & 2.884\dplus{5.1} & 2.324\dplus{11.6} & 0.697\dplus{5.8} & 0.704\dplus{4.8} & 4.108\dplus{9.6} & 5.4096\dplus{0.8} & 0.2544\dplus{3.4} & 21.1527\dplus{0.2} & 0.1778\dplus{964.7} \\
        \dporow \quad +\ours{LIQE} & 2.862\dplus{4.3} & 2.319\dplus{11.3} & 0.691\dplus{4.9} & 0.698\dplus{3.9} & 4.057\dplus{8.3} & 5.3818\dplus{0.2} & 0.2523\dplus{2.6} & 21.1883\dplus{0.4} & 0.1716\dplus{927.5} \\
        \dporow \quad +\ours{AMFNet} & 2.848\dplus{3.8} & 2.244\dplus{7.7} & 0.686\dplus{4.1} & 0.698\dplus{3.9} & 4.026\dplus{7.4} & 5.3779\dplus{0.2} & 0.2537\dplus{3.1} & 21.1811\dplus{0.4} & 0.1594\dplus{854.5} \\
    \hline

    SD2.1 & 2.755 & 2.133 & 0.665 & 0.703 & 3.810 & 5.5098 & 0.2547 & 21.3328 & 0.1880 \\
        \dporow \quad +\ours{IPCE} & 2.858\dplus{3.8} & 2.338\dplus{9.6} & 0.692\dplus{4.0} & 0.723\dplus{2.9} & 4.153\dplus{9.0} & 5.5334\dplus{0.4} & 0.2610\dplus{2.5} & 21.4151\dplus{0.4} & 0.3481\dplus{85.2} \\
        \dporow \quad +\ours{CAGIQA} & 2.858\dplus{3.7} & 2.309\dplus{8.3} & 0.683\dplus{2.7} & 0.721\dplus{2.5} & 4.070\dplus{6.8} & 5.5169\dplus{0.1} & 0.2605\dplus{2.3} & 21.4214\dplus{0.4} & 0.2933\dplus{56.0} \\
        \dporow \quad +\ours{ARNIQA} & 2.845\dplus{3.3} & 2.278\dplus{6.9} & 0.684\dplus{2.9} & 0.721\dplus{2.6} & 4.100\dplus{7.6} & 5.5290\dplus{0.4} & 0.2611\dplus{2.5} & 21.4204\dplus{0.4} & 0.3133\dplus{66.6} \\
        \dporow \quad +\ours{LIQE} & 2.893\dplus{5.0} & 2.394\dplus{12.2} & 0.704\dplus{5.8} & 0.737\dplus{4.7} & 4.322\dplus{13.5} & 5.5521\dplus{0.8} & 0.2621\dplus{2.9} & 21.4631\dplus{0.6} & 0.4185\dplus{122.6} \\
        \dporow \quad +\ours{AMFNet} & 2.839\dplus{3.0} & 2.267\dplus{6.4} & 0.680\dplus{2.2} & 0.717\dplus{1.9} & 4.023\dplus{5.6} & 5.5117\dplus{0.1} & 0.2600\dplus{2.1} & 21.3789\dplus{0.2} & 0.2922\dplus{55.4} \\
    \hline
    
    SD3 & 2.850 & 2.258 & 0.691 & 0.711 & 4.574 & 5.3366 & 0.2770 & 21.9556 & 0.9587 \\
        \dporow \quad +\ours{IPCE} & 2.943\dplus{3.3} & 2.339\dplus{3.6} & 0.704\dplus{1.9} & 0.717\dplus{0.8} & 4.578\dplus{0.1} & 5.3883\dplus{1.0} & 0.2823\dplus{1.9} & 22.0903\dplus{0.6} & 1.0368\dplus{8.1} \\
        \dporow \quad +\ours{CAGIQA} & 2.905\dplus{1.9} & 2.341\dplus{3.7} & 0.697\dplus{0.9} & 0.717\dplus{0.8} & 4.599\dplus{0.5} & 5.3687\dplus{0.6} & 0.2792\dplus{0.8} & 21.9930\dplus{0.2} & 0.9947\dplus{3.8} \\
        \dporow \quad +\ours{ARNIQA} & 2.908\dplus{2.0} & 2.320\dplus{2.7} & 0.704\dplus{1.9} & 0.719\dplus{1.1} & 4.641\dplus{1.5} & 5.3784\dplus{0.8} & 0.2793\dplus{0.8} & 22.0149\dplus{0.3} & 0.9943\dplus{3.7} \\
        \dporow \quad +\ours{LIQE} & 2.951\dplus{3.5} & 2.331\dplus{3.2} & 0.706\dplus{2.2} & 0.724\dplus{1.8} & 4.662\dplus{1.9} & 5.4301\dplus{1.8} & 0.2811\dplus{1.5} & 22.0798\dplus{0.6} & 0.9888\dplus{3.1} \\
        \dporow \quad +\ours{AMFNet} & 2.922\dplus{2.5} & 2.314\dplus{2.5} & 0.701\dplus{1.4} & 0.719\dplus{1.1} & 4.610\dplus{0.8} & 5.3890\dplus{1.0} & 0.2805\dplus{1.3} & 22.0277\dplus{0.3} & 1.0071\dplus{5.1} \\
    \bottomrule
  \end{tabular}%
  }
  \vspace{-1mm}
\end{table*}

\begin{table}[t]
\centering
\caption{Quantitative comparison of text-to-image generation on MS COCO. FID, sFID, IS, Precision, and Recall are reported.
}
   \vskip -0.1in
\label{tab:fid_is_ms}
\resizebox{0.48\textwidth}{!}{%
\setlength{\tabcolsep}{3.5pt}
\begin{tabular}{@{}l | c c c c c @{}}
\toprule
\multicolumn{6}{@{}l}{\textbf{MS COCO 512$\times$512}} \\
\toprule
Model & FID$\downarrow$ & sFID$\downarrow$ & IS$\uparrow$ & Precision$\uparrow$ & Recall$\uparrow$ \\
\midrule
PAG  & 24.81 & 128.91 & 36.97 & 0.609 & 0.351 \\
DiffDPO & 24.37 & 118.39 & 37.91 & 0.620 & 0.359 \\
\hline
SD1.4  & 25.05 & 129.14 & 37.52 & 0.606 & 0.341 \\
\dporow \quad +\ours{IPCE}  & 21.93\dplus{12.5} & 107.88\dplus{16.5} & 37.83\dplus{0.8} & 0.635\dplus{4.8} & 0.380\dplus{11.4} \\
\dporow \quad +\ours{CAGIQA} & 21.20\dplus{15.4} & 88.27\dplus{31.6} & 39.52\dplus{5.3} & 0.642\dplus{5.9} & 0.389\dplus{14.1} \\
\dporow \quad +\ours{ARNIQA} & 22.81\dplus{8.9} & 106.73\dplus{17.4} & 37.67\dplus{0.4} & 0.633\dplus{4.5} & 0.392\dplus{15.0} \\
\dporow \quad +\ours{LIQE}   & 22.05\dplus{12.0} & 88.96\dplus{31.1} & 38.98\dplus{3.9} & 0.638\dplus{5.3} & 0.386\dplus{13.2} \\
\dporow \quad +\ours{AMFNet} & 22.46\dplus{10.3} & 106.28\dplus{17.7} & 38.58\dplus{2.8} & 0.634\dplus{4.6} & 0.384\dplus{12.6} \\
\hline
SD2.1 & 25.82 & 121.88 & 37.55 & 0.626 & 0.337 \\
\dporow \quad +\ours{IPCE}   & 22.35\dplus{13.4} & 94.65\dplus{22.3} & 37.66\dplus{0.3} & 0.648\dplus{3.5} & 0.376\dplus{11.6} \\
\dporow \quad +\ours{CAGIQA} & 22.74\dplus{11.9} & 87.86\dplus{27.9} & 38.15\dplus{1.6} & 0.631\dplus{0.8} & 0.392\dplus{16.3} \\
\dporow \quad +\ours{ARNIQA} & 22.72\dplus{12.0} & 99.45\dplus{18.4} & 37.21\dminus{0.9} & 0.621\dminus{0.8} & 0.379\dplus{12.5} \\
\dporow \quad +\ours{LIQE}   & 22.17\dplus{14.1} & 79.51\dplus{34.8} & 38.00\dplus{1.2} & 0.646\dplus{3.2} & 0.377\dplus{11.9} \\
\dporow \quad +\ours{AMFNet} & 23.23\dplus{10.0} & 97.76\dplus{19.8} & 37.03\dminus{1.4} & 0.649\dplus{3.7} & 0.373\dplus{10.7} \\
\hline
SD3 & 23.37 & 51.38 & 42.39 & 0.721 & 0.379 \\
\dporow \quad +\ours{IPCE}   & 23.18\dplus{0.8} & 50.86\dplus{1.0} & 41.71\dminus{1.6} & 0.721 & 0.381\dplus{0.5} \\
\dporow \quad +\ours{CAGIQA} & 23.04\dplus{1.4} & 51.41\dminus{0.1} & 42.11\dminus{0.7} & 0.724\dplus{0.4} & 0.387\dplus{2.1} \\
\dporow \quad +\ours{ARNIQA} & 23.14\dplus{1.0} & 51.25\dplus{0.3} & 42.39 & 0.721 & 0.393\dplus{3.7} \\
\dporow \quad +\ours{LIQE}   & 23.30\dplus{0.3} & 51.14\dplus{0.5} & 43.32\dplus{2.2} & 0.709\dminus{1.7} & 0.403\dplus{6.3} \\
\dporow \quad +\ours{AMFNet} & 23.70\dminus{1.4} & 51.11\dplus{0.5} & 42.77\dplus{0.9} & 0.725\dplus{0.6} & 0.382\dplus{0.8} \\
\bottomrule
\end{tabular}%
}
\vspace{-1mm}
\end{table}

\section{Experiments and Evaluation}
\label{sec:exp_eval}

\subsection{Experimental Setup}

\textbf{Base Diffusion Models.} 
We evaluate the proposed framework across both U-Net-based and Transformer-based text-to-image diffusion architectures. Specifically, we adopt Stable Diffusion v1.4 and v2.1~\cite{Rombach_2022_CVPR}, using a classifier-free guidance (CFG) scale of 7.5 and 50 denoising steps. For Transformer-based generation, we employ Stable Diffusion 3~\cite{esser2024scaling} with a CFG scale of 4.5 and 28 sampling steps. All images are generated at a resolution of $512\times512$. Experiments are conducted on an NVIDIA RTX 3090 GPU.

\noindent\textbf{Comparison Methods.}
We compare IGAO with five methods: PAG~\cite{ahn2024self}, DiffDPO~\cite{wallace2024diffusion}, PEO~\cite{margaryan2025peo}, INITNO~\cite{guo2024initno}, and DiffusionProbe~\cite{huang2026diffusion}. These methods cover attention guidance, preference alignment and quality-aware selection.

\noindent\textbf{Evaluation Datasets.}
We evaluate generation quality on four benchmarks. PartiPrompts~\cite{yu2022scaling} contains 1,600 prompts for assessing complex and diverse generation. ImageNet and 10,000 captions from MS COCO~\cite{lin2014microsoft} are used to evaluate generative fidelity and diversity by FID, sFID, IS, Precision, and Recall, while GenEval~\cite{ghosh2023geneval} assesses fine-grained compositional generation accuracy.

\noindent\textbf{Quality Models and Training.}
We adopt five pretrained IQA models, including ARNIQA~\cite{agnolucci2024arniqa}, IPCE~\cite{peng2024aigc}, LIQE~\cite{zhang2023blind}, CAGIQA~\cite{tang2024clip}, and AMFNet~\cite{zhou2024adaptive}. For each backbone, we train a separate AAMP using 10,000 prompts from LAION-COCO~\cite{schuhmann2022laioncoco}, pairing intermediate attention across denoising timesteps with IQA scores and features from the corresponding generated images. Both the IQA and diffusion models remain frozen during training.
At inference, QDNT sets $\tau_q$ to the 75th percentile of each IQA backbone's score distribution, with $\alpha=0.01$ and $N_{\max}=K_{\max}=5$. CSGR guides the first 10 denoising steps with an initial step $\eta_0=10$. 

\begin{figure}[t]  
  \centering
  \includegraphics[width=\linewidth]{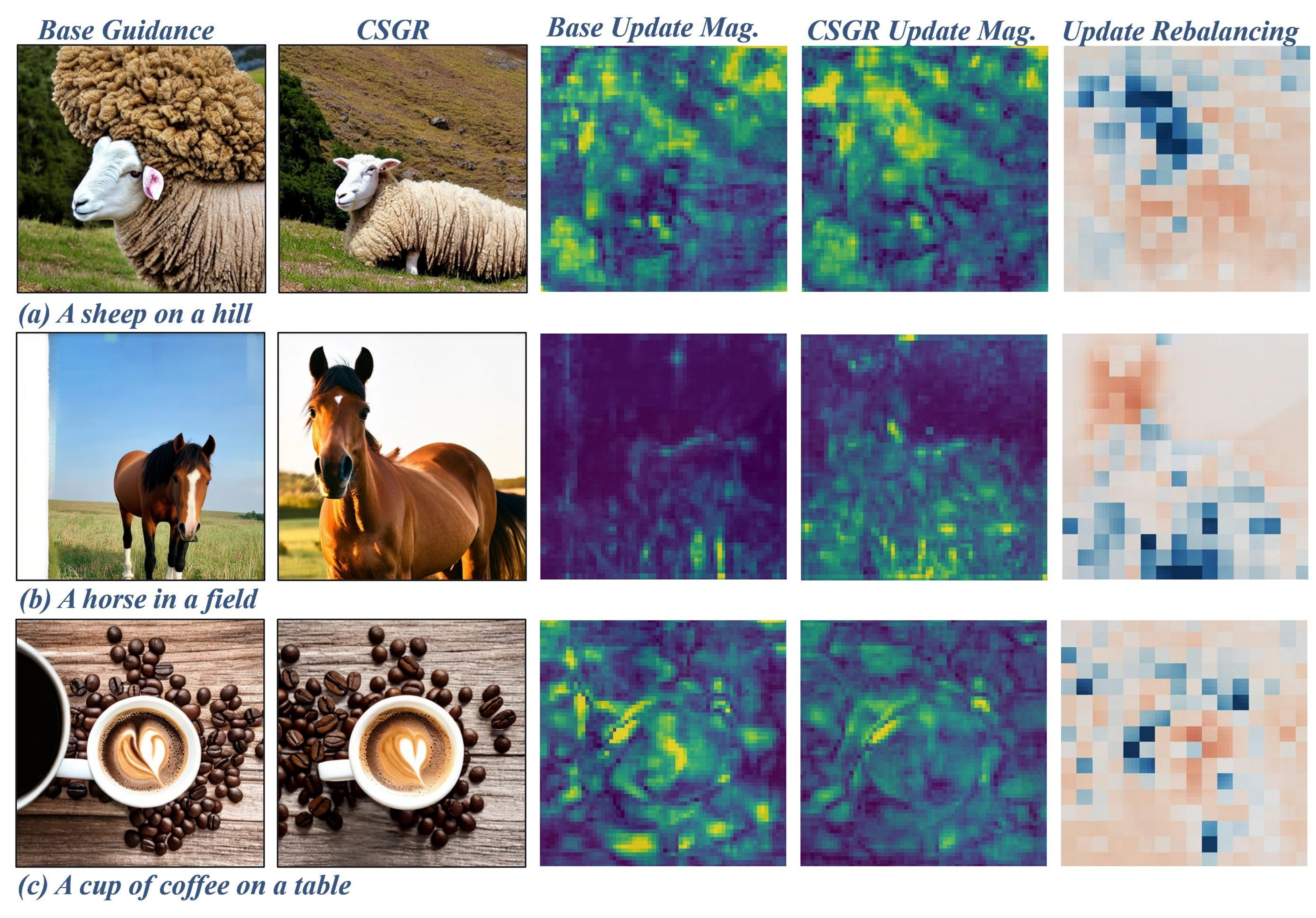}
  \vskip -0.1in
    \caption{Visualization of CSGR gradient modulation. Generated images and gradient magnitudes are compared before and after CSGR. Update Rebalancing illustrates the spatial redistribution of quality gradient updates (red: increase; blue: decrease).}
  \label{fig:csgs}
  \vskip -0.15in
\end{figure}

\noindent\textbf{Quality Improvement Evaluation.}
We evaluate perceptual quality via ARNIQA~\cite{agnolucci2024arniqa}, CLIPIQA+~\cite{wang2023exploring}, and LIQE~\cite{zhang2023blind}, aesthetic quality with LAION-Aesthetic~\cite{LAIONAestheticPredictorV1}, and human preference using PickScore~\cite{kirstain2023pick}, HPSv2~\cite{wu2023human}, and ImageReward~\cite{xu2023imagereward}.
All comparisons use paired images generated with the same prompt and seed. 
More implementation and evaluation details are provided in the Supplementary Sec. 8.

\subsection{T2I Perceptual and Semantic Enhancement}

\noindent\textbf{Quality Prediction.}
We first evaluate AAMP's ability to capture perceptual quality cues from intermediate attention. As shown in Tab.~\ref{tab:aamp_perfor}, AAMP achieves consistent positive SRCC and PLCC across different IQA backbones and diffusion architectures, indicating informative quality cues for subsequent generation optimization. 
Notably, AAMP with IPCE outperforms classical CNN architectures, including VGG16, ResNet18, and ResNet50, trained on the same annotations, as well as its naive regression variant without reusing the IQA assessment head. These results highlight the benefit of pretrained IQA feature transfer over direct score regression.

\noindent\textbf{Perceptual Quality and Generative Fidelity.}
Tab.~\ref{tab:enh_per_quality} shows that IGAO consistently improves perceptual quality and human preference across diffusion architectures and IQA backbones. 
On SD2.1,  IGAO with LIQE achieves the best results across all nine metrics, improving CAGIQA by 12.2\% and ImageReward from 0.1880 to 0.4185. 
IGAO also reduces FID in most configurations on MS COCO, as shown in Tab.~\ref{tab:fid_is_ms}.
On MS COCO with SD1.4, IGAO with CAGIQA achieves a 15.4\% FID reduction alongside a 14.1\% recall improvement, indicating improved distributional fidelity without sacrificing sample coverage.
Additional results, including evaluations on ImageNet and comparisons with decoded IQA guidance, are provided in the Supplementary Section 9.

\noindent\textbf{Compositional Consistency.}
We further evaluate semantic consistency using GenEval~\cite{ghosh2023geneval}. IGAO improves the overall scores across all configurations, with IPCE-specific AAMP yielding the largest gains on each diffusion model. The overall score of SD3 increases by 8.6\%, with improvements in spatial relationships and attribute binding. 
This suggests that attention-based quality guidance can also influence the organization of semantic elements, even without explicit compositional optimization.
These improvements are achieved with only 0.60–16.07M additional parameters, less than 1\% of the base diffusion model. Further resource usage analyses are provided in the Supplementary Sec. 10.

\begin{figure*}[h]  
  \centering
  \includegraphics[width=1.0\linewidth]{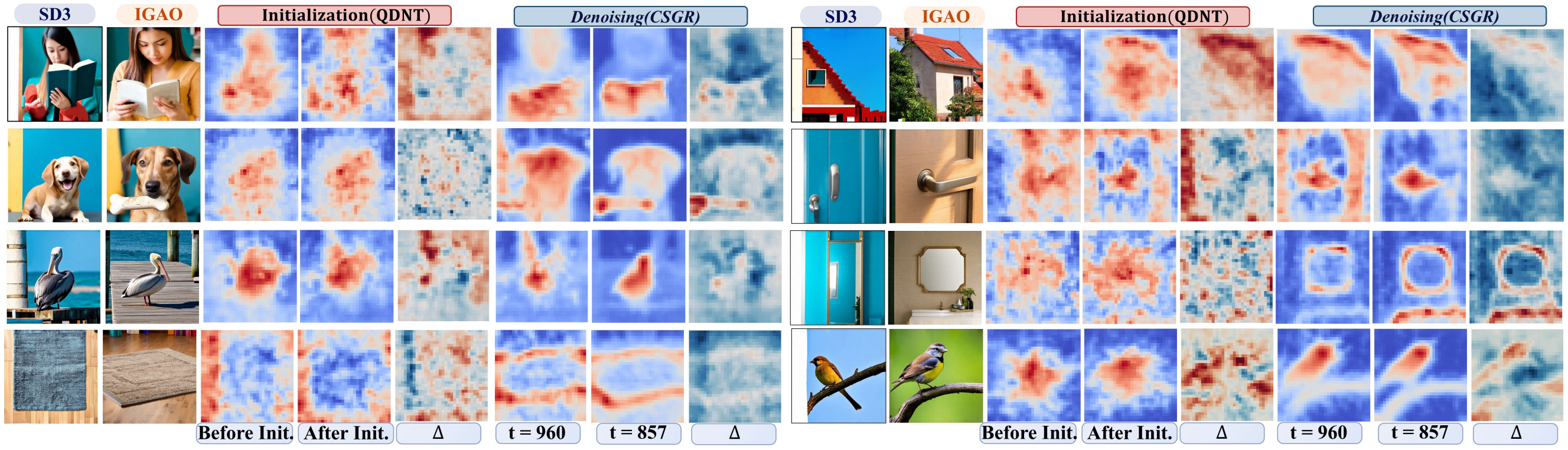}
  \vskip -0.15in
\caption{Visualization of attention evolution in IGAO. Difference maps ($\bigtriangleup$) indicate response changes (red: increase; blue: decrease).}
\label{fig:vis_attn}
\vskip -0.1in
\end{figure*}

\begin{table*}[t]
\caption{GenEval compositional accuracy. Task scores and Correct Images are in percent; superscripts denote relative changes (\%).}
  \vskip -0.1in
  \label{tab:geneval}
  \centering
  \resizebox{0.98\textwidth}{!}{%
  \setlength{\tabcolsep}{4pt}
  \begin{tabular}{@{}l c c c c c c c c c c@{}}  
    \toprule
    \multicolumn{2}{c}{} & \multicolumn{3}{c}{Object Composition} & \multicolumn{3}{c}{Attribute \& Spatial Binding} & \multicolumn{1}{c}{} \\
    \cmidrule(lr){3-5} \cmidrule(lr){6-8}
    Models & Correct Images & Single Object & Two Object & Counting & Colors & Position & Color Attribution & Overall  & Params (M) \\
        \midrule
    PAG$^\dagger$ & 38.52 & 97.50 & 33.33 & 31.25 & 71.28 & 4.00 & 6.00 & 0.4056 & 859.52\\
    DiffDPO$^\ddagger$ & 40.69 & 98.75 & 43.43 & 27.50 & 74.47 & 3.00 & 8.00  & 0.4252 & 859.52 \\
    \midrule
    SD1.4 & 38.34 & 97.50 & 30.30 & 35.00 & 74.47 & 1.00 & 5.00 & 0.4055 & 859.52\\
        \dporow \quad +\ours{IPCE}   & 43.04\dplus{12.3} & 98.75\dplus{1.3} & 46.46\dplus{53.3} & 35.00 & 72.34\dminus{2.9} & 6.00\dplus{500.0} & 11.00\dplus{120.0} & 0.4493\dplus{10.8} & $\uparrow$ 1.39  \\
        \dporow \quad +\ours{CAGIQA} & 39.60\dplus{3.3} & 97.50 & 39.39\dplus{30.0} & 36.25\dplus{3.6} & 74.47 & 1.00 & 2.00\dminus{60.0} & 0.4177\dplus{3.0} & $\uparrow$ 0.60\\
        \dporow \quad +\ours{ARNIQA} & 41.05\dplus{7.1} & 97.50 & 39.39\dplus{30.0} & 33.75\dminus{3.6} & 76.60\dplus{2.9} & 4.00\dplus{300.0} & 7.00\dplus{40.0} & 0.4304\dplus{6.1}  & $\uparrow$ 2.44\\
        \dporow \quad +\ours{LIQE}   & 41.05\dplus{7.1} & 100.00\dplus{2.6} & 44.44\dplus{46.7} & 23.75\dminus{32.1} & 78.72\dplus{5.7} & 6.00\dplus{500.0} & 4.00\dminus{20.0} & 0.4282\dplus{5.6} & $\uparrow$ 4.28\\
        \dporow \quad +\ours{AMFNet} & 42.31\dplus{10.4} & 98.75\dplus{1.3} & 43.43\dplus{43.3} & 30.00\dminus{14.3} & 78.72\dplus{5.7} & 5.00\dplus{400.0} & 9.00\dplus{80.0} & 0.4415\dplus{8.9} & $\uparrow$ 0.86\\
    \hline
    SD2.1 & 42.13 & 97.50 & 43.43 & 42.50 & 75.53 & 2.00 & 5.00 & 0.4433 & 865.91\\
        \dporow \quad +\ours{IPCE}   & 46.47\dplus{10.3} & 97.50 & 56.57\dplus{30.3} & 36.25\dminus{14.7} & 81.91\dplus{8.4} & 4.00\dplus{100.0} & 13.00\dplus{160.0} & 0.4821\dplus{8.8} & $\uparrow$ 1.39\\
        \dporow \quad +\ours{CAGIQA} & 46.11\dplus{9.4} & 97.50 & 55.56\dplus{27.9} & 33.75\dminus{20.6} & 78.72\dplus{4.2} & 8.00\dplus{300.0} & 13.00\dplus{160.0} & 0.4776\dplus{7.7} & $\uparrow$ 0.60\\
        \dporow \quad +\ours{ARNIQA} & 44.12\dplus{4.7} & 96.25\dminus{1.3} & 45.45\dplus{4.7} & 37.50\dminus{11.8} & 81.91\dplus{8.4} & 8.00\dplus{300.0} & 7.00\dplus{40.0} & 0.4602\dplus{3.8} & $\uparrow$ 2.44\\
        \dporow \quad +\ours{LIQE}   & 45.93\dplus{9.0} & 97.50 & 51.52\dplus{18.6} & 41.25\dminus{2.9} & 82.98\dplus{9.9} & 3.00\dplus{50.0} & 11.00\dplus{120.0} & 0.4787\dplus{8.0} & $\uparrow$ 4.28\\
        \dporow \quad +\ours{AMFNet} & 44.85\dplus{6.5} & 93.75\dminus{3.8} & 45.45\dplus{4.7} & 36.25\dminus{14.7} & 85.11\dplus{12.7} & 8.00\dplus{300.0} & 11.00\dplus{120.0} & 0.4659\dplus{5.1} & $\uparrow$ 0.86\\
    \hline
    SD3 & 59.49 & 93.75 & 80.81 & 41.25 & 79.79 & 19.00 & 47.00 & 0.6027 & 2028.33\\
        \dporow \quad +\ours{IPCE}   & 64.74\dplus{8.8} & 97.50\dplus{4.0} & 81.82\dplus{1.2} & 47.50\dplus{15.2} & 81.91\dplus{2.7} & 28.00\dplus{47.4} & 56.00\dplus{19.1} & 0.6546\dplus{8.6} & $\uparrow$ 4.53\\
        \dporow \quad +\ours{CAGIQA} & 59.67\dplus{0.3} & 97.50\dplus{4.0} & 75.76\dminus{6.2} & 42.50\dplus{3.0} & 81.91\dplus{2.7} & 24.00\dplus{26.3} & 42.00\dminus{10.6} & 0.6061\dplus{0.6} & $\uparrow$ 1.38\\
        \dporow \quad +\ours{ARNIQA} & 59.67\dplus{0.3} & 97.50\dplus{4.0} & 77.78\dminus{3.7} & 42.50\dplus{3.0} & 81.91\dplus{2.7} & 19.00 & 45.00\dminus{4.3} & 0.6062\dplus{0.6} & $\uparrow$ 8.73\\
        \dporow \quad +\ours{LIQE}   & 59.86\dplus{0.6} & 92.50\dminus{1.3} & 69.70\dminus{13.7} & 55.00\dplus{33.3} & 84.04\dplus{5.3} & 15.00\dminus{21.1} & 50.00\dplus{6.4} & 0.6104\dplus{1.3} & $\uparrow$ 16.07\\
        \dporow \quad +\ours{AMFNet} & 60.94\dplus{2.4} & 96.25\dplus{2.7} & 79.80\dminus{1.2} & 42.50\dplus{3.0} & 81.91\dplus{2.7} & 22.00\dplus{15.8} & 48.00\dplus{2.1} & 0.6174\dplus{2.4} & $\uparrow$ 2.43\\
    \bottomrule
  \end{tabular}%
  }
  \vspace{-1mm}
\end{table*}

\begin{table*}[t!]
  \centering
  \setlength{\tabcolsep}{5pt}
  \caption{Ablation study on the CSGR modulation. ``Global Scaling'' and ``Spatial Compensation'' correspond to the two factors in Eq. (\ref{eq:CSGR}). 
  }
  \label{tab:ablate_csgs}
  \vskip -0.1in
  \resizebox{1.0\linewidth}{!}{
    \begin{tabular}{cc l ccccc ccccc}
    \toprule
    & & & \multicolumn{5}{c}{\textbf{SD1.4 with IPCE}} & \multicolumn{5}{c}{\textbf{SD1.4 with ARNIQA}} \\
    \cmidrule(lr){4-8} \cmidrule(lr){9-13}
    GS & SC & Update Rule & ARNIQA & CLIPIQA+ & LIQE & IPCE & Aesthetics & ARNIQA & CLIPIQA+ & LIQE & IPCE & Aesthetics \\
    \midrule
    $\times$ & $\times$ & $\tilde{g}_z = g_z$ & 0.6719 & 0.6863 & 3.8644 & 2.8335 & \underline{5.3808} & 0.6635 & 0.6759 & 3.3727 & 2.7565 & 5.3705 \\
    $\checkmark$ & $\times$ & $\tilde{g}_z = \sqrt{G_a}\, g_z$ & 0.6678 & 0.6814 & 3.8256 & 2.8163 & 5.3641 & 0.6666 & 0.6785 & 3.8085 & 2.7668 & 5.3659 \\
    $\times$ & $\checkmark$ & $\tilde{g}_z = (1 + 1/\sqrt{H_z})\, g_z$ & \underline{0.6801} & \underline{0.6923} & \textbf{3.9485} & \textbf{2.8646} &  5.3687 & \underline{0.6734} & \underline{0.6845} & \underline{3.8749} & \underline{2.7887} & \underline{5.3723} \\
    \baserow $\checkmark$ & $\checkmark$ & $\tilde{g}_z = \sqrt{G_a}\,(1 + 1/\sqrt{H_z})\, g_z$ & \textbf{0.6809} & \textbf{0.6946} & \underline{3.9185} & \underline{2.8484} & \textbf{5.3835} & \textbf{0.6797} & \textbf{0.6923} & \textbf{3.9440} & \textbf{2.8072} & \textbf{5.3797}  \\
    \bottomrule
    \end{tabular}
  }
  \vskip -0.1in
\end{table*}

\begin{figure*}[h]  
  \centering
  \includegraphics[width=1.0\linewidth]{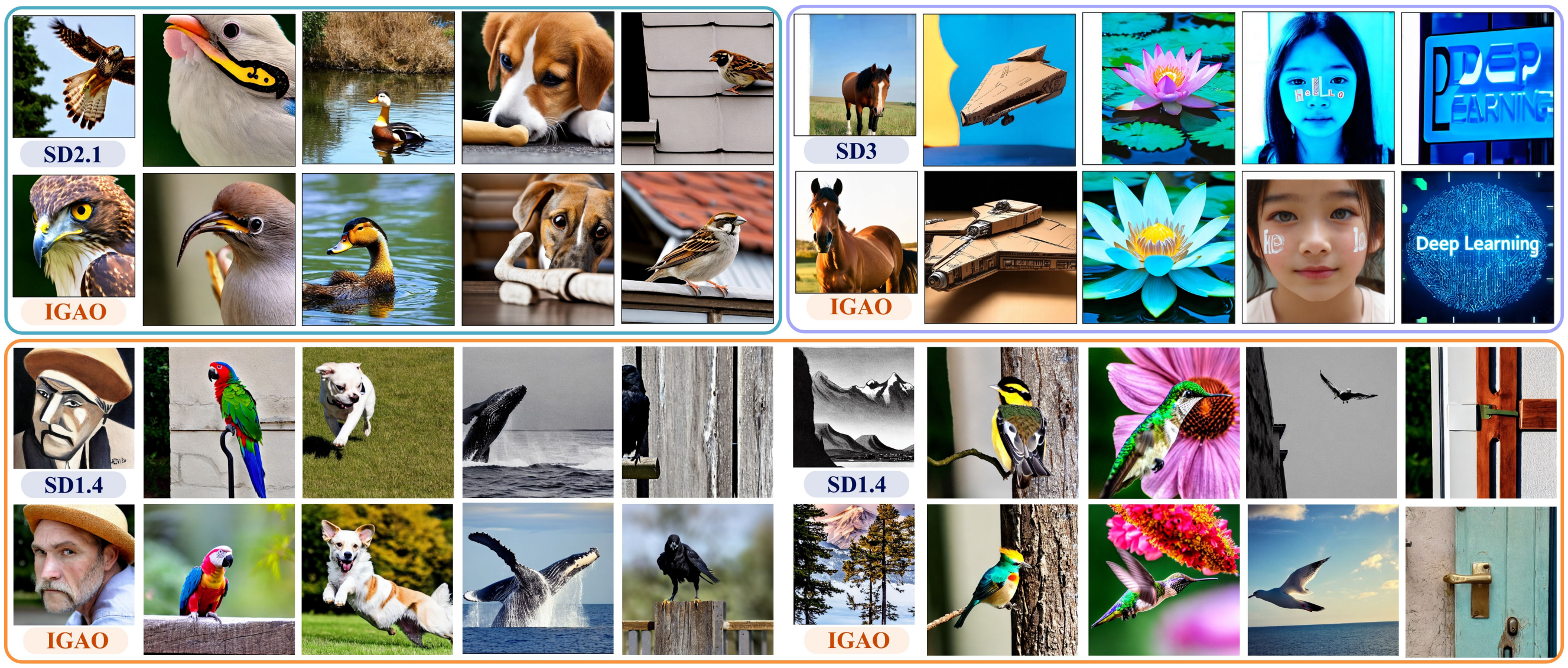}
  \vskip -0.1in
\caption{Qualitative comparisons across SD1.4, SD2.1, and SD3. Each pair compares baseline (top) and IGAO (bottom) generations. }
  \label{fig:vis_sample}
  \vskip -0.15in
\end{figure*}

\begin{table}[t!]
  \centering
  \setlength{\tabcolsep}{6pt}
\caption{
Ablation of the two optimization stages in IGAO on SD1.4 with IPCE and ARNIQA guidance. 
}
  \label{tab:ablate_IGAO_stages}
  \vskip -0.1in
  \resizebox{1.0\linewidth}{!}{
    \begin{tabular}{ccc cc cc}
    \toprule
    & & \multicolumn{5}{c}{\textbf{IGAO with IPCE}} \\  
    \cmidrule(lr){3-7}
    QDNT & CSGR & ARNIQA & CLIPIQA+ & LIQE & IPCE & Aesthetics\\
    \midrule
    \multicolumn{2}{c}{\textit{Base}} & 0.6589 & 0.6722 & 3.7465 & 2.7427 & 5.3684  \\
    \midrule
    $\checkmark$ & $\times$ & 0.6844 & 0.6929 & 3.9888 & 2.8315 & 5.3817  \\
    $\times$ & $\checkmark$ & 0.6809 & 0.6946 & 3.9185 & 2.8484 & 5.3835  \\
    \baserow $\checkmark$ & $\checkmark$ & \textbf{0.6939} & \textbf{0.7020} & \textbf{4.0660} & \textbf{2.8781} & \textbf{5.3988}  \\
    \midrule
    & & \multicolumn{5}{c}{\textbf{IGAO with ARNIQA}} \\ 
    \cmidrule(lr){3-7}
     QDNT & CSGR & ARNIQA & CLIPIQA+ & LIQE & IPCE & Aesthetics\\
    \midrule
    $\checkmark$ & $\times$ & 0.6898 & 0.6939 & 4.0227 & 2.8508 & 5.3929 \\
      $\times$ & $\checkmark$ & 0.6797 & 0.6923 & 3.9440 & 2.8072 & 5.3797  \\
    \baserow $\checkmark$ & $\checkmark$  & \textbf{0.6972} & \textbf{0.7039} & \textbf{4.1082} & \textbf{2.8840} & \textbf{5.4096}  \\
    \bottomrule
    \end{tabular}
  }
  \vskip -0.1in
\end{table}

\subsection{Qualitative Visualization}
\label{sec:vis}
We  visualize gradient modulation in Fig.~\ref{fig:csgs}, showing that CSGR increases the relative contribution of weak gradient regions and reduces the concentration of quality updates in high-response regions, promoting more spatially balanced updates. This is accompanied by reduced boundary artifacts and incomplete regions in Fig.~\ref{fig:csgs}(b), and improved object structures and details in Figs.~\ref{fig:csgs}(a) and (c).
To examine the attention changes during optimization, we visualize both stages in Fig.~\ref{fig:vis_attn}. QDNT redistributes spatial attention responses at initialization, while CSGR adjusts their evolution during denoising, as reflected in the difference maps.
We further compare IGAO with baseline sampling on various diffusion models in Fig.~\ref{fig:vis_sample}. IGAO produces more coherent object structures and finer visual details, particularly in animal anatomy, facial appearance, and object boundaries.
More visualizations are provided in the Supplementary Section 11.

\subsection{Ablation Studies}
\label{sec:ablation}

\noindent\textbf{Contribution of Attention Components.}
We first investigate the impact  of each attention component on quality prediction in Tab.~\ref{tab:ablate_channels}. Spatial coherence (C2) achieves the highest average correlation among individual components, outperforming background context (C0) and foreground semantics (C1), respectively. Combining all three components further improves the average correlation to 0.654, achieving the best results on SD2.1 across both IQA backbones.
These results demonstrate the complementary contributions of all attention components to quality prediction.

\noindent\textbf{Effect of Optimization Stages.}
We evaluate the individual and combined contributions of QDNT and CSGR in Tab.~\ref{tab:ablate_IGAO_stages}. Both stages independently improve perceptual quality, with QDNT yielding larger LIQE gains under both IQA backbones, while CSGR performs better on several metrics, including CLIP-IQA+ and AestheticsScore under IPCE guidance. Combining both stages achieves the best results across all five metrics for both guidance backbones, with LIQE improvements of 8.5\% and 9.7\% over the baseline under IPCE and ARNIQA guidance, respectively.

\begin{table}[t!]
  \centering
  \setlength{\tabcolsep}{6pt}
  \caption{Ablation of attention components for quality prediction.}
  \label{tab:ablate_channels}
  \vskip -0.1in
  \resizebox{1.0\linewidth}{!}{
    \begin{tabular}{ccc cc cc c}
    \toprule
    & & & \multicolumn{2}{c}{\textbf{Stable Diffusion 1.4}} & \multicolumn{2}{c}{\textbf{Stable Diffusion 2.1}} & \\
    \cmidrule(lr){4-5} \cmidrule(lr){6-7} 
    C0 & C1 & C2 & IPCE & ARNIQA & IPCE & ARNIQA & Avg. \\
    \midrule
    $\checkmark$ & $\times$ & $\times$ & 0.6908 & 0.5728 & 0.6837 & 0.5827 & 0.633 \\
    $\times$ & $\checkmark$ & $\times$ & 0.6836 & 0.5463 & 0.6711 & 0.5389 & 0.610 \\
    $\times$ & $\times$ & $\checkmark$ & \underline{0.7147} & \textbf{0.6084} & \underline{0.7033} & 0.5749 & \underline{0.650} \\
    $\checkmark$ & $\checkmark$ & $\times$ & 0.6904 & 0.5419 & 0.6810 & 0.5759 & 0.622 \\
    $\checkmark$ & $\times$ & $\checkmark$ & \textbf{0.7154} & 0.5849 & 0.6998 & \underline{0.5845} & 0.646 \\
    $\times$ & $\checkmark$ & $\checkmark$ & 0.7097 & 0.5905 & 0.6846 & 0.5726 & 0.639 \\
    \baserow $\checkmark$ & $\checkmark$ & $\checkmark$ & 0.7097 & \underline{0.6004} & \textbf{0.7085} & \textbf{0.5958} & \textbf{0.654} \\
    \bottomrule
    \end{tabular}
  }
  \vskip -0.1in
\end{table}

\noindent\textbf{Effectiveness of CSGR Components.}
We evaluate global gradient scaling (GS) and spatial compensation (SC) in Tab.~\ref{tab:ablate_csgs}. 
The two components play distinct roles in quality optimization. 
SC yields more pronounced improvements independently, while GS provides complementary benefits when combined with SC. The full CSGR achieves the best results across all metrics under ARNIQA guidance and three of five metrics under IPCE guidance. 
The combination of both modulations improves quality optimization during sampling while reducing spatial imbalance in latent updates.

\begin{table}[t!]
  \centering
  \setlength{\tabcolsep}{4pt}
  \caption{Ablation of AAMP's pretrained IQA assessment head and training loss within CSGR-only optimization on SD1.4. \textit{Nai. Reg.} employs AAMP as an independently trained regressor.
  }
  \label{tab:ablate_head_and_loss}
  \vskip -0.1in
  \resizebox{1.0\linewidth}{!}{
    \begin{tabular}{lcc ccccc}
    \toprule
    & & & \multicolumn{5}{c}{\textbf{IGAO with IPCE}} \\
    \cmidrule(lr){4-8}
    Method & MSE & Grad & ARNIQA & CLIPIQA+ & LIQE & IPCE & Aesthetics \\
    \midrule
    \multicolumn{3}{c}{\textit{Baseline}} & 0.6589 & 0.6722 & 3.7465 & 2.7427 & 5.3684 \\
    \midrule
    \textit{Nai. Reg.} & $\checkmark$ & $\times$ & 0.6717 & 0.6851 & 3.8464 & 2.8356 & 5.3698 \\
    AAMP & $\checkmark$ & $\times$ & 0.6732 & 0.6877 & 3.9055 & 2.8409 & 5.3777 \\
    \baserow AAMP & $\checkmark$ & $\checkmark$ & \textbf{0.6809} & \textbf{0.6946} & \textbf{3.9185} & \textbf{2.8484} & \textbf{5.3835} \\
    \midrule
    & & & \multicolumn{5}{c}{\textbf{IGAO with ARNIQA}} \\
    \cmidrule(lr){4-8}
    Method & MSE & Grad & ARNIQA & CLIPIQA+ & LIQE & IPCE & Aesthetics \\
    \midrule
    \textit{Nai. Reg.} & $\checkmark$ & $\times$ & 0.6657 & 0.6800 & 3.8226 & 2.7664 & 5.3750 \\
    AAMP & $\checkmark$ & $\times$ & 0.6785 & 0.6888 & 3.9016 & 2.7998 & 5.3740 \\
    \baserow AAMP & $\checkmark$ & $\checkmark$ & \textbf{0.6797} & \textbf{0.6923} & \textbf{3.9440} & \textbf{2.8072} & \textbf{5.3797} \\
    \bottomrule
    \end{tabular}
  }
  \vskip -0.1in
\end{table}

\noindent\textbf{Effect of AAMP Components.}
We evaluate the pretrained IQA head and training objectives in Tab.~\ref{tab:ablate_head_and_loss}. Reusing the IQA head generally outperforms naive regression, while gradient alignment further enhances generation quality under both IPCE and ARNIQA guidance. This highlights the benefits of transferring both quality scores and gradient directions.

%% file: sec/X_suppl.tex
\clearpage
\setcounter{page}{1}
\maketitlesupplementary

\renewcommand{\thefigure}{S\arabic{figure}}
\renewcommand{\thetable}{S\arabic{table}}
\renewcommand{\theequation}{S\arabic{equation}}

\providecommand{\ours}[1]{#1}
\providecommand{\baserow}{}
\providecommand{\dporow}{}
\providecommand{\dplus}[1]{\textsuperscript{\textcolor{green!45!black}{+#1}}}
\providecommand{\dminus}[1]{\textsuperscript{\textcolor{red!70!black}{-#1}}}
\providecommand{\cmark}{\ding{51}}
\providecommand{\xmark}{\ding{55}}

\section{Contents}
This supplementary material is organized as follows:
\begin{itemize}[leftmargin=*]
\item Section~\ref{sec:supp_aamp}: \textbf{Implementation Details.} 	Architecture and implementation details of AAMP and IGAO, including hyperparameter settings and generation configurations;
\item Section~\ref{sec:supp_results}: \textbf{Additional Quantitative Results.} Extended evaluations of perceptual quality, distributional fidelity, and comparisons with decoded IQA guidance.
\item Section~\ref{sec:supp_resource}: \textbf{Resource Usage Analysis.} Analysis of parameters, memory usage, computational cost, and inference latency.
\item Section~\ref{sec:supp_vis}: \textbf{Additional Visualizations.} Visualization of gradient rebalancing, attention evolution, and qualitative comparisons across IQA backbones.
\item Section~\ref{sec:supp_ablation}: \textbf{Additional Experimental Studies.} Cross-backbone transfer, hyperparameter sensitivity, and comparisons with naive score regression.

\end{itemize}

\section{Implementation Details}
\label{sec:supp_aamp}

\subsection{Structured Attention Extraction}

The extraction of structured attention representations $\mathcal{A}^t \in \mathbb{R}^{3 \times H \times W}$ is adapted to different diffusion architectures.
\begin{itemize}[leftmargin=*]
    \item \textbf{UNet-based Models (SD1.4 / SD2.1):} We aggregate cross-attention and self-attention maps from the upsampling, downsampling, and middle blocks of the UNet at a spatial resolution of $16 \times 16$.
    \item \textbf{Transformer-based Models (SD3):} We extract the attention maps from MMDiT blocks with indices 5–12 at a spatial resolution of $32 \times 32$.
\end{itemize}
For foreground selection, we apply Otsu thresholding to the cross-attention maps of content tokens and select the token with the largest foreground area. 
Its foreground mask defines the spatial region \(\Omega_t\) for self-attention aggregation weighted by cross-attention responses.

\begin{figure*}[t]  
  \centering
  \includegraphics[width=0.95\linewidth]{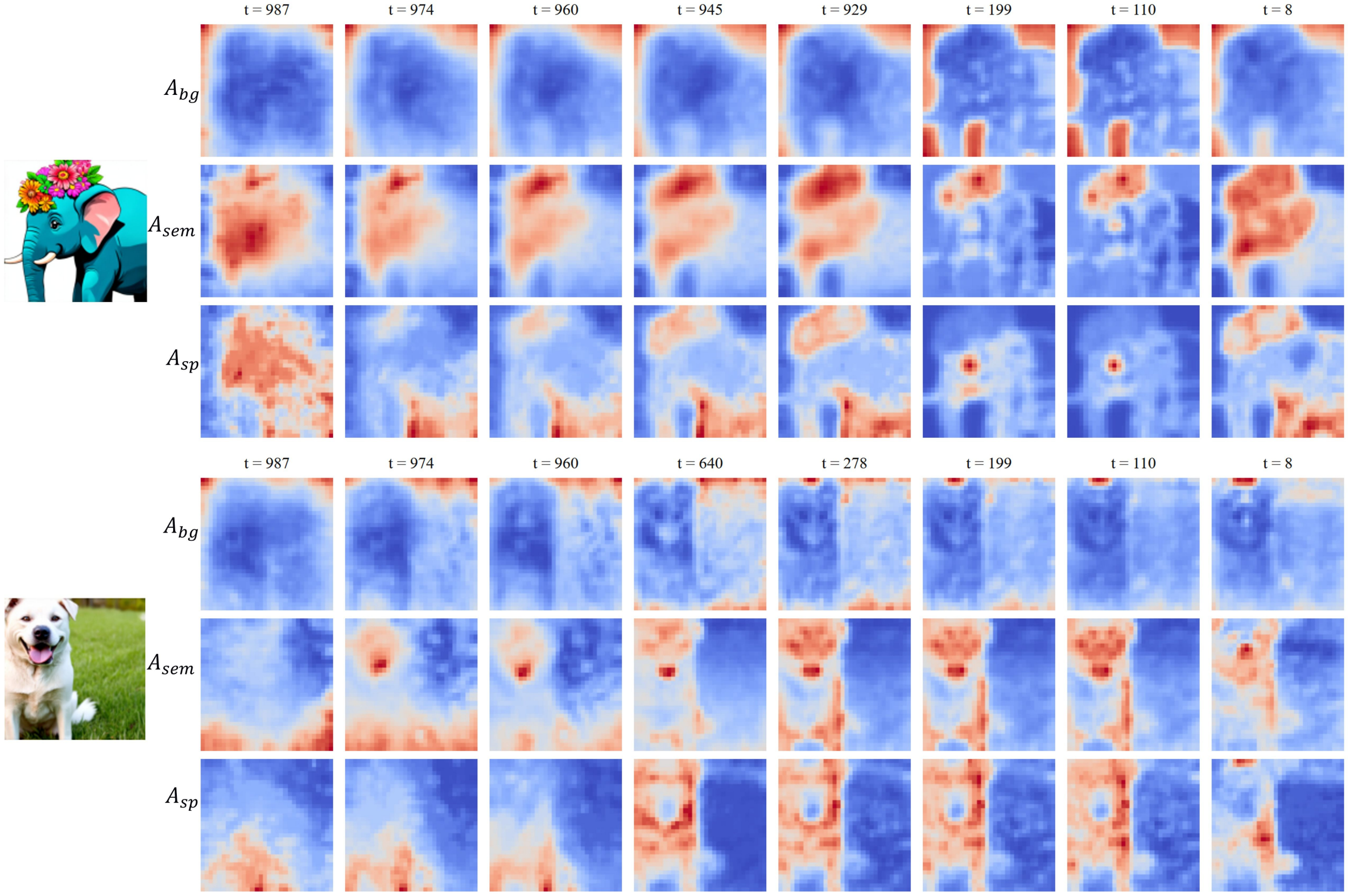}
  \vskip -0.1in
\caption{\textbf{Structured attention across timesteps.} For each example, the leftmost image shows the final generation, while the three rows visualize background context ($A_{\mathrm{bg}}$), foreground semantics ($A_{\mathrm{sem}}$), and spatial coherence ($A_{\mathrm{sp}}$) at selected timesteps.}
\label{fig:supp_stru_attn_1}
  \vskip -0.15in
\end{figure*}

\begin{figure*}[t]
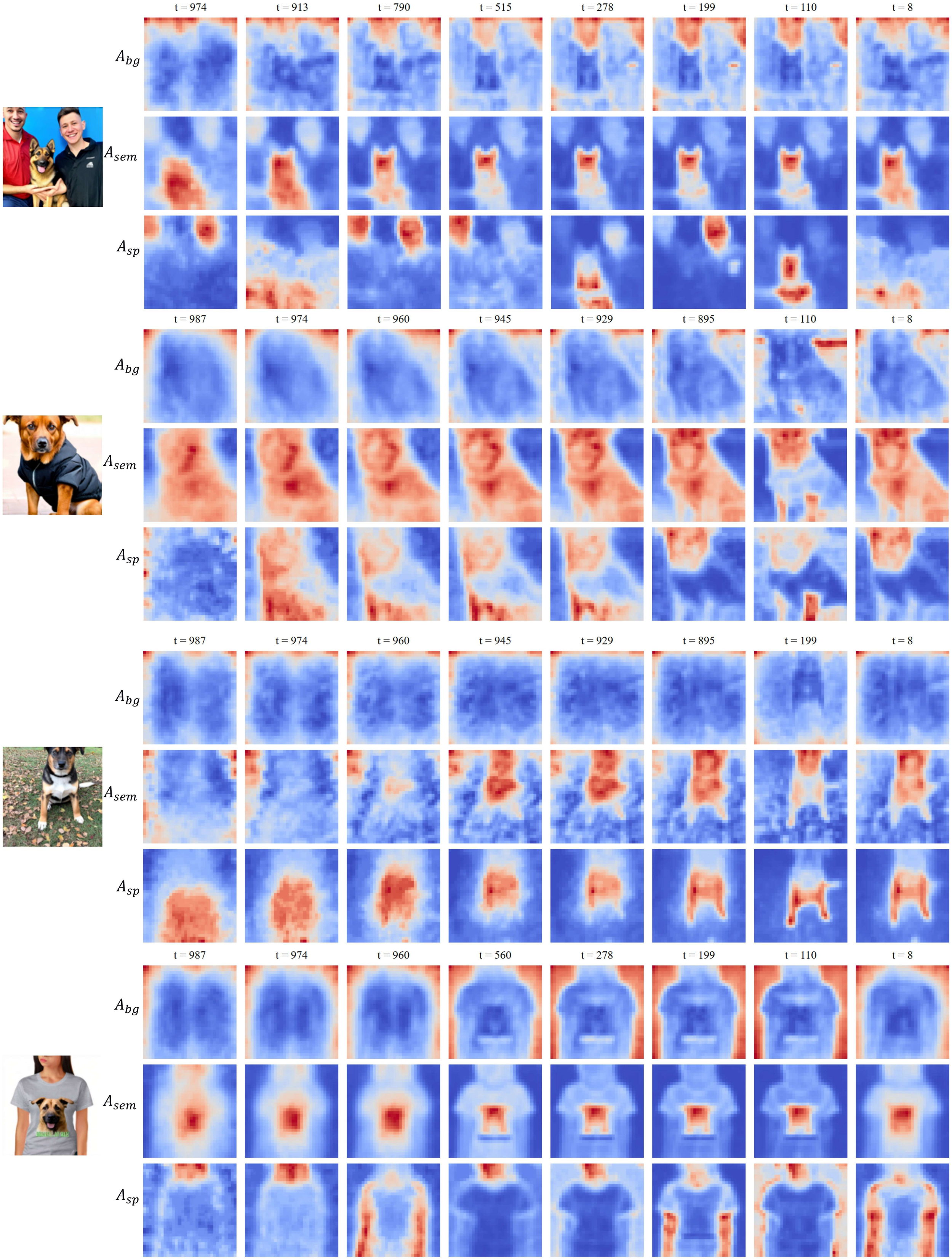
  
  \centering
  \includegraphics[width=0.95\linewidth]{fig/supp_attn_timeline_2.pdf}
  \includegraphics[width=0.95\linewidth]{fig/supp_attn_timeline_3.pdf}
  \vskip -0.1in
\caption{\textbf{Additional visualizations of structured attention across timesteps.} For each example, the leftmost image shows the final generation, while the three rows visualize background context ($A_{\mathrm{bg}}$), foreground semantics ($A_{\mathrm{sem}}$), and spatial coherence ($A_{\mathrm{sp}}$) at selected timesteps, progressing from early to late generative stages.}
\label{fig:supp_stru_attn_2}
  \vskip -0.15in
\end{figure*}

As illustrated in Fig.~\ref{fig:supp_stru_attn_1} and Fig.~\ref{fig:supp_stru_attn_2}, the three attention components exhibit distinct yet complementary patterns throughout generation. Background context ($A_{\mathrm{bg}}$) captures broad spatial responses, while foreground semantics ($A_{\mathrm{sem}}$) progressively highlights subject regions, and spatial coherence ($A_{\mathrm{sp}}$) reflects evolving structural relationships. Despite variations across timesteps, these representations preserve informative semantic and spatial cues, supporting their use for perceptual quality prediction at intermediate  stages.

\begin{figure}[t]  
  \centering
  \includegraphics[width=\linewidth]{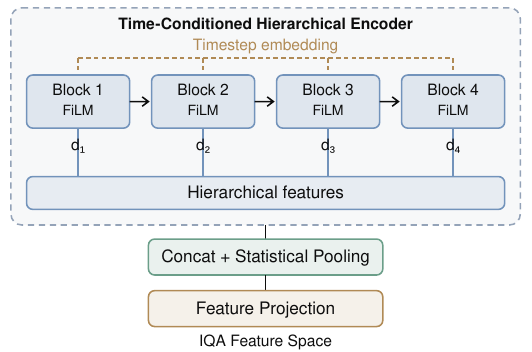}
  \vskip -0.1in
\caption{\textbf{Architecture of AAMP.} Hierarchical attention features extracted by timestep-conditioned convolutional blocks are aggregated through statistical pooling and projected into the pretrained IQA feature space.}
\label{fig:supp_aamp_arch}
\end{figure}

\subsection{AAMP Architecture Details}

Given the structured attention representation $\mathcal A^t\in\mathbb R^{C_{\mathrm{in}}\times H\times W}$ and diffusion timestep $t$, AAMP employs a timestep-conditioned multi-scale encoder to extract hierarchical attention features. These features are aggregated through statistical pooling and projected into the feature space of a pretrained IQA model. The resulting representation is evaluated by the frozen assessment head to predict perceptual quality without decoding intermediate images. The overall pipeline is formulated as
\begin{equation}
\begin{aligned}
\mathbf F_a^t &= \mathcal P_\theta(\mathcal A^t,t)\\
&= \mathrm{Proj}_b\big(
\mathrm{StatPool}(
\mathrm{Enc}_\theta(\mathcal A^t,t))
\big),\\
\hat Q_a^t &= \mathcal H(\mathbf F_a^t;\mathbf c_P),
\end{aligned}
\label{eq:aamp_pipeline}
\end{equation}
where $\mathrm{Enc}_\theta$ denotes the time-conditioned hierarchical encoder, $\mathrm{StatPool}$ aggregates channel-wise statistics, and $\mathrm{Proj}_b$ denotes backbone-specific feature projection. The frozen assessment head $\mathcal H$ incorporates prompt features $\mathbf c_P$ for text-aware IQA models, which are omitted from subsequent notation for simplicity.

\begin{table}[t!]
  \centering
  \setlength{\tabcolsep}{4pt}
  \caption{IQA backbones used for AAMP training. $D_{\mathrm{IQA}}$ denotes image feature dimension, and Text Source specifies the text features used by the frozen assessment head.}
  \label{tab:supp_iqa_compat}
  \vskip -0.1in
  \resizebox{1.0\linewidth}{!}{
    \begin{tabular}{lccc}
    \toprule
    IQA Backbone & $D_{\mathrm{IQA}}$ & Text Source & IQA Training Data \\
    \midrule
    ARNIQA & 4096 & -- & KonIQ-10k \\
    IPCE & 2048 & Prompt & AGIQA-3K \\
    LIQE & 7680 & Fixed templates & KonIQ-10k \\
    CAGIQA & 512 & Learned prompt & AGIQA-3K \\
    AMFNet & 1024 & Prompt & AGIQA-3K \\
    \bottomrule
    \end{tabular}
  }
  \vskip -0.1in
\end{table}


\noindent\textbf{Time-Conditioned Attention Encoding.}
As illustrated in Fig.~\ref{fig:supp_aamp_arch}, the encoder $\mathrm{Enc}_\theta$ consists of $L$ cascaded depthwise convolutional blocks with output channels $\{c_l\}_{l=1}^{L}$. Each block applies depthwise convolution, batch normalization, and pointwise projection with LeakyReLU activation, preserving the spatial resolution. To account for temporal variations in attention, the diffusion timestep is embedded into $\mathbf e_t\in\mathbb R^{d_t}$ through sinusoidal encoding and a two-layer MLP. Feature-wise Linear Modulation (FiLM) is applied after batch normalization in each block:
\begin{equation}
\tilde{\mathbf h}^{(l)}
=\left(1+\boldsymbol\gamma^{(l)}(\mathbf e_t)\right)
\odot\mathbf h^{(l)}
+\boldsymbol\beta^{(l)}(\mathbf e_t),
\end{equation}
where $\mathbf h^{(l)}$ denotes the output of batch normalization in the $l$-th block before FiLM modulation, and $\boldsymbol\gamma^{(l)}$ and $\boldsymbol\beta^{(l)}$ are channel-wise scale and shift parameters predicted from the timestep embedding. The features are obtained as
\begin{equation}
\mathbf d_l=\mathcal B_l(\mathbf d_{l-1},\mathbf e_t),
\quad \mathbf d_0=\mathcal A^t,
\end{equation}
where $\mathcal B_l$ denotes the $l$-th time-conditioned convolutional block and $\mathbf d_l\in\mathbb R^{c_l\times H\times W}$. The hierarchical encoding yields attention features with different receptive fields conditioned on the diffusion timestep:
\begin{equation}
\mathrm{Enc}_\theta(\mathcal A^t,t)=\{\mathbf d_l\}_{l=1}^{L}.
\end{equation}

\noindent\textbf{Statistical Pooling and Feature Projection.}
The multi-scale features $\{\mathbf d_l\}_{l=1}^{L}$ are concatenated into $\mathbf R=\operatorname{Concat}(\mathbf d_1,\ldots,\mathbf d_L)\in\mathbb R^{C\times H\times W}$, where $C=\sum_{l=1}^{L}c_l$. We compute the channel-wise mean and standard deviation at each spatial location, preserving their spatial distributions. The resulting statistical maps are concatenated, flattened, and linearly projected into the target IQA feature space:
\begin{equation}
\mathbf F_a^t=
\mathbf W_p\operatorname{Flatten}
\left([\boldsymbol\mu(\mathbf R),
\boldsymbol\sigma(\mathbf R)]\right)
+\mathbf b_p
.
\end{equation}
The projection produces a feature representation compatible with the frozen IQA assessment head.

\noindent\textbf{Compatibility with IQA Backbones.}
We train a separate AAMP for each pretrained IQA backbone, matching its feature dimensionality to the corresponding frozen assessment head. 
Tab.~\ref{tab:supp_iqa_compat} summarizes the configurations of the adopted IQA backbones.

\subsection{Training Details}
\noindent\textbf{Training Data and Preprocessing.} 
We construct training samples using 10,000 prompts from LAION-COCO, pairing intermediate attention representations with IQA features and quality scores extracted from the corresponding final images. The dataset is divided by prompt identity into training and validation sets at a 4:1 ratio. The validation set is used for checkpoint selection, and all downstream generation optimization experiments are conducted on separate evaluation datasets with no prompt overlap with the AAMP training or validation sets. Per-channel attention maps are normalized to [0, 1]. Only AAMP is optimized, while the pretrained IQA and diffusion models remain frozen.

\noindent\textbf{Implementation Settings.}
We use $C_{\mathrm{in}}=3$, $L=4$, channel dimensions $(c_1,c_2,c_3,c_4)=(16,32,64,128)$, convolution kernel size $k=3$, and timestep embedding dimension $d_t=256$, yielding $C=240$ channels for statistical pooling.

\noindent\textbf{Training Configuration.}
We train AAMP for 100 epochs using AdamW with a learning rate of
$5 \times 10^{-4}$, a weight decay of $10^{-4}$, and a batch size
of 256, and a gradient alignment weight of \(\lambda=0.1\). The checkpoint with the highest average of SRCC and PLCC on the validation set is selected and kept frozen for all subsequent generation optimization experiments. The training procedure is summarized
in Alg.~\ref{alg:supp_aamp}.

\begin{table}[t]
\centering
\caption{Generation and IGAO optimization configurations.}
\label{tab:supp_igao_hparams}
\vskip -0.1in
  \resizebox{1.0\linewidth}{!}{
\begin{tabular}{lccc}
\toprule
\textbf{Configuration} & \textbf{SD1.4} & \textbf{SD2.1} & \textbf{SD3} \\
\midrule
Precision              & Float16        & Float16        & Bfloat16       \\
Denoising steps        & 50             & 50             & 28             \\
CFG scale              & 7.5            & 7.5            & 4.5            \\
\midrule
\baserow \multicolumn{4}{l}{\textit{QDNT (Stage I)}} \\
Threshold $\tau_q$     & \multicolumn{3}{c}{75th of IQA score distribution} \\
Transport $\alpha$     & \multicolumn{3}{c}{0.01} \\
Rounds $N_{\max}$ / Steps $K_{\max}$ & \multicolumn{3}{c}{5 / 5} \\
\midrule
\baserow \multicolumn{4}{l}{\textit{CSGR (Stage II)}} \\
Guided window          & \multicolumn{3}{c}{First 10 denoising steps} \\
Initial step size $\eta_0$ & \multicolumn{3}{c}{10} \\
\bottomrule
\end{tabular}
  }
  \vskip -0.1in
\end{table}

\begin{algorithm}[t]
\caption{Training of AAMP}
\label{alg:supp_aamp}
\textbf{Input:} Prompts $\mathcal{P}$; diffusion model $\mathcal{D}$; frozen IQA encoder $\mathcal{E}_i$ and head $\mathcal{H}$; timesteps $\mathcal{T}$; loss weight $\lambda$; epochs $E$. \\
\textbf{Output:} {Trained projector $\mathcal{P}_{\theta^*}$.}
\BlankLine
\textbf{Training Pair Construction}\;
Initialize training set $\mathcal{S}\leftarrow\emptyset$\;
\ForEach{$P\in\mathcal{P}$}{
    Generate $I_0$ and extract $\{\mathcal{A}^t\}_{t\in\mathcal{T}}$ using $\mathcal{D}$\;
    $\mathbf{F}_i\leftarrow \mathcal{E}_i(I_0)$; \quad $Q_i\leftarrow\mathcal{H}(\mathbf{F}_i)$\;
    $\mathbf{g}_i\leftarrow\nabla_{\mathbf{F}_i}Q_i$\;
    Store $\{(\mathcal{A}^t,t,\mathbf{F}_i,Q_i,\mathbf{g}_i)\}_{t\in\mathcal{T}}$ in $\mathcal{S}$\;
}
\BlankLine
\textbf{AAMP Optimization}\;
Initialize $\theta$ and best score $s^*\leftarrow-\infty$\;
\For{$e=1,\ldots,E$}{
    \ForEach{training batch}{
        $\mathbf{F}_a\leftarrow\mathcal{P}_\theta(\mathcal{A}^t,t)$\;
        $\hat Q_a\leftarrow\mathcal{H}(\mathbf{F}_a)$; \quad $\mathbf{g}_a\leftarrow\nabla_{\mathbf{F}_a}\hat Q_a$\;
        Compute $\mathcal{L}_p$ from score and gradient\;
        Update $\theta$ using AdamW while keeping $\mathcal{E}_i$ and $\mathcal{H}$ frozen\;
    }
    Compute $s\leftarrow(\mathrm{SRCC}+\mathrm{PLCC})/2$ on validation  set\;
    \If{$s>s^*$}{
        $s^*\leftarrow s$; \quad $\theta^*\leftarrow\theta$\;
    }
}
\Return{$\mathcal{P}_{\theta^*}$}\;
\end{algorithm}

\subsection{IGAO Inference Settings}
Tab.~\ref{tab:supp_igao_hparams} summarizes the inference hyperparameters of IGAO. We normalize IQA scores to $[0,1]$ based on the label range of each backbone's training dataset. For QDNT, the quality threshold $\tau_q$ is set to the 75th percentile of each backbone's normalized score distribution over the full dataset.
We use a transport strength of \(\alpha=0.01\), with at most \(K_{\max}=5\) optimization steps per round and \(N_{\max}=5\) rounds. If no candidate satisfies the threshold, the minimum-loss candidate from the pool \(\mathcal B\) is selected. CSGR guides the first 10 denoising steps, with a step size that is initialized to \(\eta_0=10\) and decays linearly as follows
\[
\eta_i=\eta_0\left(1-\frac{i}{|\mathcal T_{\mathrm{guide}}|}\right).
\]

\begin{table*}[t]
  \caption{Perceptual quality across diffusion architectures. The superscripts denote instance-level relative gains $R_i$ (\%; green: increase; red: decrease). ``+'' denotes IGAO with IQA-specific AAMP.}
  \label{tab:supp_quality_ri}
  \vskip -0.1in
  \centering
  \resizebox{1.0\textwidth}{!}{%
  \setlength{\tabcolsep}{5.5pt}
  \begin{tabular}{@{}l c c c c c c c c c@{}}
    \toprule
    & \multicolumn{5}{c}{Traditional Image Quality Assessment}
    & \multicolumn{4}{c}{Human Preference Model} \\
    \cmidrule(lr){2-6} \cmidrule(lr){7-10}
    Models & IPCE & CAGIQA & ARNIQA & CLIPIQA+ & LIQE
    & Aesthetics & HPSv2 & PickScore & ImageReward \\
    \midrule
    SD1.4 & 2.743 & 2.083 & 0.659 & 0.672 & 3.747
    & 5.3684 & 0.2460 & 21.1022 & 0.0167 \\
    \dporow \quad +\ours{IPCE}
    & 2.878\dplus{6.5} & 2.284\dplus{9.5}
    & 0.694\dplus{6.2} & 0.702\dplus{4.4}
    & 4.066\dplus{14.5} & 5.3988\dplus{0.6}
    & 0.2557\dplus{3.9} & 21.1645\dplus{0.3}
    & 0.2118\dplus{1170.8} \\
    \dporow \quad +\ours{CAGIQA}
    & 2.897\dplus{5.6} & 2.353\dplus{18.5}
    & 0.686\dplus{4.1} & 0.702\dplus{4.4}
    & 4.033\dplus{7.6} & 5.3747\dplus{0.1}
    & 0.2570\dplus{4.5} & 21.2596\dplus{0.7}
    & 0.2434\dplus{1360.3} \\
    \dporow \quad +\ours{ARNIQA}
    & 2.884\dplus{5.2} & 2.324\dplus{11.2}
    & 0.697\dplus{5.8} & 0.704\dplus{4.7}
    & 4.108\dplus{15.4} & 5.4096\dplus{0.8}
    & 0.2544\dplus{3.4} & 21.1527\dplus{0.2}
    & 0.1778\dplus{966.9} \\

    \dporow \quad +\ours{LIQE}
    & 2.862\dplus{4.4} & 2.319\dplus{11.2}
    & 0.691\dplus{4.9} & 0.698\dplus{3.8}
    & 4.057\dplus{8.3} & 5.3818\dplus{0.3}
    & 0.2523\dplus{2.6} & 21.1883\dplus{0.4}
    & 0.1716\dplus{125.3} \\
    \dporow \quad +\ours{AMFNet}
    & 2.848\dplus{3.8} & 2.244\dplus{7.4}
    & 0.686\dplus{4.1} & 0.698\dplus{3.8}
    & 4.026\dplus{7.4} & 5.3779\dplus{0.2}
    & 0.2537\dplus{3.1} & 21.1811\dplus{0.4}
    & 0.1594\dplus{121.5} \\
    \hline
    SD2.1 & 2.755 & 2.133 & 0.665 & 0.703 & 3.810
    & 5.5098 & 0.2547 & 21.3328 & 0.1880 \\
    \dporow \quad +\ours{IPCE}
    & 2.858\dplus{5.1} & 2.338\dplus{14.2}
    & 0.692\dplus{4.6} & 0.723\dplus{3.6}
    & 4.153\dplus{13.6} & 5.5334\dplus{0.6}
    & 0.2610\dplus{3.5} & 21.4151\dplus{0.4}
    & 0.3481\dplus{112.4} \\
    \dporow \quad +\ours{CAGIQA}
    & 2.858\dplus{4.7} & 2.309\dplus{12.3}
    & 0.683\dplus{3.1} & 0.721\dplus{3.1}
    & 4.070\dplus{10.2} & 5.5169\dplus{0.3}
    & 0.2605\dplus{3.0} & 21.4214\dplus{0.5}
    & 0.2933\dplus{181.1} \\
    \dporow \quad +\ours{ARNIQA}
    & 2.845\dplus{4.4} & 2.278\dplus{10.2}
    & 0.684\dplus{3.5} & 0.721\dplus{3.4}
    & 4.100\dplus{12.6} & 5.5290\dplus{0.5}
    & 0.2611\dplus{3.4} & 21.4204\dplus{0.5}
    & 0.3133\dplus{18.0} \\
    \dporow \quad +\ours{LIQE}
    & 2.893\dplus{6.7} & 2.394\dplus{17.5}
    & 0.704\dplus{6.6} & 0.737\dplus{6.0}
    & 4.322\dplus{20.6} & 5.5521\dplus{1.0}
    & 0.2621\dplus{4.1} & 21.4631\dplus{0.7}
    & 0.4185\dplus{252.7} \\
    \dporow \quad +\ours{AMFNet}
    & 2.839\dplus{4.3} & 2.267\dplus{10.0}
    & 0.680\dplus{2.6} & 0.717\dplus{2.6}
    & 4.023\dplus{9.8} & 5.5117\dplus{0.2}
    & 0.2600\dplus{2.8} & 21.3789\dplus{0.3}
    & 0.2922\dplus{17.3} \\
    \hline
    SD3 & 2.850 & 2.258 & 0.691 & 0.711 & 4.574
    & 5.3366 & 0.2770 & 21.9556 & 0.9587 \\
    \dporow \quad +\ours{IPCE}
    & 2.943\dplus{4.3} & 2.339\dplus{7.0}
    & 0.704\dplus{2.6} & 0.717\dplus{1.7}
    & 4.578\dplus{2.0} & 5.3883\dplus{1.2}
    & 0.2823\dplus{2.5} & 22.0903\dplus{0.7}
    & 1.0368\dplus{158.6} \\
    \dporow \quad +\ours{CAGIQA}
    & 2.905\dplus{3.0} & 2.341\dplus{7.1}
    & 0.697\dplus{1.4} & 0.717\dplus{1.6}
    & 4.599\dplus{2.3} & 5.3687\dplus{0.8}
    & 0.2792\dplus{1.3} & 21.9930\dplus{0.2}
    & 0.9947\dplus{40.7} \\
    \dporow \quad +\ours{ARNIQA}
    & 2.908\dplus{3.0} & 2.320\dplus{6.2}
    & 0.704\dplus{2.6} & 0.719\dplus{2.1}
    & 4.641\dplus{4.4} & 5.3784\dplus{1.0}
    & 0.2793\dplus{1.3} & 22.0149\dplus{0.3}
    & 0.9943\dplus{101.4} \\
    \dporow \quad +\ours{LIQE}
    & 2.951\dplus{4.7} & 2.331\dplus{6.5}
    & 0.706\dplus{3.0} & 0.724\dplus{2.8}
    & 4.662\dplus{5.1} & 5.4301\dplus{2.0}
    & 0.2811\dplus{2.0} & 22.0798\dplus{0.6}
    & 0.9888\dplus{98.1} \\
    \dporow \quad +\ours{AMFNet}
    & 2.922\dplus{3.6} & 2.314\dplus{5.9}
    & 0.701\dplus{2.2} & 0.719\dplus{2.1}
    & 4.610\dplus{3.2} & 5.3890\dplus{1.2}
    & 0.2805\dplus{1.8} & 22.0277\dplus{0.4}
    & 1.0071\dplus{73.2} \\

    \bottomrule
  \end{tabular}%
  }
  \vspace{-1mm}
\end{table*}

\begin{figure*}[t]  
  \centering
  \includegraphics[width=1.0\linewidth]{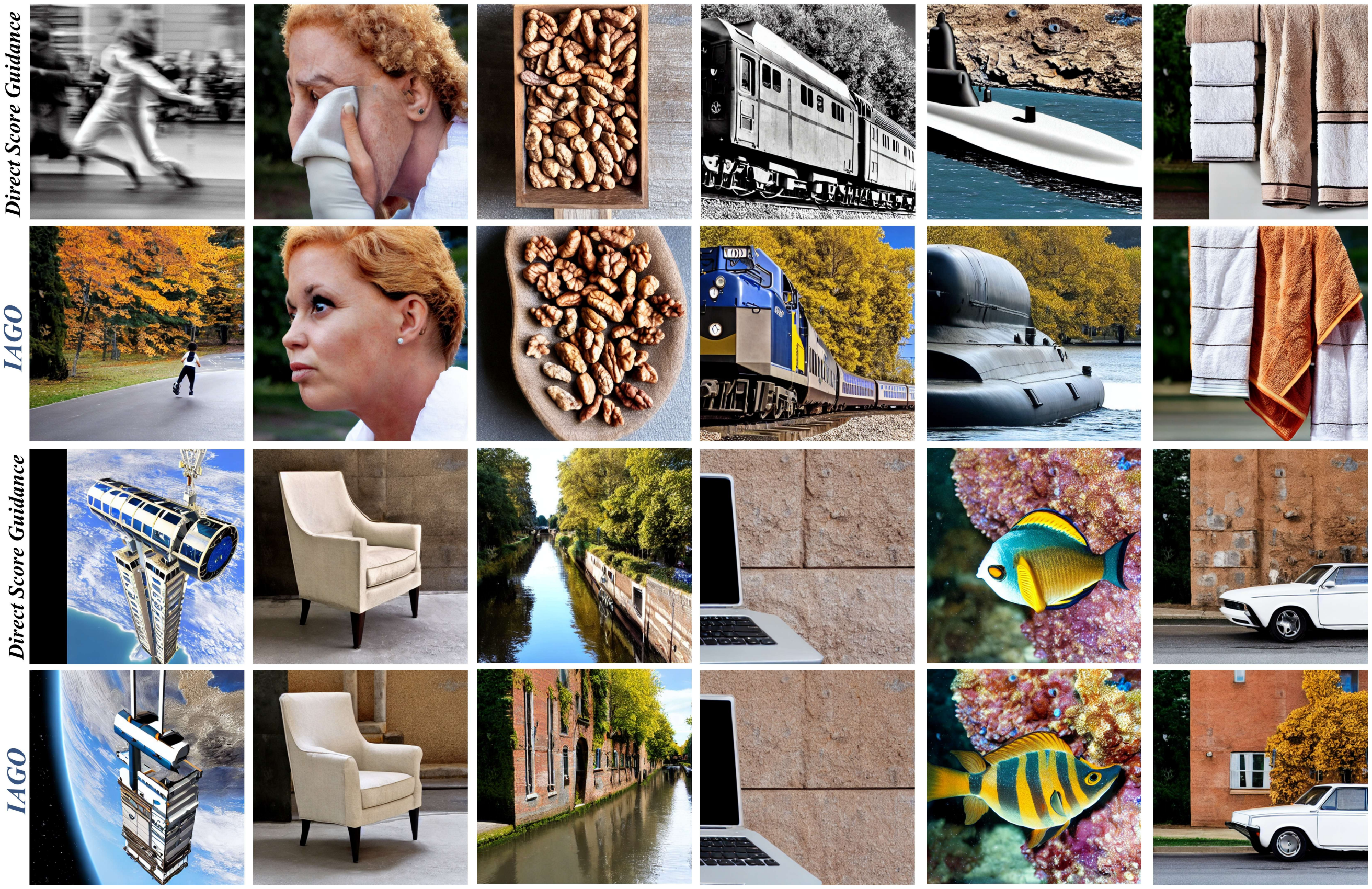}
  \vskip -0.1in
\caption{\textbf{Visual comparison of direct score guidance and IGAO.} Within each two-row block, the upper row shows generations guided by the naive score regressor, while the lower row shows results obtained by IGAO with IPCE-specific AAMP. IGAO generally produces more coherent spatial structures and improved visual details across diverse scenes.}
\label{fig:supp_naive_vis}
  \vskip -0.15in
\end{figure*}
\section{Additional Quantitative Results}
\label{sec:supp_results}

\subsection{Instance-Level Quality Improvement}
We evaluate quality improvements on paired images generated from identical prompts and initial noise seeds. Beyond the dataset-level relative gain $R_g$ reported in Tab.~\ref{tab:enh_per_quality} of the main paper, we quantify the average relative improvement across individual samples using the instance-level gain $R_i$:
\begin{equation}
R_i = \frac{1}{N}\sum_{i=1}^{N}
\frac{f(x_i')-f(x_i)}{|f(x_i)|},
\end{equation}
where $f(\cdot)$ denotes a quality or preference metric, and $x_i$ and $x_i'$ are the corresponding baseline and enhanced images. Unlike $R_g$, which measures the relative change in average quality, $R_i$ averages relative changes across individual samples, with percentage results reported in Tab.~\ref{tab:supp_quality_ri}.

IGAO achieves broadly positive instance-level gains across diffusion architectures and IQA backbones. Notably, IGAO with LIQE-specific AAMP on SD2.1 yields instance-level gains of 17.5\%, 20.6\%, and 4.1\% in CAGIQA, LIQE, and HPSv2, respectively, compared with the corresponding dataset-level gains of 12.2\%, 13.5\%, and 2.9\%. These results complement the dataset-level evaluation, demonstrating that IGAO also achieves positive average relative improvements across individual generations. The larger instance-level gains suggest that IGAO may be particularly beneficial for samples with lower initial quality, whose relative improvements can be underrepresented in dataset-level evaluation.

\begin{table*}[t]
\centering
\caption{FID, sFID, IS, Precision, and Recall on ImageNet-512 and
MS COCO-512. 
``+'' denotes IGAO with IQA-specific AAMP.
Superscripts denote relative improvements (\%) over each backbone. $\dagger$ and $\ddagger$ indicate SD1.4- and SD1.5-based methods, respectively.}
\label{tab:supp_fid_is}
\vskip -0.1in
\resizebox{0.98\textwidth}{!}{%
\setlength{\tabcolsep}{4pt}
\begin{tabular}{@{}l | c c c c c | c c c c c @{}}
\toprule
\multicolumn{6}{@{}l}{\textbf{Class-Conditional ImageNet 512$\times$512}} & \multicolumn{5}{l@{}}{\textbf{MS COCO 512$\times$512}} \\
\midrule
Model & FID$\downarrow$ & sFID$\downarrow$ & IS$\uparrow$ & Precision$\uparrow$ & Recall$\uparrow$ & FID$\downarrow$ & sFID$\downarrow$ & IS$\uparrow$ & Precision$\uparrow$ & Recall$\uparrow$ \\
\midrule
PAG$^\dagger$ & 16.98 & 28.16 & 150.60 & 0.829 & 0.335 & 24.81 & 128.91 & 36.97 & 0.609 & 0.351 \\
DiffDPO$^\ddagger$ & 17.59 & 30.54 & 156.12 & 0.840 & 0.310 & 24.37 & 118.39 & 37.91 & 0.620 & 0.359 \\
\midrule
SD1.4 & 17.00 & 28.19 & 150.04 & 0.831 & 0.333 & 25.05 & 129.14 & 37.52 & 0.606 & 0.341 \\
\dporow \quad +\ours{IPCE} & 15.76\dplus{7.3} & 26.87\dplus{4.7} & 147.49\dminus{1.7} & 0.839\dplus{1.0} & 0.341\dplus{2.4} & 21.93\dplus{12.5} & 107.88\dplus{16.5} & 37.83\dplus{0.8} & 0.635\dplus{4.8} & 0.380\dplus{11.4} \\
\dporow \quad +\ours{CAGIQA} & 16.41\dplus{3.5} & 26.78\dplus{5.0} & 150.73\dplus{0.5} & 0.839\dplus{1.0} & 0.339\dplus{1.8} & 21.20\dplus{15.4} & 88.27\dplus{31.7} & 39.52\dplus{5.3} & 0.642\dplus{5.9} & 0.389\dplus{14.1} \\
\dporow \quad +\ours{ARNIQA} & 16.41\dplus{3.5} & 27.03\dplus{4.1} & 150.06 & 0.832\dplus{0.1} & 0.313\dminus{6.0} & 22.81\dplus{8.9} & 106.73\dplus{17.4} & 37.67\dplus{0.4} & 0.633\dplus{4.5} & 0.392\dplus{15.0} \\
\dporow \quad +\ours{LIQE} & 16.60\dplus{2.4} & 28.10\dplus{0.3} & 149.49\dminus{0.4} & 0.842\dplus{1.3} & 0.323\dminus{3.0} & 22.05\dplus{12.0} & 88.96\dplus{31.1} & 38.98\dplus{3.9} & 0.638\dplus{5.3} & 0.386\dplus{13.2} \\
\dporow \quad +\ours{AMFNet} & 16.55\dplus{2.6} & 27.88\dplus{1.1} & 151.94\dplus{1.3} & 0.843\dplus{1.4} & 0.324\dminus{2.7} & 22.46\dplus{10.3} & 106.28\dplus{17.7} & 38.58\dplus{2.8} & 0.634\dplus{4.6} & 0.384\dplus{12.6} \\
\midrule
SD2.1 & 17.45 & 30.37 & 107.53 & 0.853 & 0.300 & 25.82 & 121.88 & 37.55 & 0.626 & 0.337 \\
\dporow \quad +\ours{IPCE} & 16.60\dplus{4.9} & 28.79\dplus{5.2} & 153.77\dplus{43.0} & 0.848\dminus{0.6} & 0.319\dplus{6.3} & 22.35\dplus{13.4} & 94.65\dplus{22.3} & 37.66\dplus{0.3} & 0.648\dplus{3.5} & 0.376\dplus{11.6} \\
\dporow \quad +\ours{CAGIQA} & 17.41\dplus{0.2} & 27.86\dplus{8.3} & 134.22\dplus{24.8} & 0.807\dminus{5.4} & 0.349\dplus{16.3} & 22.74\dplus{11.9} & 87.86\dplus{27.9} & 38.15\dplus{1.6} & 0.631\dplus{0.8} & 0.392\dplus{16.3} \\
\dporow \quad +\ours{ARNIQA} & 16.58\dplus{5.0} & 28.38\dplus{6.6} & 153.17\dplus{42.4} & 0.844\dminus{1.1} & 0.337\dplus{12.3} & 22.72\dplus{12.0} & 99.45\dplus{18.4} & 37.21\dminus{0.9} & 0.621\dminus{0.8} & 0.379\dplus{12.5} \\
\dporow \quad +\ours{LIQE} & 16.87\dplus{3.3} & 29.64\dplus{2.4} & 150.77\dplus{40.2} & 0.843\dminus{1.2} & 0.310\dplus{3.3} & 22.17\dplus{14.1} & 79.51\dplus{34.8} & 38.00\dplus{1.2} & 0.646\dplus{3.2} & 0.377\dplus{11.9} \\
\dporow \quad +\ours{AMFNet} & 17.19\dplus{1.5} & 30.29\dplus{0.3} & 163.05\dplus{51.6} & 0.850\dminus{0.4} & 0.301\dplus{0.3} & 23.23\dplus{10.0} & 97.76\dplus{19.8} & 37.03\dminus{1.4} & 0.649\dplus{3.7} & 0.373\dplus{10.7} \\
\midrule
SD3 & 20.21 & 32.03 & 178.68 & 0.850 & 0.234 & 23.37 & 51.38 & 42.39 & 0.721 & 0.379 \\
\dporow \quad +\ours{IPCE} & 19.68\dplus{2.6} & 31.52\dplus{1.6} & 178.20\dminus{0.3} & 0.853\dplus{0.4} & 0.233\dminus{0.4} & 23.18\dplus{0.8} & 50.86\dplus{1.0} & 41.71\dminus{1.6} & 0.721 & 0.381\dplus{0.5} \\
\dporow \quad +\ours{CAGIQA} & 19.57\dplus{3.2} & 31.90\dplus{0.4} & 177.21\dminus{0.8} & 0.848\dminus{0.2} & 0.245\dplus{4.7} & 23.04\dplus{1.4} & 51.41\dminus{0.1} & 42.11\dminus{0.7} & 0.724\dplus{0.4} & 0.387\dplus{2.1} \\
\dporow \quad +\ours{ARNIQA} & 19.62\dplus{2.9} & 31.66\dplus{1.2} & 177.92\dminus{0.4} & 0.851\dplus{0.1} & 0.229\dminus{2.1} & 23.14\dplus{1.0} & 51.25\dplus{0.3} & 42.39 & 0.721 & 0.393\dplus{3.7} \\
\dporow \quad +\ours{LIQE} & 20.15\dplus{0.3} & 31.13\dplus{2.8} & 176.52\dminus{1.2} & 0.851\dplus{0.1} & 0.223\dminus{4.7} & 23.30\dplus{0.3} & 51.14\dplus{0.5} & 43.32\dplus{2.2} & 0.709\dminus{1.7} & 0.403\dplus{6.3} \\
\dporow \quad +\ours{AMFNet} & 20.04\dplus{0.8} & 31.43\dplus{1.9} & 179.08\dplus{0.2} & 0.851\dplus{0.1} & 0.224\dminus{4.3} & 23.70\dminus{1.4} & 51.11\dplus{0.5} & 42.77\dplus{0.9} & 0.725\dplus{0.6} & 0.382\dplus{0.8} \\
\bottomrule
\end{tabular}}
\end{table*}

\subsection{Distributional Fidelity and Diversity}

We further evaluate distributional fidelity and diversity using FID, sFID, IS, Precision, and Recall at a resolution of $512\times512$. For MS COCO, we generate 10,000 images using distinct captions and standard reference statistics. For ImageNet, we construct prompts from its 1,000 classes using the template ``a photo of a \{class name\}''. We generate 10 images for each prompt using different random seeds, resulting in 10,000 images for evaluation.  Identical prompts and seed assignments are used across methods, enabling a controlled comparison over diverse semantic categories and noise initializations. Precision and Recall are computed using the standard manifold estimator with $k=3$, and all methods are evaluated against the same reference set for each dataset.

As shown in Tab.~\ref{tab:supp_fid_is}, IGAO reduces FID in all 15 configurations on ImageNet and 14 out of 15 on MS COCO. On ImageNet, IGAO with IPCE-specific AAMP reduces the FID of SD1.4 from 17.00 to 15.76 (7.3\%). On SD2.1, IGAO with IPCE-specific AAMP improves IS by 43.0\%, while reducing FID by 4.9\%. For SD3, IGAO with CAGIQA-specific AAMP achieves a 3.2\% FID reduction and a 4.7\% Recall improvement.
Notably, IGAO improves Recall across all evaluated configurations on MS COCO, suggesting that perceptual quality optimization can improve distributional alignment without compromising sample coverage. 
The consistent reductions in FID and sFID on ImageNet further support the effectiveness of IGAO across diverse semantic categories and noise initializations. 
These results indicate that perceptual optimization through IGAO improves individual image quality while bringing the generated distribution closer to the reference distribution.

\begin{table*}[t]
\caption{Comparison of decoded IQA guidance and IGAO on SD1.4. Direct guidance evaluates decoded intermediate images, whereas IGAO employs IQA-specific AAMP for quality estimation. Superscripts indicate relative changes (\%) over the baseline (green: increase; red: decrease).}
\label{tab:supp_decoded_iqa}
\vskip -0.1in
\centering
\resizebox{1.0\textwidth}{!}{%
\setlength{\tabcolsep}{3.5pt}
\begin{tabular}{@{}l c c c c c c c c c c@{}}
\toprule
& & \multicolumn{5}{c}{Image Quality Assessment} & \multicolumn{4}{c}{Human Preference Model} \\
\cmidrule(lr){3-7} \cmidrule(lr){8-11}
Method & IQA  & IPCE & CAGIQA & ARNIQA & CLIPIQA+ & LIQE & Aesthetics & HPSv2 & PickScore & ImageReward \\
\midrule
SD1.4 & -- & 2.743 & 2.083 & 0.659 & 0.672 & 3.747 & 5.3684 & 0.2460 & 21.1022 & 0.0167 \\
\midrule
\quad +Decoded & \multirow{2}{*}{IPCE} & 2.726\dminus{0.6} & 2.086\dplus{0.1} & 0.658\dminus{0.2} & 0.671\dminus{0.1} & 3.740\dminus{0.2} & 5.3669\dminus{0.0} & 0.2454\dminus{0.2} & 21.0965\dminus{0.0} & 0.0050\dminus{70.1} \\
\quad \ours{+IGAO} & & 2.878\dplus{4.9} & 2.284\dplus{9.5} & 0.694\dplus{5.3} & 0.702\dplus{4.4} & 4.066\dplus{8.5} & 5.3988\dplus{0.6} & 0.2557\dplus{3.9} & 21.1645\dplus{0.3} & 0.2118\dplus{1168.3} \\
\midrule
\quad +Decoded & \multirow{2}{*}{CAGIQA} & 2.728\dminus{0.5} & 2.090\dplus{0.3} & 0.658\dminus{0.2} & 0.671\dminus{0.1} & 3.729\dminus{0.5} & 5.3649\dminus{0.1} & 0.2459\dminus{0.0} & 21.1004\dminus{0.0} & -0.005\dminus{129.9} \\
\quad \ours{+IGAO} & & 2.897\dplus{5.6} & 2.353\dplus{13.0} & 0.686\dplus{4.1} & 0.702\dplus{4.4} & 4.033\dplus{7.6} & 5.3747\dplus{0.1} & 0.2570\dplus{4.5} & 21.2596\dplus{0.7} & 0.2434\dplus{1357.5} \\
\midrule
\quad +Decoded & \multirow{2}{*}{ARNIQA} & 2.723\dminus{0.7} & 2.076\dminus{0.3} & 0.659 & 0.671\dminus{0.1} & 3.727\dminus{0.5} & 5.3595\dminus{0.2} & 0.2456\dminus{0.2} & 21.0922\dminus{0.0} & -0.003\dminus{118.0} \\
\quad \ours{+IGAO} & & 2.884\dplus{5.2} & 2.324\dplus{11.2} & 0.697\dplus{5.8} & 0.704\dplus{4.7} & 4.108\dplus{9.6} & 5.4096\dplus{0.8} & 0.2544\dplus{3.4} & 21.1527\dplus{0.2} & 0.1778\dplus{964.7} \\
\midrule
\quad +Decoded & \multirow{2}{*}{LIQE} & 2.720\dminus{0.8} & 2.0733\dminus{0.5} & 0.660\dplus{0.2} & 0.673\dplus{0.1} & 3.749\dplus{0.1} & 5.3582\dminus{0.2} & 0.2449\dminus{0.4} & 21.0902\dminus{0.1} & -0.012\dminus{171.9} \\
\quad \ours{+IGAO} & & 2.862\dplus{4.4} & 2.319\dplus{11.2} & 0.691\dplus{4.9} & 0.698\dplus{3.8} & 4.057\dplus{8.3} & 5.3818\dplus{0.3} & 0.2523\dplus{2.6} & 21.1883\dplus{0.4} & 0.1716\dplus{927.5} \\
\midrule
\quad +Decoded & \multirow{2}{*}{AMFNet} & 2.716\dminus{1.0} & 2.068\dminus{0.7} & 0.658\dminus{0.2} & 0.671\dminus{0.1} & 3.717\dminus{0.8} & 5.3623\dminus{0.1} & 0.2453\dminus{0.3} & 21.0811\dminus{0.1} & -0.002\dminus{112.0} \\
\quad \ours{+IGAO} & & 2.848\dplus{3.8} & 2.244\dplus{7.4} & 0.686\dplus{4.1} & 0.698\dplus{3.8} & 4.026\dplus{7.4} & 5.3779\dplus{0.2} & 0.2537\dplus{3.1} & 21.1811\dplus{0.4} & 0.1594\dplus{854.5} \\
\bottomrule
\end{tabular}%
}
\vspace{-1mm}
\end{table*}

\subsection{Comparison with Decoded IQA Guidance}

We compare IGAO with decoded IQA guidance on SD1.4 to assess the effectiveness of transferring pretrained IQA knowledge through AAMP for generation optimization. 
Decoded IQA guidance evaluates the decoded image at each guided timestep and propagates the quality gradient through the VAE decoder to update the latent:
\begin{equation}
z_t' = z_t + \eta_t \nabla_{z_t}
Q_b\left(\mathcal{D}_{\mathrm{VAE}}(z_t/s);\mathbf c_P\right),
\end{equation}
where $Q_b$ denotes the IQA scoring function, $\mathcal{D}_{\mathrm{VAE}}$ the VAE decoder, $s$ the latent scaling factor, $\mathbf c_P$ denotes the prompt features used by text-aware IQA models, and $\eta_t$ the guidance step size. In contrast, IGAO employs IQA-specific AAMP to estimate perceptual quality directly from diffusion attention, avoiding intermediate image decoding. Both methods use the same guided timesteps, initial step sizes, and step-size decay schedules to control for the denoising guidance settings.

As shown in Tab.~\ref{tab:supp_decoded_iqa}, decoded IQA guidance provides limited or even detrimental quality improvements, with a consistent reduction in ImageReward across all five IQA backbones.
For instance, decoded guidance with IPCE decreases the IPCE score from 2.743 to 2.726, whereas IGAO with IPCE-specific AAMP increases it to 2.878. 
Similarly, IGAO with CAGIQA-specific AAMP achieves a 13.0\% improvement in CAGIQA, compared with only 0.3\% under decoded guidance.
These results suggest that decoded intermediate images, which may contain substantial noise and incomplete visual structures, differ considerably from the fully denoised images used for IQA training. This domain gap compromises the reliability of quality predictions and their associated gradients, limiting the effectiveness of direct IQA guidance in generation optimization.
By transferring pretrained IQA knowledge into diffusion attention rather than evaluating noisy intermediate images, AAMP enables IGAO to exploit perceptual quality cues before reliable image structures are fully formed.


\section{Resource Usage Analysis}
\label{sec:supp_resource}

\noindent\textbf{Parameter Efficiency.}
Tab.~\ref{tab:supp_resource} summarizes the computational overhead and perceptual benefits of IGAO. 
Across different IQA backbones and diffusion architectures, AAMP introduces only 0.60--16.07M additional parameters, accounting for less than 1\% of the corresponding denoiser. 
On SD1.4, AAMP contains 0.60–4.28M trainable parameters, with a computational cost of only 3.5–7.1M MACs per forward pass.
AAMP requires only a small fraction of the parameters of the corresponding pretrained IQA model. By replacing repeated IQA feature extraction with lightweight attention projection and reusing the frozen assessment head, AAMP enables efficient quality estimation during diffusion sampling.

\noindent\textbf{Inference Cost and Quality Gains.}
We evaluate inference costs on an NVIDIA RTX 3090 using 1,632 prompts at $512\times512$ resolution. 
IGAO increases the average generation latency from 9.31 seconds to 10.46–13.24 seconds per image across IQA backbones, with peak GPU memory increasing by 7.8–19.2\%.
These additional costs are accompanied by substantial perceptual improvements. 
Notably, IGAO with CAGIQA-specific AAMP improves LIQE by 7.6\% and increases ImageReward from 0.0167 to 0.2434, while requiring only 1.74 additional seconds per image.
These results highlight the favorable trade-off between perceptual quality and computational efficiency achieved by IGAO, without increasing the capacity of the underlying denoiser.

\begin{table*}[t]
\centering
\setlength{\tabcolsep}{5pt}
\caption{Resource usage and perceptual quality on SD1.4 at $512\times512$ on an NVIDIA RTX 3090 GPU. 
Core Params reports the denoiser size and additional trainable AAMP parameters, while Full IQA denotes the size of the corresponding pretrained IQA model for reference.
MACs denotes the computation per AAMP forward pass.
Superscripts indicate relative quality gains (\%) over SD1.4.}
\label{tab:supp_resource}
\vskip -0.1in
\resizebox{0.95\textwidth}{!}{
\begin{tabular}{@{}l cc ccc cc@{}}
\toprule
& \multicolumn{2}{c}{\textbf{Parameters (M)}} & \multicolumn{3}{c}{\textbf{Inference Cost}} & \multicolumn{2}{c}{\textbf{Perceptual Quality}} \\
\cmidrule(lr){2-3} \cmidrule(lr){4-6} \cmidrule(lr){7-8}
Method & Core Params & Full IQA & MACs (M) & Peak Mem. (MB) & Latency (s) & LIQE $\uparrow$ & ImageReward $\uparrow$ \\
\midrule
SD1.4 & 859.52 & -- & -- & 6109.7 & 9.313 & 3.747 & 0.0167 \\
\midrule
\quad +\ours{IPCE} &  + 1.39 $\uparrow$ & 151.28 & 4.3 & 6830.5 & 12.951 & 4.066\dplus{8.5} & 0.2118\dplus{1168.3} \\
\quad +\ours{ARNIQA} &  + 2.44 $\uparrow$ & 23.51 & 5.3 & 6584.3 & 11.164 & 4.108\dplus{9.6} & 0.1778\dplus{964.7} \\
\quad +\ours{CAGIQA} &  + 0.60 $\uparrow$ & 151.46 & 3.5 & 7280.5 & 11.049 & 4.033\dplus{7.6} & 0.2434\dplus{1357.5} \\
\quad +\ours{AMFNet} &  + 0.86 $\uparrow$ & 103.58 & 3.7 & 6755.7 & 10.460 & 4.026\dplus{7.4} & 0.1594\dplus{854.5} \\
\quad +\ours{LIQE} &  + 4.28 $\uparrow$ & 151.28 & 7.1 & 7096.4 & 13.242 & 4.057\dplus{8.3} & 0.1716\dplus{927.5} \\
\bottomrule
\end{tabular}
}
\vspace{-1mm}
\end{table*}

\section{Additional Visualizations}
\label{sec:supp_vis}

\subsection{Additional CSGR Visualizations}

\begin{figure*}[t]  
  \centering
  \includegraphics[width=\linewidth]{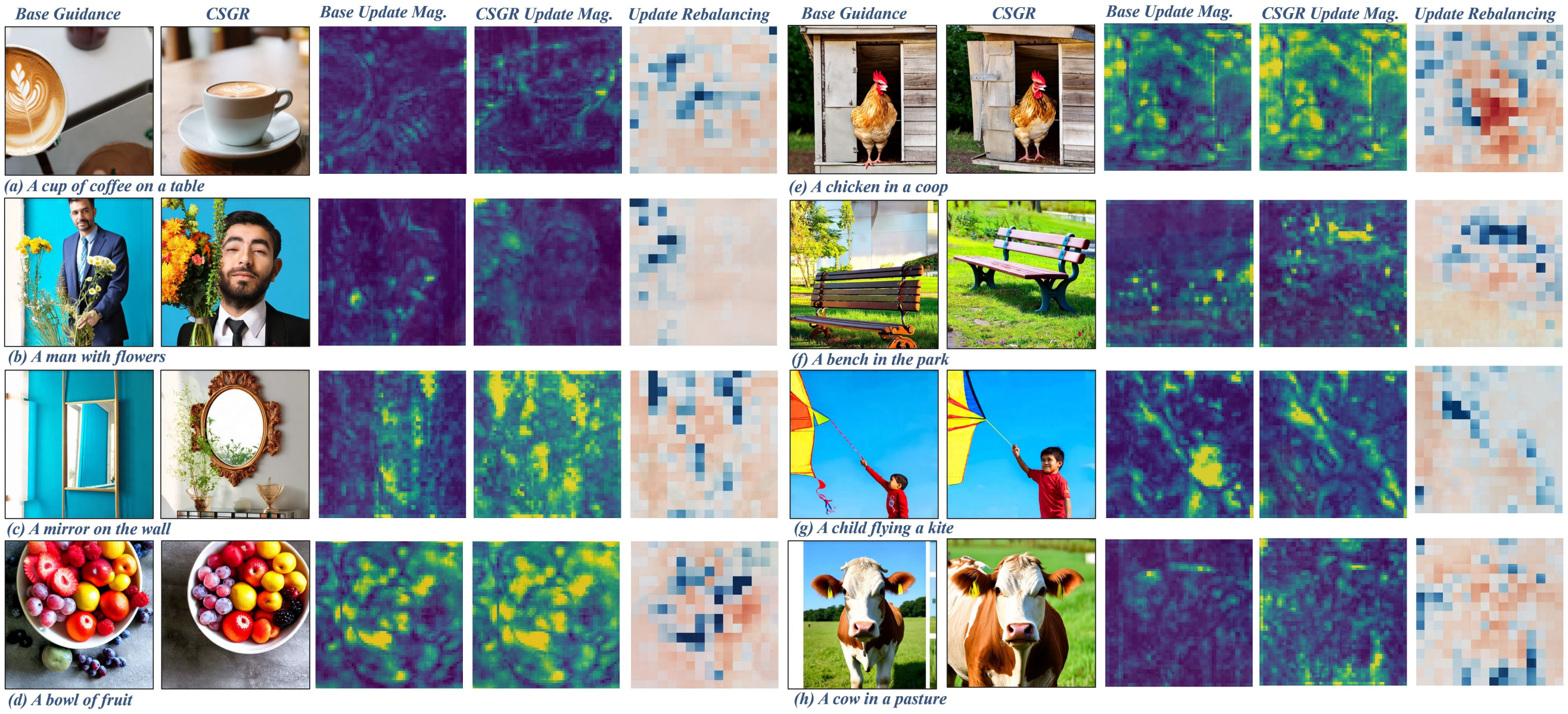}
  \vskip -0.1in
    \caption{\textbf{Visualizations of CSGR-based spatial rebalancing.}
    Each example shows the images generated with base guidance and CSGR, their corresponding spatial update magnitude maps, and the \emph{Update Rebalancing} map. Update Rebalancing illustrates the spatial redistribution of quality gradient updates. Red and blue indicate increased and decreased local contributions, respectively.}
    \label{fig:supp_csgr_vis}
  \vskip -0.15in
\end{figure*}

Fig.~\ref{fig:supp_csgr_vis} provides additional visualizations of CSGR across diverse objects and scenes. Compared with base guidance, CSGR redistributes the relative contribution of quality updates from dominant response regions toward spatial locations with weaker responses. The rebalancing maps further illustrate this redistribution, showing reduced update shares in concentrated regions and increased contributions across surrounding areas. These changes are accompanied by improvements in object rendering and scene composition. For example, CSGR produces a more complete coffee cup composition in (a), a clearer bench structure in (f), and more coherent foreground subjects in (g) and (h). These examples further illustrate how spatially rebalancing quality gradients can support more effective perceptual optimization.

\subsection{Attention Evolution}
\label{sec:supp_attn_evolution}

\begin{figure*}[t]
\centering
\includegraphics[width=\linewidth]{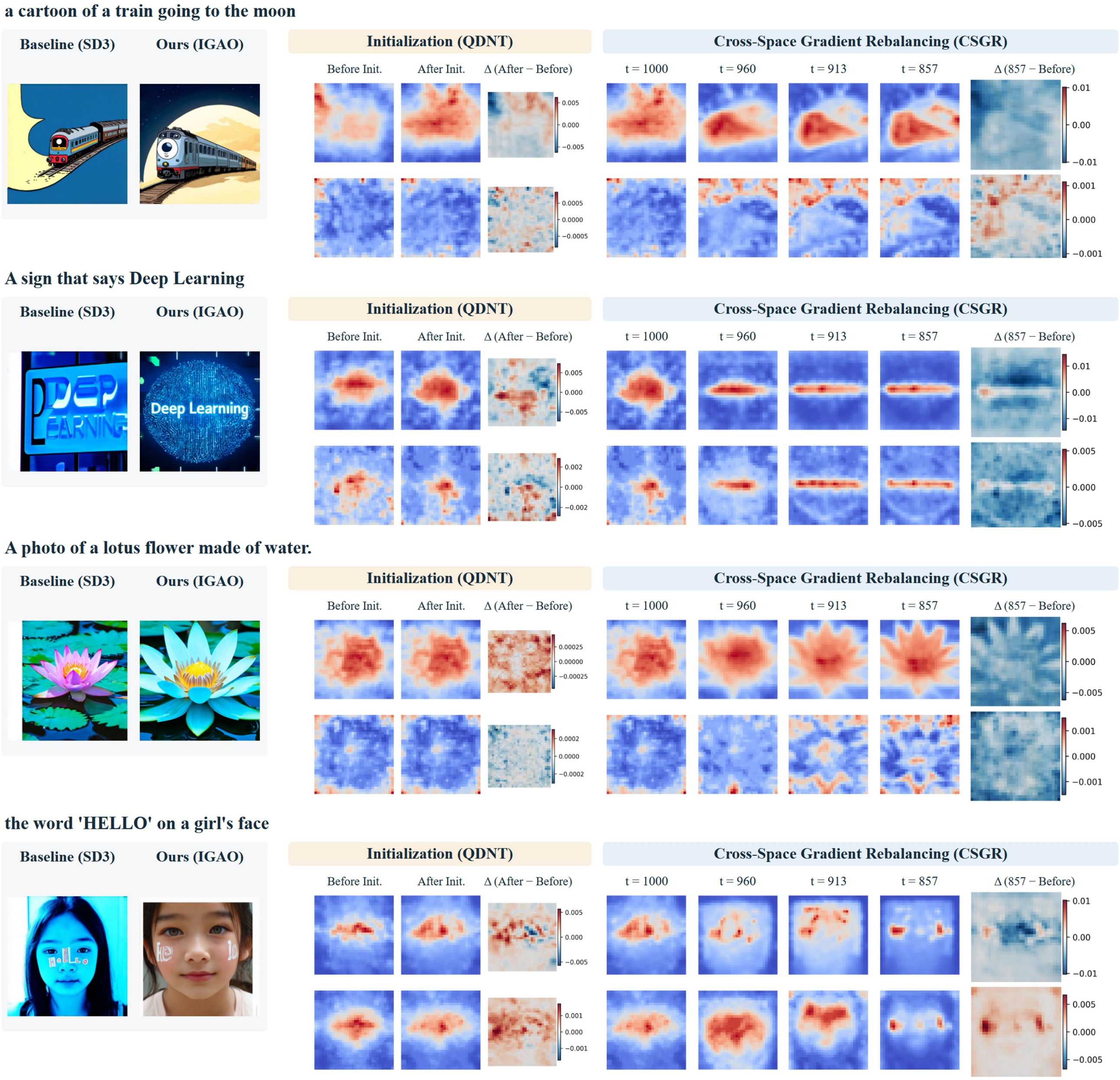}
\vskip -0.1in
\caption{\textbf{Additional visualizations of attention evolution under QDNT and CSGR.} For each example, we compare SD3 and IGAO generations, attention responses before and after QDNT initialization, and their evolution at selected denoising timesteps under CSGR. Difference maps ($\Delta$) visualize changes in attention responses, with red and blue indicating increases and decreases, respectively.}
\label{fig:supp_attn_evol_1}
\vskip -0.15in
\end{figure*}

\begin{figure*}[t]
\centering
\includegraphics[width=\linewidth]{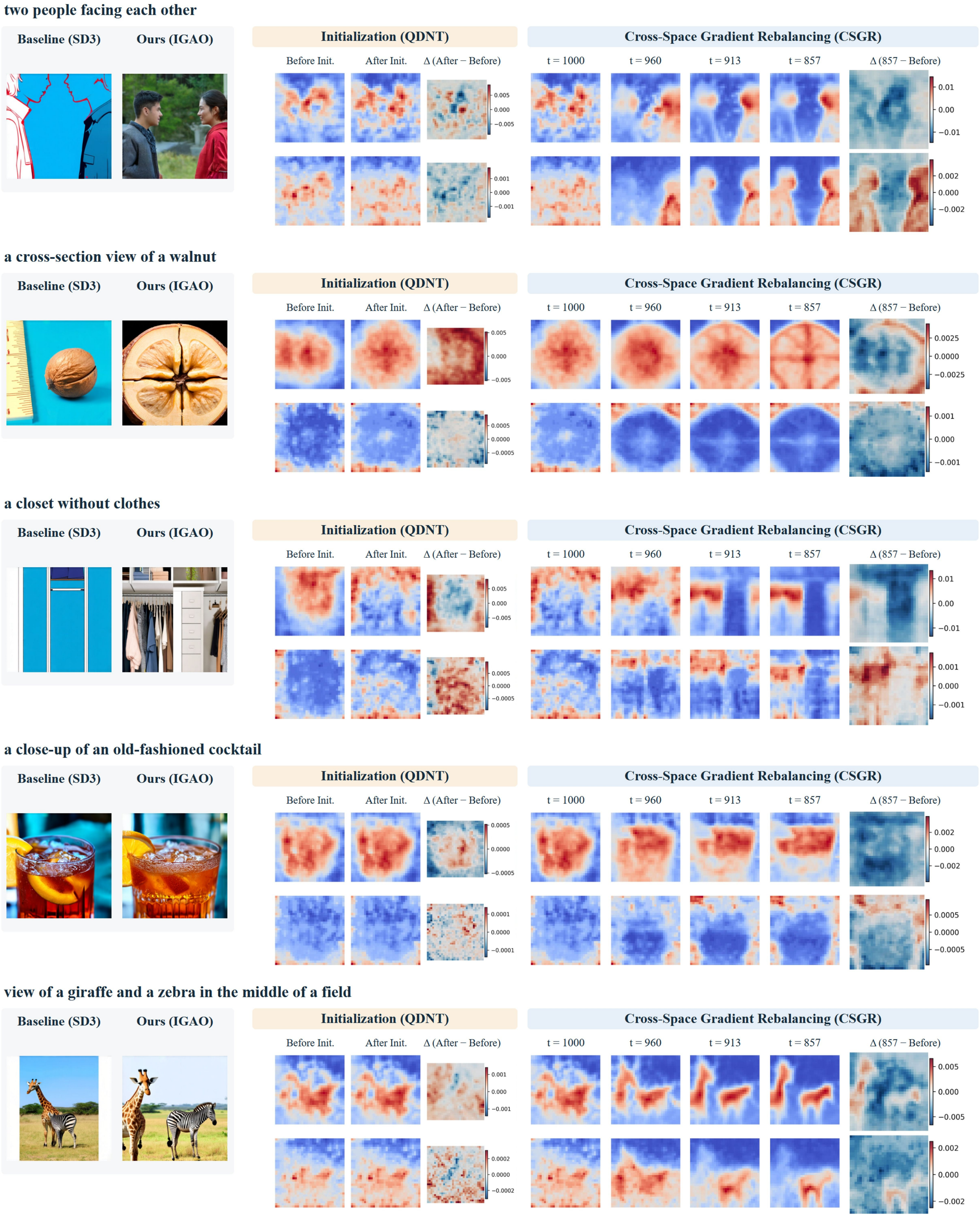}
\vskip -0.1in
\caption{\textbf{Additional visualizations of attention evolution under QDNT and CSGR.} For each example, we compare SD3 and IGAO generations, attention responses before and after QDNT initialization, and their evolution at selected denoising timesteps under CSGR. Difference maps ($\Delta$) visualize changes in attention responses, with red and blue indicating increases and decreases, respectively.}
\label{fig:supp_attn_evol_2}
\vskip -0.15in
\end{figure*}

Fig.~\ref{fig:supp_attn_evol_1} and Fig.~\ref{fig:supp_attn_evol_2} extend the attention visualizations to more diverse generation scenarios on SD3. We visualize the attention responses before and after QDNT initialization, followed by their evolution at selected denoising timesteps under CSGR guidance. The difference maps reveal the spatial responses change throughout the two optimization stages.

One observation is that QDNT introduces localized changes in the initial attention distribution, which are often relatively subtle compared with the subsequent evolution during denoising. This suggests that quality-aware initialization need not directly establish the final object structure, but instead adjusts the starting spatial responses for subsequent optimization. The difference maps reveal spatially selective increases and decreases in attention responses, suggesting that IGAO reshapes attention distributions rather than uniformly amplifying them, thereby supporting more coherent structural organization during generation.

During CSGR-guided denoising, attention responses progressively organize into structures corresponding to the generated content. For instance, the train and text sign exhibit increasingly organized elongated responses, while the lotus flower develops a more distinct radial structure in Fig.~\ref{fig:supp_attn_evol_1}. In multi-object scenes, the attention responses of two people and the giraffe–zebra pair become more spatially separated, reflecting the organization of individual subjects as shown in Fig.~\ref{fig:supp_attn_evol_2}. These observations suggest that CSGR promotes structural coherence by redistributing quality gradients toward weaker response regions, enabling more balanced refinement beyond dominant activations. This is accompanied by clearer object structures and more coherent spatial arrangements in the generated images.

These observations suggest that IGAO improves perceptual quality not merely by strengthening attention responses, but by influencing how semantic and spatial structures develop throughout the generation process. QDNT provides a quality-oriented initialization, while CSGR facilitates more spatially balanced refinement, offering a complementary mechanism for improving generation quality.

\subsection{Qualitative Comparison across IQA Models}
\label{sec:supp_comp_iqa_enh}

\begin{figure*}[t]
\centering
\includegraphics[width=0.95\linewidth]{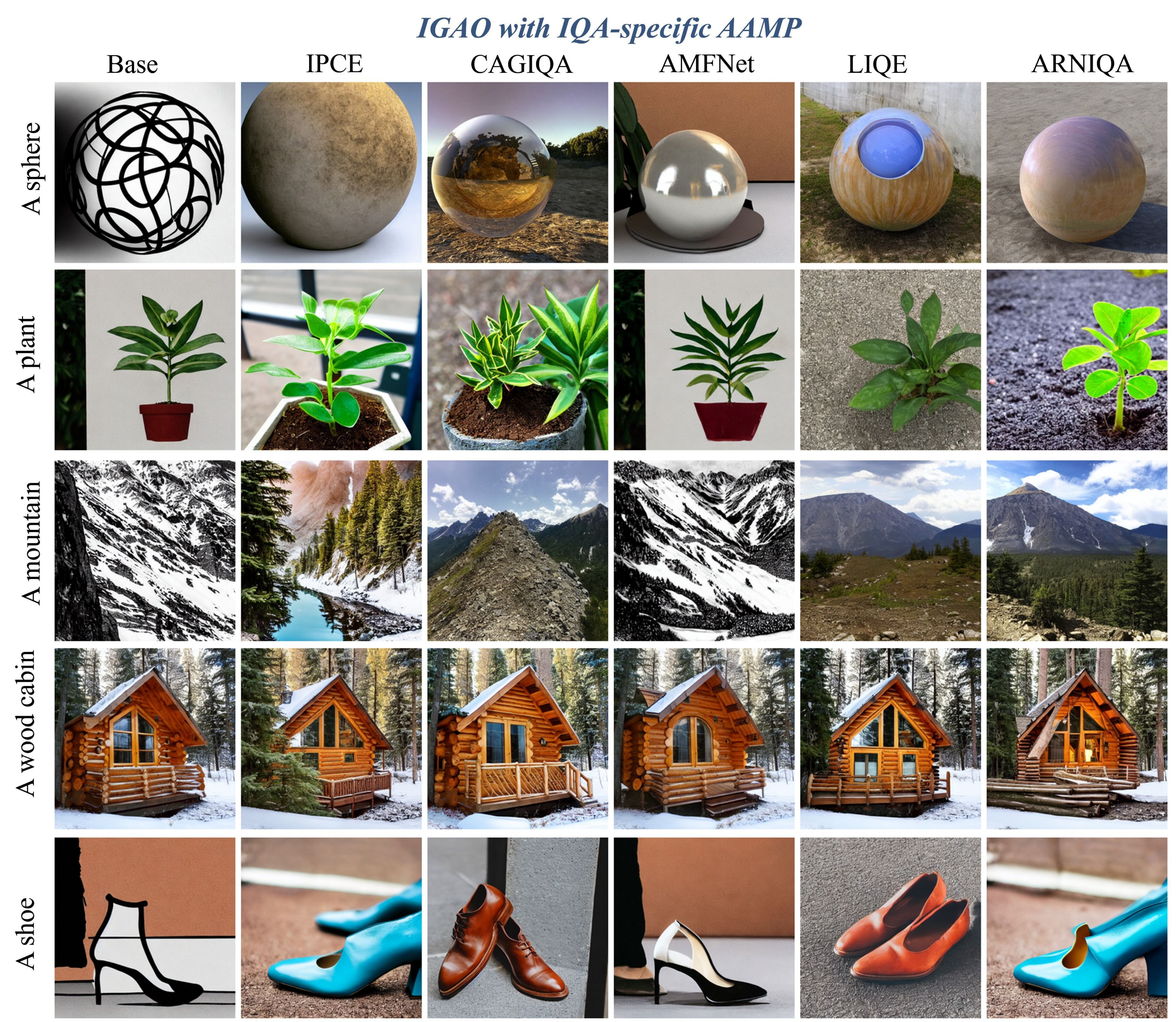}
\vskip -0.1in
\caption{Qualitative comparison across IQA backbones. Each row compares baseline sampling with IGAO using five IQA-specific AAMP variants under identical prompts and initial noise seeds, illustrating the perceptual improvements and diverse visual characteristics achieved with different IQA backbones.}
\label{fig:supp_comp_iqa_enh_1}
\end{figure*}

\begin{figure*}[t]
\centering
\includegraphics[width=0.9\linewidth]{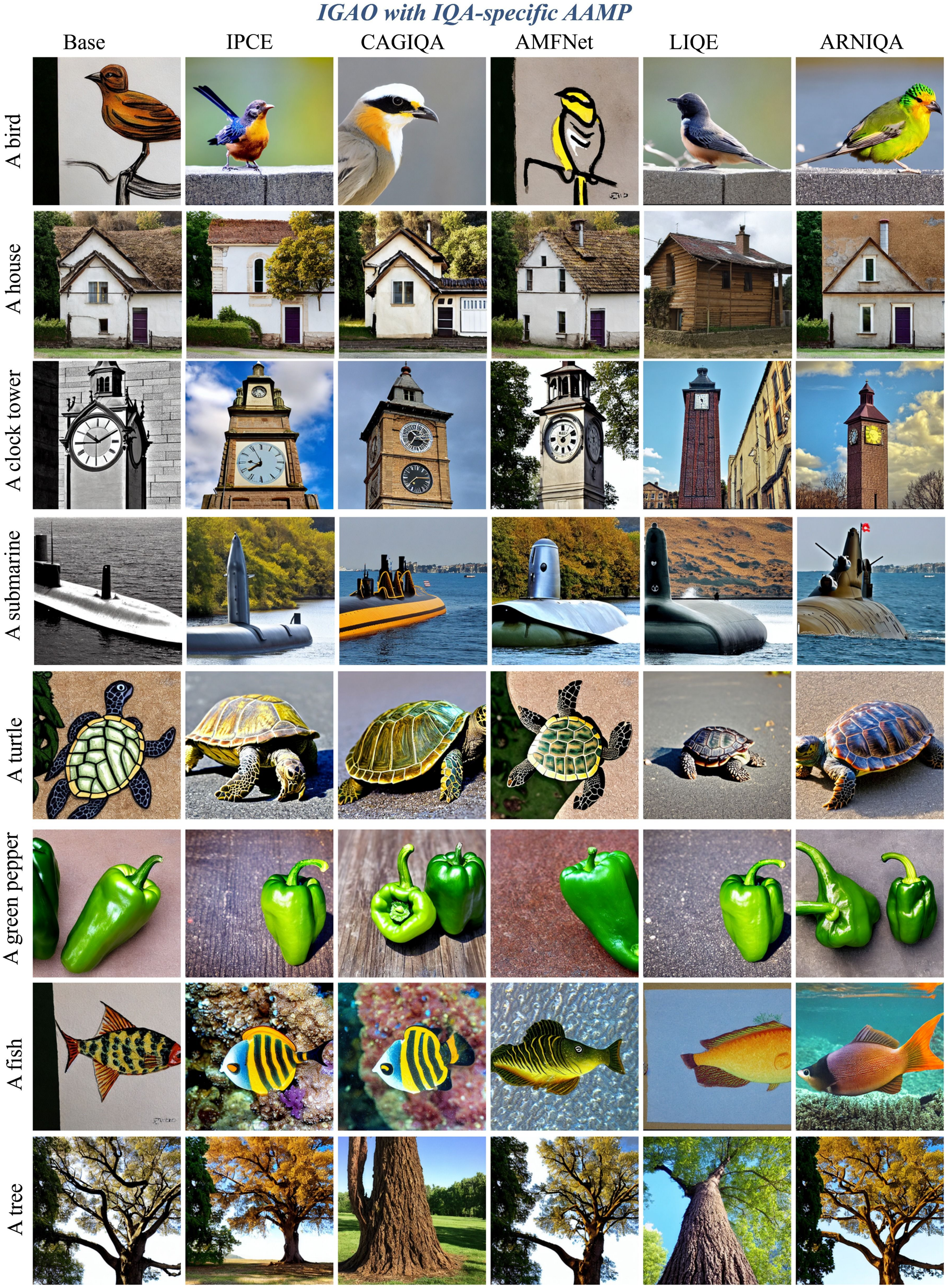}
\vskip -0.1in
\caption{Qualitative comparison across IQA backbones (II). Additional examples of perceptual quality optimization using IGAO with different IQA-specific AAMP variants.}
\label{fig:supp_comp_iqa_enh_2}
\end{figure*}

\begin{figure*}[t]
\centering
\includegraphics[width=0.9\linewidth]{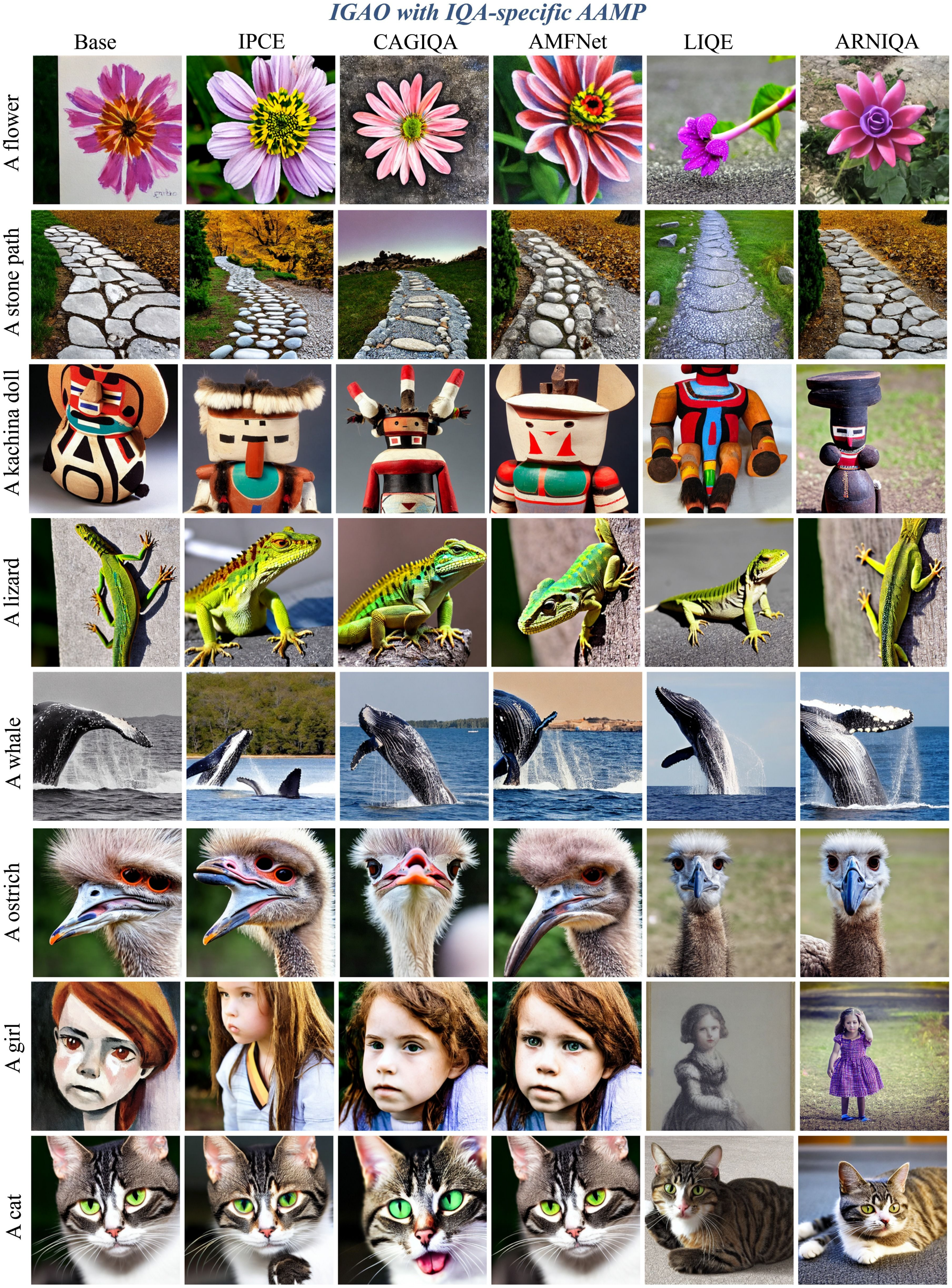}
\vskip -0.1in
\caption{Qualitative comparison across IQA backbones (III). Further visual comparisons illustrating the effectiveness of IGAO across diverse objects and scenes.}
\label{fig:supp_comp_iqa_enh_3}
\end{figure*}

We provide additional qualitative comparisons of IGAO with five IQA-specific AAMP variants across diverse prompts, as shown in  Fig.~\ref{fig:supp_comp_iqa_enh_1}, ~\ref{fig:supp_comp_iqa_enh_2} and ~\ref{fig:supp_comp_iqa_enh_3}. Compared with baseline sampling, IGAO produces more coherent object structures, richer textures, and more natural visual appearances under different IQA configurations. For instance, the sphere and shoe examples exhibit clearer object geometries and realistic material properties, while the plant and mountain examples in  Fig.~\ref{fig:supp_comp_iqa_enh_1} show richer foreground details and more natural scene appearances. For structurally complex objects, such as the wooden cabin, IGAO further improves architectural details and structural organization.

Despite their shared optimization framework, different IQA-specific AAMP variants yield distinct visual characteristics in texture rendition, color distribution, and spatial composition. These variations suggest that AAMP preserves the distinct quality responses of pretrained IQA models and translates them into corresponding generation behaviors.
Notably, IGAO with text-aware IQA backbones can also improve the semantic consistency between generated images and their corresponding prompts, even though AAMP is trained without explicit semantic alignment supervision. 
This suggests that reusing pretrained IQA assessment heads allows IGAO to exploit their implicit semantic awareness alongside perceptual quality knowledge, thereby promoting prompt consistency without explicit compositional optimization.
These observations highlight the flexibility of IGAO in transferring diverse quality knowledge into a unified generation optimization framework.

\section{Additional Experimental Studies}
\label{sec:supp_ablation}

\subsection{Cross-Backbone Transfer}
\label{sec:supp_transfer}

We further investigate whether AAMP trained on attention representations from one diffusion backbone can effectively guide generation on another without additional training. As shown in Tab.~\ref{tab:supp_transfer}, transferring AAMP from SD2.1 to SD1.4 consistently improves perceptual quality across all three IQA configurations. In particular, IGAO with IPCE-specific AAMP increases LIQE from 3.747 to 4.002 and CAGIQA from 2.083 to 2.204. The reverse transfer exhibits greater variation across IQA backbones. 
This transfer asymmetry may be attributed to differences in the representational capabilities of the two diffusion models. The richer attention representations potentially available in SD2.1 may allow AAMP to capture more generalizable quality cues, which remain effective when transferred to SD1.4.

Beyond the transfer direction, the choice of IQA backbone also influences the effectiveness of AAMP. On SD1.4, IGAO achieves greater quality gains with IPCE- and ARNIQA-specific AAMP, while IPCE-specific AAMP exhibits the strongest transfer performance on SD2.1.
Notably, IPCE-specific AAMP, which achieves the highest SRCC and PLCC among the three evaluated IQA backbones in Tab.~\ref{tab:supp_aamp_vs_naive_full}, also exhibits the most consistent quality gains across both transfer directions.
These observations suggest that higher quality prediction accuracy may reflect a greater ability of AAMP to capture generalizable perceptual cues, enabling more effective generation optimization across diffusion backbones.

\begin{table}[t]
\centering
\setlength{\tabcolsep}{4pt}
\caption{Cross-backbone transfer of AAMP between SD1.4 and SD2.1.
AAMP trained on one diffusion backbone is applied to another for generation optimization. ``+'' denotes IGAO with IQA-specific AAMP.}
\label{tab:supp_transfer}
\vskip -0.1in
\renewcommand{\arraystretch}{1.15}
\resizebox{\columnwidth}{!}{
\begin{tabular}{@{}l c c c c c@{}}
\toprule
& \multicolumn{5}{c}{\textbf{Image Quality Assessment}} \\
\cmidrule(lr){2-6}
Method & IPCE & CAGIQA & ARNIQA & CLIPIQA+ & LIQE \\
\midrule

\multicolumn{6}{@{}l}{\textbf{Target: SD1.4 (AAMP trained on SD2.1)}} \\
\midrule
SD1.4 & 2.7426 & 2.0834 & 0.6589 & 0.6722 & 3.747 \\
\midrule
\dporow \quad +\ours{IPCE}   & 2.8510 & 2.2044 & 0.6821 & 0.6923 & 4.0017 \\
\dporow \quad +\ours{AMFNet} & 2.7770 & 2.1236 & 0.6663 & 0.6773 & 3.8061 \\
\dporow \quad +\ours{ARNIQA}   & 2.8321 & 2.1865 & 0.6855 & 0.6950 & 3.9925 \\
\midrule

\multicolumn{6}{@{}l}{\textbf{Target: SD2.1 (AAMP trained on SD1.4)}} \\
\midrule
SD2.1 & 2.7548 & 2.1330 & 0.6651 & 0.7032 & 3.8099 \\
\midrule
\dporow \quad +\ours{IPCE}    & 2.7549 & 2.2905 & 0.6773 & 0.6994 & 3.9069 \\
\dporow \quad +\ours{AMFNet} & 2.7269 & 2.1634 & 0.6667 & 0.6931 & 3.8040 \\
\dporow \quad +\ours{ARNIQA} & 2.6508 & 2.1058 & 0.6592 & 0.6778 & 3.6612 \\
\bottomrule
\end{tabular}
}
\vspace{-1mm}
\end{table}

\subsection{Hyperparameter Sensitivity}
\label{sec:supp_hyper}

\begin{table}[t]
\centering
\small
\caption{Hyperparameter sensitivity of IGAO on SD1.4 with IPCE-specific AAMP. Default settings are marked with $\ast$. The best and second-best results within each group are shown in \textbf{bold} and \underline{underlined}, respectively. IR denotes ImageReward.}
\vskip -0.1in
\label{tab:supp_hyper}
\setlength{\tabcolsep}{5pt}
\resizebox{0.48\textwidth}{!}{%
\begin{tabular}{@{}lccccc@{}}
\toprule
Setting & ARNIQA & CLIPIQA+ & LIQE & IPCE & IR \\
\midrule
\multicolumn{6}{@{}l}{\textit{Acceptance threshold $\tau_q$ (percentile)}} \\
50th & 0.688 & 0.697 & 3.978 & 2.852 & 0.1784 \\
\baserow 75th\(^\ast\) & \underline{0.694} & \underline{0.702} & \underline{4.066} & \textbf{2.878} & \underline{0.2118} \\
90th & \textbf{0.695} & \textbf{0.704} & \textbf{4.090} & \underline{2.857} & \textbf{0.2202} \\
\midrule
\multicolumn{6}{@{}l}{\textit{Guided window $|\mathcal{T}_{\mathrm{guide}}|$}} \\
5 & 0.692 & 0.699 & 4.043 & 2.850 & 0.1986 \\
\baserow 10\(^\ast\)  & \underline{0.694} & \underline{0.702} & \underline{4.066} & \textbf{2.878} & \underline{0.2118} \\
20 & \textbf{0.698} & \textbf{0.705} & \textbf{4.090} & \underline{2.872} & \textbf{0.2720} \\
\midrule
\multicolumn{6}{@{}l}{\textit{Transport strength $\alpha$}} \\
0.005 & \textbf{0.697} & \textbf{0.704} & \textbf{4.101} & \underline{2.873} & \textbf{0.2456} \\
\baserow 0.010\(^\ast\)  & \underline{0.694} & \underline{0.702} & \underline{4.066} & \textbf{2.878} & \underline{0.2118} \\
0.030 & 0.689 & 0.700 & 3.987 & 2.851 & 0.1715 \\
\midrule
\multicolumn{6}{@{}l}{\textit{Initial step size $\eta_0$}} \\
5 & 0.693 & \underline{0.702} & \underline{4.056} & \underline{2.862} & \underline{0.2113} \\
\baserow 10\(^\ast\)  & \underline{0.694} & \underline{0.702} & \textbf{4.066} & \textbf{2.878} & \textbf{0.2118} \\
30 & \textbf{0.697} & \textbf{0.705} & 4.051 & 2.795 & 0.1422 \\
\midrule
\multicolumn{6}{@{}l}{\textit{QDNT budget $N_{\max}\!=\!K_{\max}$}} \\
2 & 0.690 & 0.701 & 4.013 & \underline{2.875} & 0.1786 \\
\baserow 5\(^\ast\)  & \textbf{0.694} & \textbf{0.702} & \textbf{4.066} & \textbf{2.878} & \textbf{0.2118} \\
8 & \underline{0.693} & \underline{0.702} & \underline{4.048} & 2.853 & \underline{0.1867} \\
\midrule
SD1.4 & 0.659 & 0.672 & 3.747 & 2.743 & 0.0167 \\
\bottomrule
\end{tabular}}
\end{table}

We investigate the sensitivity of IGAO to five key hyperparameters on SD1.4 with IPCE-specific AAMP, as reported in Tab.~\ref{tab:supp_hyper}. Each parameter is varied independently while keeping the others fixed. 
The sensitivity analysis is conducted on PartiPrompts, and the default settings are shared across all diffusion and IQA backbones. the 75th percentile for $\tau_q$, 10 guided steps, $\alpha=0.01$, $\eta_0=10$, and $N_{\max}=K_{\max}=5$.

\noindent\textbf{QDNT Initialization.}
The acceptance threshold $\tau_q$, transport strength $\alpha$, and search budget govern candidate acceptance, the magnitude of noise redistribution, and the computational budget of QDNT, respectively.
Increasing the acceptance percentile from the 50th to the 75th improves all five quality metrics, indicating the benefit of imposing a more selective acceptance criterion on initial noise candidates. The 90th percentile further improves four evaluation metrics but yields a lower IPCE score, suggesting that a stricter acceptance criterion does not necessarily translate into greater gains across all quality measures.
Reducing the transport strength to $\alpha=0.005$ further improves four of the five metrics, whereas $\alpha=0.03$ degrades all metrics relative to the default setting. This suggests that moderate spatial energy redistribution is sufficient to improve noise initialization, while excessive perturbations may disrupt the latent structures favorable to subsequent generation.
Increasing the QDNT budget from 2 to 5 improves all five metrics, whereas further increasing the budget to 8 yields no additional quality gains. This suggests that effective initialization can be achieved within a limited search budget, without requiring extensive latent optimization.

\noindent\textbf{CSGR Guidance.}
The guided window $|\mathcal{T}_{\mathrm{guide}}|$ and initial step size $\eta_0$ determine the duration and magnitude of latent updates performed by CSGR.
Extending the guided window from 5 to 10 steps improves all five metrics. Increasing the window to 20 steps yields further gains in four metrics, particularly ImageReward, which increases from 0.2118 to 0.2720. These results indicate that CSGR can benefit from a longer guidance window, while 10 guided steps already provide substantial quality improvements with fewer guidance iterations.
Regarding the initial step size, $\eta_0=10$ achieves the highest IPCE and LIQE scores, whereas increasing it to 30 slightly benefits ARNIQA and CLIPIQA+ but substantially reduces IPCE and ImageReward. This suggests that overly aggressive latent updates may compromise the effectiveness of perceptual guidance.

Across all evaluated hyperparameter settings, IGAO consistently improves all five metrics over baseline sampling, indicating that its effectiveness is not restricted to a specific configuration. Notably, the default settings achieve the highest IPCE score across all five hyperparameter groups while maintaining competitive performance on the remaining metrics. These settings therefore provide a practical balance between perceptual quality and computational cost, without requiring extensive noise search or additional guidance iterations.

\begin{table}[t]
\centering
\caption{Quality prediction performance (SRCC/PLCC) of naive score regression and AAMP across IQA backbones and diffusion architectures, with the better results highlighted in bold.}
\label{tab:supp_aamp_vs_naive_full}
\vskip -0.1in
\resizebox{0.48\textwidth}{!}{%
\setlength{\tabcolsep}{4.5pt}
\renewcommand{\arraystretch}{1.2} 
\begin{tabular}{@{}ll|ccc@{}}
\toprule
\textbf{IQA} & \textbf{Method} & \textbf{SD 1.4} & \textbf{SD 2.1} & \textbf{SD 3} \\
\midrule
\multirow{2}{*}{ARNIQA} 
 & \textit{w/ Nai.\ Reg.} & \textbf{0.610} / \textbf{0.625} & \textbf{0.601} / \textbf{0.612} & 0.568 / 0.584 \\
 & \textbf{\ours{AAMP}}   & 0.600 / 0.612 & 0.596 / 0.611 & \textbf{0.571} / \textbf{0.586} \\
\midrule
\multirow{2}{*}{IPCE} 
 & \textit{w/ Nai.\ Reg.} & 0.639 / 0.652 & 0.636 / 0.637 & 0.631 / 0.662 \\
 & \textbf{\ours{AAMP}}   & \textbf{0.710} / \textbf{0.716} & \textbf{0.709} / \textbf{0.705} & \textbf{0.693} / \textbf{0.714} \\
\midrule
\multirow{2}{*}{LIQE} 
 & \textit{w/ Nai.\ Reg.} & 0.579 / 0.604 & 0.601 / 0.618 & 0.506 / 0.548 \\
 & \textbf{\ours{AAMP}}   & \textbf{0.621} / \textbf{0.646} & \textbf{0.653} / \textbf{0.661} & \textbf{0.564} / \textbf{0.620} \\
\midrule
\multirow{2}{*}{CAGIQA} 
 & \textit{w/ Nai.\ Reg.} & 0.558 / 0.619 & 0.584 / 0.667 & 0.623 / 0.624 \\
 & \textbf{\ours{AAMP}}   & \textbf{0.614} / \textbf{0.676} & \textbf{0.605} / \textbf{0.694} & \textbf{0.641} / \textbf{0.641} \\
\midrule
\multirow{2}{*}{AMFNet} 
 & \textit{w/ Nai.\ Reg.} & 0.643 / 0.659 & 0.632 / 0.651 & 0.667 / 0.732 \\
 & \textbf{\ours{AAMP}}   & \textbf{0.688} / \textbf{0.704} & \textbf{0.673} / \textbf{0.686} & \textbf{0.697} / \textbf{0.756} \\
\bottomrule
\end{tabular}%
}
\vspace{-10pt}
\end{table}

\subsection{Comparison with Naive Score Regression}
We further compare AAMP with naive score regression across five IQA backbones and three diffusion architectures. As shown in Tab.~\ref{tab:supp_aamp_vs_naive_full}, AAMP achieves stronger performance in most configurations, demonstrating the effectiveness of transferring pretrained IQA representations rather than directly regressing quality scores. 
Notably, IPCE-specific AAMP improves SRCC/PLCC from 0.639/0.652 to 0.710/0.716 on SD1.4. AAMP also consistently outperforms naive regression with LIQE, CAGIQA, and AMFNet across all three diffusion models.

To further examine how different quality estimators affect generation optimization, Fig.~\ref{fig:supp_naive_vis} compares naive score guidance with IGAO using IPCE-specific AAMP.
Naive score guidance can introduce spatial distortions and structural inconsistencies, whereas IGAO with IPCE-specific AAMP produces more coherent object geometries and finer visual details, as exemplified by the train structure and facial features.
These results suggest that effective perceptual optimization requires more than accurate scalar predictions.
By projecting attention features into the pretrained IQA feature space and preserving the local quality responses of its frozen assessment head, AAMP enables IGAO to exploit perceptual knowledge beyond scalar scores for generation optimization.

%% file: main.bib
@String(CVPR= {IEEE Conf. Comput. Vis. Pattern Recog.})

@String(ICCV= {Int. Conf. Comput. Vis.})

@String(ECCV= {Eur. Conf. Comput. Vis.})

@String(TOG= {ACM Trans. Graph.})

@String(ICME = {Int. Conf. Multimedia and Expo})

@String(AAAI = {AAAI})

@String(CVPRW= {IEEE Conf. Comput. Vis. Pattern Recog. Worksh.})

@String(CVPR  = {CVPR})

@String(ICCV  = {ICCV})

@String(ECCV  = {ECCV})

@String(TOG   = {ACM TOG})

@String(ICME  =	{ICME})

@String(CVPRW= {CVPRW})

@article{mittal2012making,
  title={Making a “completely blind” image quality analyzer},
  author={Mittal, Anish and Soundararajan, Rajiv and Bovik, Alan C},
  journal={IEEE Signal processing letters},
  volume={20},
  number={3},
  pages={209--212},
  year={2012},
  publisher={IEEE}
}

@inproceedings{gu2013no,
  title={No-reference image quality assessment metric by combining free energy theory and structural degradation model},
  author={Gu, Ke and Zhai, Guangtao and Yang, Xiaokang and Zhang, Wenjun and Liang, Longfei},
  booktitle={IEEE International Conference on Multimedia and Expo (ICME)},
  pages={1--6},
  year={2013}
}

@inproceedings{liu2017rankiqa,
    title = {{RankIQA}: Learning from rankings for no-reference image quality assessment},
    author = {Liu, Xialei and van de Weijer, Joost and Bagdanov, Andrew D},
    booktitle = { IEEE International Conference on Computer Vision},
    pages = {1040--1049},
    year = {2017},
}

@article{zhang2024task,
  title={Task-specific normalization for continual learning of blind image quality models},
  author={Zhang, Weixia and Ma, Kede and Zhai, Guangtao and Yang, Xiaokang},
  journal={IEEE Transactions on Image Processing},
  year={2024},
  publisher={IEEE}
}

@article{zhu2024adaptive,
  title={Adaptive Image Quality Assessment via Teaching Large Multimodal Model to Compare},
  author={Zhu, Hanwei and Wu, Haoning and Li, Yixuan and Zhang, Zicheng and Chen, Baoliang and Zhu, Lingyu and Fang, Yuming and Zhai, Guangtao and Lin, Weisi and Wang, Shiqi},
  journal={arXiv preprint arXiv:2405.19298},
  year={2024}
}

@inproceedings{you2025teaching,
  title={Teaching large language models to regress accurate image quality scores using score distribution},
  author={You, Zhiyuan and Cai, Xin and Gu, Jinjin and Xue, Tianfan and Dong, Chao},
  booktitle={2025 IEEE/CVF Conference on Computer Vision and Pattern Recognition (CVPR)},
  pages={14483--14494},
  year={2025},
  organization={IEEE}
}

@article{xia2025ai,
  title={AI-generated image quality assessment based on task-specific prompt and multi-granularity similarity},
  author={Xia, Jili and He, Lihuo and Deng, Cheng and Li, Leida and Gao, Xinbo},
  journal={IEEE Transactions on Image Processing},
  volume={34},
  pages={8216--8228},
  year={2025},
  publisher={IEEE}
}

@inproceedings{tang2024clip,
  title={CLIP-AGIQA: Boosting the performance of AI-generated image quality assessment with CLIP},
  author={Tang, Zhenchen and Wang, Zichuan and Peng, Bo and Dong, Jing},
  booktitle={International Conference on Pattern Recognition},
  pages={48--61},
  year={2024},
  organization={Springer}
}

@inproceedings{peng2024aigc,
  title={Aigc image quality assessment via image-prompt correspondence},
  author={Peng, Fei and Fu, Huiyuan and Ming, Anlong and Wang, Chuanming and Ma, Huadong and He, Shuai and Dou, Zifei and Chen, Shu},
  booktitle={2024 IEEE/CVF Conference on Computer Vision and Pattern Recognition Workshops (CVPRW)},
  pages={6432--6441},
  year={2024},
  organization={IEEE}
}

@article{yuan2024tier,
  title={Tier: Text-image encoder-based regression for aigc image quality assessment},
  author={Yuan, Jiquan and Cao, Xinyan and Che, Jinming and Wang, Qinyuan and Liang, Sen and Ren, Wei and Lin, Jinlong and Cao, Xixin},
  journal={arXiv preprint arXiv:2401.03854},
  year={2024}
}

@inproceedings{wang2023exploring,
  title={Exploring clip for assessing the look and feel of images},
  author={Wang, Jianyi and Chan, Kelvin CK and Loy, Chen Change},
  booktitle={AAAI conference on artificial intelligence},
  volume={37},
  number={2},
  pages={2555--2563},
  year={2023}
}

@article{fu2024vision,
  title={Vision-language consistency guided multi-modal prompt learning for blind ai generated image quality assessment},
  author={Fu, Jun and Zhou, Wei and Jiang, Qiuping and Liu, Hantao and Zhai, Guangtao},
  journal={IEEE Signal Processing Letters},
  year={2024},
  publisher={IEEE}
}

@inproceedings{fang2024pcqa,
  title={Pcqa: A strong baseline for aigc quality assessment based on prompt condition},
  author={Fang, Xi and Wang, Weigang and Lv, Xiaoxin and Yan, Jun},
  booktitle={2024 IEEE/CVF Conference on Computer Vision and Pattern Recognition Workshops (CVPRW)},
  pages={6167--6176},
  year={2024},
  organization={IEEE}
}

@article{hertz2022prompt,
  title={Prompt-to-prompt image editing with cross attention control},
  author={Hertz, Amir and Mokady, Ron and Tenenbaum, Jay and Aberman, Kfir and Pritch, Yael and Cohen-Or, Daniel},
  journal={arXiv preprint arXiv:2208.01626},
  year={2022}
}

@inproceedings{chen2024training,
  title={Training-free layout control with cross-attention guidance},
  author={Chen, Minghao and Laina, Iro and Vedaldi, Andrea},
  booktitle={2024 IEEE/CVF Winter Conference on Applications of Computer Vision (WACV)},
  pages={5331--5341},
  year={2024},
  organization={IEEE}
}

@inproceedings{liu2024towards,
  title={Towards understanding cross and self-attention in stable diffusion for text-guided image editing},
  author={Liu, Bingyan and Wang, Chengyu and Cao, Tingfeng and Jia, Kui and Huang, Jun},
  booktitle={2024 IEEE/CVF Conference on Computer Vision and Pattern Recognition (CVPR)},
  pages={7817--7826},
  year={2024},
  organization={IEEE}
}

@inproceedings{couairon2023zero,
  title={Zero-shot spatial layout conditioning for text-to-image diffusion models},
  author={Couairon, Guillaume and Careil, Marlene and Cord, Matthieu and Lathuiliere, St{\'e}phane and Verbeek, Jakob},
  booktitle={2023 IEEE/CVF International Conference on Computer Vision (ICCV)},
  pages={2174--2183},
  year={2023},
  organization={IEEE}
}

@inproceedings{xie2023boxdiff,
  title={Boxdiff: Text-to-image synthesis with training-free box-constrained diffusion},
  author={Xie, Jinheng and Li, Yuexiang and Huang, Yawen and Liu, Haozhe and Zhang, Wentian and Zheng, Yefeng and Shou, Mike Zheng},
  booktitle={2023 IEEE/CVF International Conference on Computer Vision (ICCV)},
  pages={7418--7427},
  year={2023},
  organization={IEEE}
}

@article{chefer2023attend,
  title={Attend-and-excite: Attention-based semantic guidance for text-to-image diffusion models},
  author={Chefer, Hila and Alaluf, Yuval and Vinker, Yael and Wolf, Lior and Cohen-Or, Daniel},
  journal={ACM transactions on Graphics (TOG)},
  volume={42},
  number={4},
  pages={1--10},
  year={2023},
  publisher={ACM New York, NY, USA}
}

@inproceedings{agarwal2023star,
  title={A-star: Test-time attention segregation and retention for text-to-image synthesis},
  author={Agarwal, Aishwarya and Karanam, Srikrishna and Joseph, KJ and Saxena, Apoorv and Goswami, Koustava and Srinivasan, Balaji Vasan},
  booktitle={2023 IEEE/CVF International Conference on Computer Vision (ICCV)},
  pages={2283--2293},
  year={2023},
  organization={IEEE}
}

@inproceedings{meral2024conform,
  title={Conform: Contrast is all you need for high-fidelity text-to-image diffusion models},
  author={Meral, Tuna Han Salih and Simsar, Enis and Tombari, Federico and Yanardag, Pinar},
  booktitle={2024 IEEE/CVF Conference on Computer Vision and Pattern Recognition (CVPR)},
  pages={9005--9014},
  year={2024},
  organization={IEEE}
}

@inproceedings{hong2023improving,
  title={Improving sample quality of diffusion models using self-attention guidance},
  author={Hong, Susung and Lee, Gyuseong and Jang, Wooseok and Kim, Seungryong},
  booktitle={2023 IEEE/CVF International Conference on Computer Vision (ICCV)},
  pages={7428--7437},
  year={2023},
  organization={IEEE}
}

@inproceedings{ahn2024self,
  title={Self-rectifying diffusion sampling with perturbed-attention guidance},
  author={Ahn, Donghoon and Cho, Hyoungwon and Min, Jaewon and Jang, Wooseok and Kim, Jungwoo and Kim, SeonHwa and Park, Hyun Hee and Jin, Kyong Hwan and Kim, Seungryong},
  booktitle={European Conference on Computer Vision},
  pages={1--17},
  year={2024},
  organization={Springer}
}

@inproceedings{qiu2025self,
  title={Self-cross diffusion guidance for text-to-image synthesis of similar subjects},
  author={Qiu, Weimin and Wang, Jieke and Tang, Meng},
  booktitle={2025 IEEE/CVF Conference on Computer Vision and Pattern Recognition (CVPR)},
  pages={23528--23538},
  year={2025},
  organization={IEEE}
}

@inproceedings{guo2024initno,
  title={Initno: Boosting text-to-image diffusion models via initial noise optimization},
  author={Guo, Xiefan and Liu, Jinlin and Cui, Miaomiao and Li, Jiankai and Yang, Hongyu and Huang, Di},
  booktitle={2024 IEEE/CVF Conference on Computer Vision and Pattern Recognition (CVPR)},
  pages={9380--9389},
  year={2024},
  organization={IEEE}
}

@inproceedings{abud2025iqa,
  title={IQA-Adapter: Exploring Knowledge Transfer from Image Quality Assessment to Diffusion-based Generative Models},
  author={Abud, Khaled and Lavrushkin, Sergey and Kirillov, Alexey and Vatolin, Dmitriy},
  booktitle={2025 IEEE/CVF International Conference on Computer Vision (ICCV)},
  pages={15469--15480},
  year={2025},
  organization={IEEE}
}

@inproceedings{agnolucci2024arniqa,
  title={Arniqa: Learning distortion manifold for image quality assessment},
  author={Agnolucci, Lorenzo and Galteri, Leonardo and Bertini, Marco and Del Bimbo, Alberto},
  booktitle={2024 IEEE/CVF Winter Conference on Applications of Computer Vision (WACV)},
  pages={188--197},
  year={2024},
  organization={IEEE}
}

@inproceedings{zhang2023blind,
  title={Blind image quality assessment via vision-language correspondence: A multitask learning perspective},
  author={Zhang, Weixia and Zhai, Guangtao and Wei, Ying and Yang, Xiaokang and Ma, Kede},
  booktitle={2023 IEEE/CVF Conference on Computer Vision and Pattern Recognition (CVPR)},
  pages={14071--14081},
  year={2023},
  organization={IEEE}
}

@article{zhou2024adaptive,
  title={Adaptive mixed-scale feature fusion network for blind AI-generated image quality assessment},
  author={Zhou, Tianwei and Tan, Songbai and Zhou, Wei and Luo, Yu and Wang, Yuan-Gen and Yue, Guanghui},
  journal={IEEE Transactions on Broadcasting},
  volume={70},
  number={3},
  pages={833--843},
  year={2024},
  publisher={IEEE}
}

@article{ghosh2023geneval,
  title={Geneval: An object-focused framework for evaluating text-to-image alignment},
  author={Ghosh, Dhruba and Hajishirzi, Hannaneh and Schmidt, Ludwig},
  journal={Advances in Neural Information Processing Systems},
  volume={36},
  pages={52132--52152},
  year={2023}
}

@article{otsu1979threshold,
  title={A threshold selection method from gray-level histograms},
  author={Otsu, Nobuyuki},
  journal={IEEE transactions on systems, man, and cybernetics},
  volume={9},
  number={1},
  pages={62--66},
  year={1979},
  publisher={IEEE}
}

@article{fu2024dp,
  title={DP-IQA: Utilizing Diffusion Prior for Blind Image Quality Assessment in the Wild},
  author={Fu, Honghao and Wang, Yufei and Yang, Wenhan and Wen, Bihan},
  journal={arXiv preprint arXiv:2405.19996},
  year={2024}
}

@article{de2024genziqa,
  title={GenzIQA: Generalized Image Quality Assessment using Prompt-Guided Latent Diffusion Models},
  author={De, Diptanu and Mitra, Shankhanil and Soundararajan, Rajiv},
  journal={arXiv preprint arXiv:2406.04654},
  year={2024}
}

@inproceedings{li2025feature,
  title={Feature denoising diffusion model for blind image quality assessment},
  author={Li, Xudong and Zhang, Yan and Shen, Yunhang and Li, Ke and Hu, Runze and Zheng, Xiawu and Zhao, Sicheng},
  booktitle={Proceedings of the AAAI Conference on Artificial Intelligence},
  volume={39},
  number={5},
  pages={5004--5012},
  year={2025}
}

@article{wang2024diffusion,
  title={Diffusion Model Based Visual Compensation Guidance and Visual Difference Analysis for No-Reference Image Quality Assessment},
  author={Wang, Zhaoyang and Hu, Bo and Zhang, Mingyang and Li, Jie and Li, Leida and Gong, Maoguo and Gao, Xinbo},
  journal={arXiv preprint arXiv:2402.14401},
  year={2024}
}

@inproceedings{yu2023freedom,
  title={Freedom: Training-free energy-guided conditional diffusion model},
  author={Yu, Jiwen and Wang, Yinhuai and Zhao, Chen and Ghanem, Bernard and Zhang, Jian},
  booktitle={2023 IEEE/CVF International Conference on Computer Vision (ICCV)},
  pages={23117--23127},
  year={2023},
  organization={IEEE}
}

@inproceedings{ma2024elucidating,
  title={Elucidating the design space of classifier-guided diffusion generation},
  author={Ma, Jiajun and Hu, Tianyang and Wang, Wenjia and Sun, Jiacheng},
  booktitle={International Conference on Learning Representations},
  volume={2024},
  pages={22788--22799},
  year={2024}
}

@inproceedings{zhang2025decoupling,
  title={Decoupling training-free guided diffusion by admm},
  author={Zhang, Youyuan and Liu, Zehua and Li, Zenan and Li, Zhaoyu and Clark, James J and Si, Xujie},
  booktitle={2025 IEEE/CVF Conference on Computer Vision and Pattern Recognition (CVPR)},
  pages={23292--23302},
  year={2025},
  organization={IEEE}
}

@inproceedings{bansal2024universal,
  title={Universal guidance for diffusion models},
  author={Bansal, Arpit and Chu, Hong-Min and Schwarzschild, Avi and Sengupta, Roni and Goldblum, Micah and Geiping, Jonas and Goldstein, Tom},
  booktitle={International Conference on Learning Representations},
  volume={2024},
  pages={51304--51323},
  year={2024}
}

@article{
yu2022scaling,
title={Scaling Autoregressive Models for Content-Rich Text-to-Image Generation},
author={Jiahui Yu and Yuanzhong Xu and Jing Yu Koh and Thang Luong and Gunjan Baid and Zirui Wang and Vijay Vasudevan and Alexander Ku and Yinfei Yang and Burcu Karagol Ayan and Ben Hutchinson and Wei Han and Zarana Parekh and Xin Li and Han Zhang and Jason Baldridge and Yonghui Wu},
journal={Transactions on Machine Learning Research},
issn={2835-8856},
year={2022},
url={https://openreview.net/forum?id=AFDcYJKhND},
note={Featured Certification}
}

@inproceedings{lin2014microsoft,
  title={Microsoft coco: Common objects in context},
  author={Lin, Tsung-Yi and Maire, Michael and Belongie, Serge and Hays, James and Perona, Pietro and Ramanan, Deva and Doll{\'a}r, Piotr and Zitnick, C Lawrence},
  booktitle=ECCV,
  pages={740--755},
  year={2014},
  organization={Springer}
}

@article{schuhmann2022laioncoco,
  title={Laion coco: 600m synthetic captions from laion2b-en.},
  author={Schuhmann, Christoph and Köpf, Andreas and Vencu, Richard and Coombes, Theo and Beaumont, Romain},
  journal = {https://laion.ai/blog/laion-coco/},
  year={2022}
}

@article{wu2023human,
  title={Human preference score v2: A solid benchmark for evaluating human preferences of text-to-image synthesis},
  author={Wu, Xiaoshi and Hao, Yiming and Sun, Keqiang and Chen, Yixiong and Zhu, Feng and Zhao, Rui and Li, Hongsheng},
  journal={arXiv preprint arXiv:2306.09341},
  year={2023}
}

@article{kirstain2023pick,
  title={Pick-a-pic: An open dataset of user preferences for text-to-image generation},
  author={Kirstain, Yuval and Polyak, Adam and Singer, Uriel and Matiana, Shahbuland and Penna, Joe and Levy, Omer},
  journal={Advances in neural information processing systems},
  volume={36},
  pages={36652--36663},
  year={2023}
}

@misc{LAIONAestheticPredictorV1,
  author       = {Schuhmann, Christoph},
  title        = {LAION-AI Aesthetic Predictor (V1): A linear estimator on top of CLIP to predict the aesthetic quality of pictures},
  year         = {2022},
  howpublished = {\url{https://github.com/LAION-AI/aesthetic-predictor}},
  note         = {MIT License. Commit 6d122ad (2022-08-15). Accessed: 2025-11-13},
  institution  = {LAION-AI}
}

@article{xu2023imagereward,
  title={Imagereward: Learning and evaluating human preferences for text-to-image generation},
  author={Xu, Jiazheng and Liu, Xiao and Wu, Yuchen and Tong, Yuxuan and Li, Qinkai and Ding, Ming and Tang, Jie and Dong, Yuxiao},
  journal={Advances in Neural Information Processing Systems},
  volume={36},
  pages={15903--15935},
  year={2023}
}

@article{saharia2022photorealistic,
  title={Photorealistic text-to-image diffusion models with deep language understanding},
  author={Saharia, Chitwan and Chan, William and Saxena, Saurabh and Li, Lala and Whang, Jay and Denton, Emily L and Ghasemipour, Kamyar and Gontijo Lopes, Raphael and Karagol Ayan, Burcu and Salimans, Tim and others},
  journal={Advances in neural information processing systems},
  volume={35},
  pages={36479--36494},
  year={2022}
}

@inproceedings{peebles2023scalable,
  title={Scalable diffusion models with transformers},
  author={Peebles, William and Xie, Saining},
  booktitle={2023 IEEE/CVF International Conference on Computer Vision (ICCV)},
  pages={4172--4182},
  year={2023},
  organization={IEEE}
}

@inproceedings{podell2024sdxl,
  title={Sdxl: Improving latent diffusion models for high-resolution image synthesis},
  author={Podell, Dustin and English, Zion and Lacey, Kyle and Blattmann, Andreas and Dockhorn, Tim and M{\"u}ller, Jonas and Penna, Joe and Rombach, Robin},
  booktitle={International Conference on Learning Representations},
  volume={2024},
  pages={1862--1874},
  year={2024}
}

@InProceedings{Rombach_2022_CVPR,
    author    = {Rombach, Robin and Blattmann, Andreas and Lorenz, Dominik and Esser, Patrick and Ommer, Bj\"orn},
    title     = {High-Resolution Image Synthesis With Latent Diffusion Models},
    booktitle = {Proceedings of the IEEE/CVF Conference on Computer Vision and Pattern Recognition (CVPR)},
    month     = {June},
    year      = {2022},
    pages     = {10684-10695}
}

@inproceedings{esser2024scaling,
  title={Scaling rectified flow transformers for high-resolution image synthesis},
  author={Esser, Patrick and Kulal, Sumith and Blattmann, Andreas and Entezari, Rahim and M{\"u}ller, Jonas and Saini, Harry and Levi, Yam and Lorenz, Dominik and Sauer, Axel and Boesel, Frederic and others},
  booktitle={Forty-first international conference on machine learning},
  year={2024}
}

@inproceedings{yu2026pixeldit,
  title={Pixeldit: Pixel diffusion transformers for image generation},
  author={Yu, Yongsheng and Xiong, Wei and Nie, Weili and Sheng, Yichen and Liu, Shiqiu and Luo, Jiebo},
  booktitle={Proceedings of the IEEE/CVF Conference on Computer Vision and Pattern Recognition},
  pages={14273--14282},
  year={2026}
}

@inproceedings{yang2022maniqa,
  title={Maniqa: Multi-dimension attention network for no-reference image quality assessment},
  author={Yang, Sidi and Wu, Tianhe and Shi, Shuwei and Lao, Shanshan and Gong, Yuan and Cao, Mingdeng and Wang, Jiahao and Yang, Yujiu},
  booktitle={2022 IEEE/CVF Conference on Computer Vision and Pattern Recognition Workshops (CVPRW)},
  pages={1190--1199},
  year={2022},
  organization={IEEE}
}

@inproceedings{zhu2020metaiqa,
  title={MetaIQA: Deep meta-learning for no-reference image quality assessment},
  author={Zhu, Hancheng and Li, Leida and Wu, Jinjian and Dong, Weisheng and Shi, Guangming},
  booktitle={2020 IEEE/CVF Conference on Computer Vision and Pattern Recognition (CVPR)},
  pages={14131--14140},
  year={2020},
  organization={IEEE}
}

@article{chen2024topiq,
  title={Topiq: A top-down approach from semantics to distortions for image quality assessment},
  author={Chen, Chaofeng and Mo, Jiadi and Hou, Jingwen and Wu, Haoning and Liao, Liang and Sun, Wenxiu and Yan, Qiong and Lin, Weisi},
  journal={IEEE Transactions on Image Processing},
  volume={33},
  pages={2404--2418},
  year={2024},
  publisher={IEEE}
}

@article{wu2023align,
  title={Q-align: Teaching lmms for visual scoring via discrete text-defined levels},
  author={Wu, Haoning and Zhang, Zicheng and Zhang, Weixia and Chen, Chaofeng and Liao, Liang and Li, Chunyi and Gao, Yixuan and Wang, Annan and Zhang, Erli and Sun, Wenxiu and others},
  journal={arXiv preprint arXiv:2312.17090},
  year={2023}
}

@article{liao2025plug,
  title={Plug In, Grade Right: Psychology-Inspired AGIQA},
  author={Liao, Zhicheng and Chen, Baoliang and Zhu, Hanwei and Zhu, Lingyu and Wang, Shiqi and Lin, Weisi},
  journal={arXiv preprint arXiv:2512.22780},
  year={2025}
}

@article{chen2026bridging,
  title={Bridging Adversarial and Collaborative Learning for AI-Generated Image Quality Assessment},
  author={Chen, Baoliang and Lin, Qing and Mai, Sijie},
  journal={IEEE Transactions on Image Processing},
  year={2026},
  publisher={IEEE}
}

@inproceedings{wallace2024diffusion,
  title={Diffusion model alignment using direct preference optimization},
  author={Wallace, Bram and Dang, Meihua and Rafailov, Rafael and Zhou, Linqi and Lou, Aaron and Purushwalkam, Senthil and Ermon, Stefano and Xiong, Caiming and Joty, Shafiq and Naik, Nikhil},
  booktitle={2024 IEEE/CVF Conference on Computer Vision and Pattern Recognition (CVPR)},
  pages={8228--8238},
  year={2024},
  organization={IEEE}
}

@inproceedings{croitoru2025curriculum,
  title={Curriculum direct preference optimization for diffusion and consistency models},
  author={Croitoru, Florinel-Alin and Hondru, Vlad and Ionescu, Radu Tudor and Sebe, Nicu and Shah, Mubarak},
  booktitle={2025 IEEE/CVF Conference on Computer Vision and Pattern Recognition (CVPR)},
  pages={2824--2834},
  year={2025},
  organization={IEEE}
}

@inproceedings{huang2026diffusion,
  title={Diffusion Probe: Generated Image Result Prediction Using CNN Probes},
  author={Huang, Bukun and Cui, Benlei and Ye, Zhizeng and Dong, Xuemei and Chen, Tuo and Xue, Hui and Yang, Dingkang and Huang, Longtao and Hong, Haiwen and Tang, Jingqun},
  booktitle={Proceedings of the IEEE/CVF Conference on Computer Vision and Pattern Recognition},
  pages={35926--35935},
  year={2026}
}

@article{margaryan2025peo,
  title={PEO: Training-Free Aesthetic Quality Enhancement in Pre-Trained Text-to-Image Diffusion Models with Prompt Embedding Optimization},
  author={Margaryan, Hovhannes and Wan, Bo and Tuytelaars, Tinne},
  journal={arXiv preprint arXiv:2510.02599},
  year={2025}
}

@article{guo2026toward,
  title={Toward Early Quality Assessment of Text-to-Image Diffusion Models},
  author={Guo, Huanlei and Wei, Hongxin and Jing, Bingyi},
  journal={arXiv preprint arXiv:2603.02829},
  year={2026}
}

@inproceedings{tang2023daam,
  title={What the daam: Interpreting stable diffusion using cross attention},
  author={Tang, Raphael and Liu, Linqing and Pandey, Akshat and Jiang, Zhiying and Yang, Gefei and Kumar, Karun and Stenetorp, Pontus and Lin, Jimmy and T{\"u}re, Ferhan},
  booktitle={Proceedings of the 61st Annual Meeting of the Association for Computational Linguistics (Volume 1: Long Papers)},
  pages={5644--5659},
  year={2023}
}

@inproceedings{shen2024rethinking,
  title={Rethinking the spatial inconsistency in classifier-free diffusion guidance},
  author={Shen, Dazhong and Song, Guanglu and Xue, Zeyue and Wang, Fu-Yun and Liu, Yu},
  booktitle={2024 IEEE/CVF Conference on Computer Vision and Pattern Recognition (CVPR)},
  pages={9370--9379},
  year={2024},
  organization={IEEE}
}
